\documentclass[10pt,twocolumn,letterpaper]{article}

\usepackage{cvpr}              %
\usepackage{multirow}

\newcommand{\PAR}[1]{\vskip 0pt \noindent{\bf #1~}}

\usepackage{microtype}
\usepackage{placeins}

\definecolor{stageone}{HTML}{F4C7C3}
\definecolor{stagetwo}{HTML}{B7E4C7}
\definecolor{stagethree}{HTML}{A8DADC}
\definecolor{stageedge}{HTML}{1B2A33}

\definecolor{cvprblue}{rgb}{0.21,0.49,0.74}
\usepackage[pagebackref,breaklinks,colorlinks,allcolors=cvprblue]{hyperref}
\usepackage{amsmath}
\usepackage{amssymb}
\usepackage{graphicx}
\usepackage{booktabs}
\usepackage{array}

\def\confName{CVPR}
\def\confYear{2027} %

\title{Splataverse: A Large Scale Dataset for Gaussian Splats of \\Objects, Articulations, and Cities}
\author{
Maximum Wilder-Smith$^{1}$\quad
Mengjiao Ma$^{2}$\quad
Arjun Bhardwaj$^{1}$\quad
Runyi Yang$^{2}$\quad
Petar Lukovic$^{1}$\\
Danda Pani Paudel$^{2}$\quad
Marc Pollefeys$^{1,3}$\quad
Marco Hutter$^{1}$\quad
Zuria Bauer$^{1}$\quad
Vaishakh Patil$^{1}$\\[0.6em]
$^{1}$ETH Z\"urich\qquad
$^{2}$INSAIT, Sofia University ``St.\ Kliment Ohridski''\qquad
$^{3}$Microsoft\qquad
\qquad
\\
{\tt\small \{mwilder, abhardwaj, plukovic\}@ethz.ch \quad \{mengjiao.ma, runyi.yang\}@insait.ai}
}
\begin{document}
\twocolumn[{%
\renewcommand\twocolumn[1][]{#1}%
\maketitle
{\centering
\vspace{-2.5em}
    \includegraphics[width=0.92\textwidth]{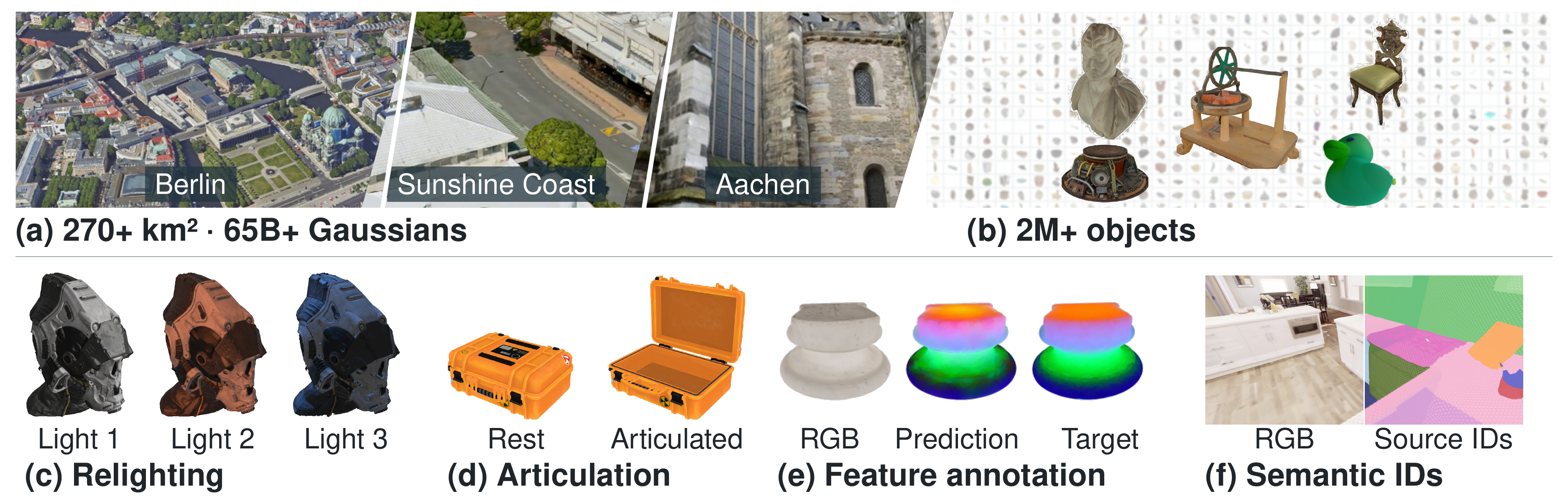} %
    \captionof{figure}{\textbf{Splataverse converts meshes into Gaussian splats directly.} (a)~City scenes (Berlin~\cite{dhaouadi2026orthotrack}, Sunshine Coast~\cite{scc2019caloundra,sccmaroochydore}, Aachen~\cite{sattler2018benchmarking,panek2022meshloc}) with their source level-of-detail (LOD) trees. (b)~Converted objects. (c)~Relighting from PBR materials. (d)~Parts at rest and posed. (e)~Predicted vs.\ lifted features. (f)~Source semantic IDs.}
    \label{fig:teaser}\par}
\vspace{0.5em}
}]
\begin{abstract}
Learning directly from 3D Gaussian splats needs many Gaussian assets, but existing splat datasets fit every asset to images, which is costly and discards the structure of the source.
We introduce Splataverse, a dataset of over $2$ million Gaussian splats converted directly from meshes. It spans textured objects, $552{,}822$ of them curated standalone assets, $435$ articulated objects with joint information, and city scenes with over $65$ billion Gaussians across more than $270$\,km$^2$ of coverage with source level-of-detail trees.
In one CPU pass without images or optimization, our converter samples each face on a lattice set by its texture detail and transfers colors, materials, labels and articulations to the Gaussians.
Converted splats can be relit, render source instance labels with an mIoU of $0.921$ on labeled pixels ($0.823$ over full images), and move their articulated parts along the source joints.
Lastly, we demonstrate four applications: foundation-model feature heads and Gaussian pretraining that both improve with corpus size, in-hand reorientation policies with $90.9\%$ success on unseen objects of five categories, and a multi-session SLAM benchmark with exact Gaussian Splatting ground truth. The project website can be found \href{https://rffr.leggedrobotics.com/works/splataverse/}{here.}
\end{abstract}
    
\section{Introduction}
\label{sec:intro}

3D Gaussian Splatting (3DGS)~\cite{kerbl3Dgaussians} has become a common representation for rendering, perception and robotics, with a growing body of work that learns directly from Gaussians. This includes encoders that classify or segment splats~\cite{ma2025shapesplat,li2025scenesplat}, heads that attach language or foundation-model features to each primitive~\cite{zhou2024feature3dgs,qin2024langsplat}, and robot policies trained on images rendered from splatted objects~\cite{bhardwaj2026goaldex}. All of these applications need many Gaussian assets. Existing Gaussian datasets optimize each asset against rendered or captured images~\cite{zhang2024gaussiancube,ma2025shapesplat,liu2025uco3d}, which is expensive at corpus scale, and transferring mesh properties such as PBR materials, instance IDs or articulations needs further passes that project them to images and lift them back.

Large mesh collections contain geometry, textures and, for many assets, physically based rendering (PBR) material maps, semantic labels and articulated parts~\cite{deitke2023objaverse,deitke2023objaversexl,chang2015shapenet,collins2022abo}, and photogrammetry providers publish city-scale meshes with level-of-detail (LOD) hierarchies. A mesh, however, is not a splat, and rendering it to fit Gaussians to the images discards the structure that made the mesh useful. We therefore propose Splataverse, a Gaussian dataset converted directly from existing meshes that keeps their source structure. It contains $2.20$M converted object entries, $435$ articulated objects and $6$ articulated indoor scenes, $8$ indoor and campus scans, and city scenes with $65.2$B Gaussians across more than $270$\,km$^2$ of documented coverage (\cref{fig:teaser,sec:dataset}).

\begin{figure*}[t]
    \centering
    \includegraphics[width=\textwidth]{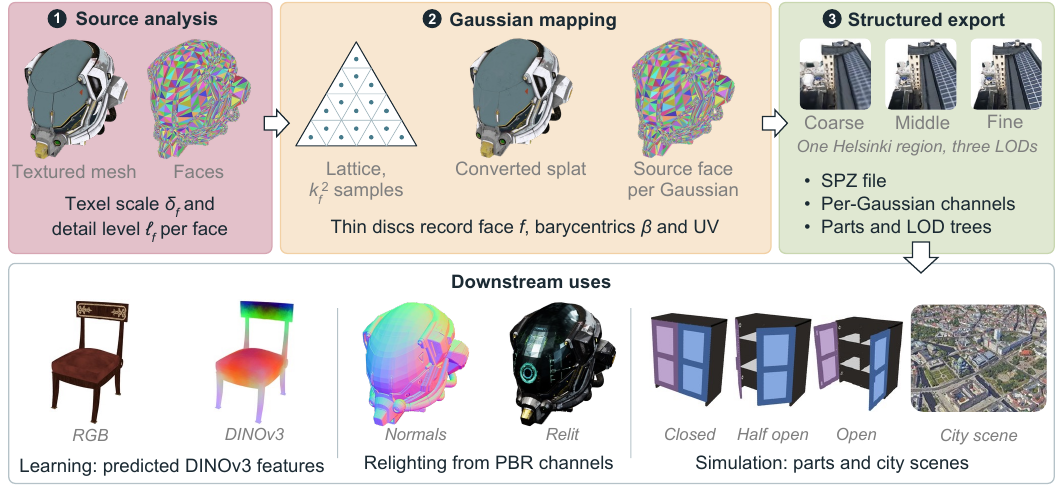} %
    \caption{\textbf{Mesh-to-Gaussian conversion and where its outputs go.} (1)~Source analysis measures per face the world-space size $\delta_f$ of one texel and the coarsest mip level $\ell_f$ that keeps the texture's detail. (2)~Gaussian mapping places $k_f^2$ samples on a $k_f$-fold subdivision of each face, with a spacing $\hat h_f$ set by that detail and limited by the object extent; each sample becomes a thin disc that records its source face, barycentric weights and UV coordinate (right: source face per Gaussian). (3)~Structured export writes a standard SPZ file~\cite{spz} with additional per-Gaussian channels, parts, joints and LOD trees (one Helsinki~\cite{helsinki2017mesh} region at three levels). Top: the Khronos DamagedHelmet~\cite{khronossamples}. Bottom: real outputs of three uses: predicted DINOv3 features of a held-out image-optimized chair splat (\cref{sec:prediction_heads}), relighting from stored shading normals, and an articulated cabinet and the Berlin scene for simulation (\cref{sec:why}).}
    \label{fig:pipeline}
\end{figure*}

To build it, we use a deterministic converter that needs no images and no per-asset optimization (\cref{fig:pipeline,sec:method}). It places a lattice of samples on each face with a spacing that follows the face's texture detail, and turns each sample into a thin Gaussian disc that records the face and barycentric coordinates it came from, in a median $1.9$\,s per asset on a CPU, density analysis included. This correspondence is what a converted splat offers beyond an optimized one (\cref{sec:why}): material maps arrive as separate channels for relighting, source labels reach every Gaussian by lookup with an instance mIoU on a Replica~\cite{straub2019replica} region of $0.921$ on labeled pixels and $0.823$ over full images, against $0.751$ and $0.672$ for OccamLGS~\cite{cheng2025occamlgs}, and city scenes and articulated assets keep their LOD trees and joints. Converted objects also render at a mean LPIPS~\cite{zhang2018unreasonable} of $0.0132$, against $0.0261$ for mesh2gaussian~\cite{mesh2gaussian} and $0.0347$ for Mesh2Splat~\cite{mesh2splat}, and reach $0.0050$ after $1$K refinement steps (about a minute). Because a converted splat renders with exact poses and depth, a converted indoor scan also serves as ground truth for splat reconstruction, on which 2DGS~\cite{huang20242dgs} has the best depth but the worst color at unseen viewpoints (\cref{subsec:gsrec}).

Lastly, we demonstrate four applications of the corpus (\cref{sec:applications}). Prediction heads that annotate splats with foundation-model features improve with the training tier. Pretraining object-level 3DGS encoders on Splataverse improves with corpus size, with the best shape completion and linear-probe results at the largest tier of $1.49$M objects. Image-goal in-hand reorientation policies trained on $32$ objects per category keep $90.9\%$ success on held-out objects of five categories. A converted city likewise becomes a multi-session SLAM benchmark, on which low per-session error hides sessions misplaced by $8$--$12$\,m.

In summary, our contributions are:
\begin{itemize}
  \item Splataverse, a Gaussian dataset of over $2$M objects, articulated assets and LOD-structured city scenes, with curation, nested training tiers and fixed evaluation sets.
  \item A fast, deterministic mesh-to-Gaussian converter that sets density from source detail and records per-Gaussian correspondence for materials, labels, parts and LOD trees.
  \item An evaluation of what conversion provides (rendering, relighting, exact label transport and reconstruction ground truth), and four applications: feature prediction, pretraining, dexterous manipulation and multi-session SLAM.
\end{itemize}

\section{Related work}
\label{sec:related}

\begin{table}[t]
\centering\footnotesize
\setlength{\tabcolsep}{2.4pt}
\caption{\textbf{Comparison with 3D object and Gaussian datasets.} \checkmark: provided; --: not provided. Type gives the representation and the source or how the Gaussians were made. Cat.: object categories. $^a$Converted object entries, about $1.95$--$2.03$M unique after deduplication and $552{,}822$ curated textured standalone assets, plus $441$ articulated assets ($435$ objects, $6$ scenes). $^b$From synthetic, scanned and city photogrammetry meshes. $^c$Shipped for the Smithsonian export and ArtVIP (part IDs); the released converter regenerates them for other sources. $^d$Source labels and IDs transferred to every Gaussian through its face record where the source mesh has them, instead of per-asset category tags. $^e$Five cities with $65.2$B Gaussians over more than $270$\,km$^2$, with LOD trees.}
\label{tab:datasets}
\resizebox{\linewidth}{!}{%
\begin{tabular}{@{}lllcccc@{}}
\toprule
Dataset & Assets & Type & PBR & Labels & Parts & City \\
\midrule
ShapeNet~\cite{chang2015shapenet} & 51K & Mesh, synth. & -- & Cat., parts & -- & -- \\
OmniObject3D~\cite{wu2023omniobject3d} & 6K & Mesh, scan & -- & 190 cat. & -- & -- \\
Objaverse~\cite{deitke2023objaverse} & 800K & Mesh, mixed & Partial & Tags & -- & -- \\
Objaverse-XL~\cite{deitke2023objaversexl} & 10.2M & Mesh, mixed & Partial & Tags & -- & -- \\
uCO3D~\cite{liu2025uco3d} & 170K & Video, real & -- & 1,070 cat. & -- & -- \\
ShapeSplat~\cite{ma2025shapesplat} & 206K & 3DGS, fitted & -- & 87 cat. & -- & -- \\
SceneSplat-7K~\cite{li2025scenesplat} & 7.9K & 3DGS, fitted & -- & Semantics & -- & -- \\
\midrule
\textbf{Ours} & \textbf{2.20M}$^a$ & \textbf{3DGS, conv.}$^b$ & \checkmark$^c$ & Per Gaussian$^{c,d}$ & \checkmark & \checkmark$^e$ \\
\bottomrule
\end{tabular}}
\end{table}

\PAR{Gaussian datasets.} Object and scene splat datasets are built by fitting Gaussians to rendered or captured views~\cite{zhang2024gaussiancube,ma2025shapesplat,liu2025uco3d,ma2025scenesplatpp}; the largest object release, ShapeSplat, has $206$K objects (\cref{tab:datasets}). Fitting reproduces real captures and view-dependent appearance well, but every asset costs a per-scene optimization, and the fitted Gaussians keep no record of the source surface, so labels, materials and parts must be recovered from images again. We convert the source asset directly, so construction needs no images and every Gaussian can keep a link to the face it came from.

\PAR{Mesh and asset collections.} Web-scale, scanned and procedural collections~\cite{deitke2023objaverse,deitke2023objaversexl,chang2015shapenet,collins2022abo,smithsonian3d,wang2026tableverse,artvip2026} supply geometry, textures and, depending on the source, PBR materials, scene layouts or articulated parts, at a scale no capture campaign matches (\cref{tab:datasets}). However, Gaussian learners cannot consume these meshes, and a render-and-fit pipeline discards their part structure and per-face attributes. Conversion keeps both, so labels, materials and joints reach the splats.

\PAR{Mesh-to-Gaussian conversion.} Recent works convert meshes into 3DGS directly: Mesh2Splat~\cite{mesh2splat} uses a triplanar parametrization and a world-space Jacobian, while mesh2gaussian~\cite{mesh2gaussian} and GMR~\cite{liu2026gmr} place Gaussians on the surface without fitting. Mesh-attached and surface-aligned methods instead optimize Gaussians on or near triangles~\cite{waczynska2024games,shao2024splattingavatar,ma2025mags,guedon2024sugar,huang20242dgs}, and surfel and splatting methods match each footprint to its sampling rate~\cite{pfister2000surfels,rusinkiewicz2000qsplat,zwicker2001surface,zwicker2002ewa,yu2024mipsplatting}. However, these converters target rendering one asset and export at most color and material maps, and often still require optimization. Our converter sets density from the texture detail and has a direct face-to-Gaussian map, so any mesh attribute can be converted.

\PAR{Learning from Gaussians.} Per-scene feature fields and lifting~\cite{zhou2024feature3dgs,qin2024langsplat,kerr2023lerf,ye2024gaussiangrouping,cheng2025occamlgs} attach language or masks only where views see, and feed-forward encoders~\cite{li2025scenesplat,li2026chorus,liu2023openshape,zhou2024uni3d} are limited by the scale of their training data, which Splataverse supplies, with source labels carried to every Gaussian where the mesh has them.

\PAR{City-scale scenes.} Partitioned and hierarchical optimization builds LOD structures for large scenes from imagery~\cite{lin2024vastgaussian,liu2024citygaussian,kerbl2024hierarchical,ren2024octreegs}. Many cities are already published as textured LOD meshes, and converting them node by node keeps the tree without images or optimization.

\providecommand{\bx}{\mathbf{x}}
\providecommand{\bv}{\mathbf{v}}
\providecommand{\bt}{\mathbf{t}}
\providecommand{\bn}{\mathbf{n}}
\providecommand{\bJ}{\mathbf{J}}
\providecommand{\bR}{\mathbf{R}}
\providecommand{\bA}{\mathbf{A}}
\providecommand{\bV}{\mathbf{V}}
\providecommand{\bX}{\mathbf{X}}
\providecommand{\bq}{\mathbf{q}}
\providecommand{\bw}{\mathbf{w}}
\providecommand{\bSigma}{\boldsymbol{\Sigma}}
\providecommand{\texorpdfstring}[2]{#1}

\section{The Splataverse dataset}
\label{sec:dataset}

Splataverse applies one converter to public mesh collections, articulated asset libraries and city-scale photogrammetry. The converter turns each textured mesh into a standard 3DGS file in the three stages of \cref{fig:pipeline}, one paragraph each (\cref{sec:method}); \cref{sec:dataset:composition} then describes what the resulting corpus contains and how it is curated and split.

\subsection{Converting meshes to Gaussians}
\label{sec:method}
\label{sec:method:overview}
A mesh already defines its surface, its appearance and its structure, so the converter only decides where to sample it and keeps track of every sample. It writes degree-0 3DGS~\cite{kerbl3Dgaussians} without images or per-asset optimization; supplementary \cref{sec:suppl:method} gives the full procedure.

\label{sec:method:jacobian}
\label{sec:method:analysis}
\PAR{Source analysis} (\cref{fig:pipeline}, stage 1). The input is a mesh with texture coordinates and material maps, and optionally labels, instance identifiers and a rigid-part hierarchy, in common mesh formats or, for cities, I3S~\cite{ogci3s} and 3D Tiles~\cite{ogc3dtiles}. The converter partitions it by rigid part and material and relates texture resolution to world-space scale. For face $f$ with vertices $\bv_0,\bv_1,\bv_2$ and texture coordinates $\bt_0,\bt_1,\bt_2$, let $\mathbf E_f=[\bv_1-\bv_0,\bv_2-\bv_0]$ and $\mathbf U_f=[\bt_1-\bt_0,\bt_2-\bt_0]$. The UV-to-world Jacobian
\begin{equation}
 \bJ_f=\mathbf E_f\mathbf U_f^{-1}=[\mathbf j_f^u,\mathbf j_f^v]
 \label{eq:jacobian}
\end{equation}
maps one unit step along $u$ and $v$ to world space, so for a $W\times H$ texture one texel on the face spans on average
\begin{equation}
 \delta_f=\tfrac12\bigl(\|\mathbf j_f^u\|/W+\|\mathbf j_f^v\|/H\bigr).
 \label{eq:texel}
\end{equation}
Faces with degenerate UVs use the median texel scale of the valid faces, and meshes without authored UVs receive a synthesized atlas, so their density follows surface area. A texel scale only says how fine a texture could be: a smooth texture stored at high resolution would receive as many Gaussians as a detailed one. The analysis therefore builds a mip pyramid of each texture and keeps per face the coarsest level $\ell_f$ whose band energy stays below an RMS of $0.03$ in normalized channel units, in one CPU pass without renders.

\label{sec:method:density}
\label{sec:method:sampling}
\label{sec:method:gaussian}
\label{sec:method:provenance}
\PAR{Gaussian mapping} (\cref{fig:pipeline}, stage 2). The target spacing of face $f$ is the finer of a texture term and a geometric limit,
\begin{equation}
 \hat h_f=\min\bigl(s\,\delta_f\,2^{\ell_f},\;D/128\bigr),
 \label{eq:spacing}
\end{equation}
where $s$ is a spacing factor (below), $D$ is the object's largest extent and the finest material map sets the texture term. The face is subdivided into a regular $k_f$-fold lattice with
\begin{equation}
 k_f=\bigl\lceil\sqrt{A_f}\,/\,\hat h_f\bigr\rceil,
 \label{eq:kf}
\end{equation}
where $A_f$ is the face area, and one sample is placed at the centroid of each of its $k_f^2$ congruent sub-triangles, so the realized spacing $h_f=\sqrt{A_f}/k_f$ never exceeds $\hat h_f$. The footprint constant $\rho=0.806$ (defined in \cref{eq:scale}) keeps background transmission below about $1/255$ on regular patches, and $s=\sqrt{2\ln2}/(\pi\rho)=0.465$ places the footprint's half-amplitude response at the texel Nyquist frequency.

\PAR{Gaussians and correspondence.} A sample with barycentric weights $\bw_g=(\beta_0,\beta_1,\beta_2)$ on face $f$ becomes one Gaussian at $\bx_g=\sum_i\beta_i\bv_i$ with the scales
\begin{equation}
 \sigma_g^1\sigma_g^2=(\rho h_f)^2,\qquad \sigma_g^1\le2\sigma_g^2,\qquad \sigma_g^3=0.05\,\rho h_f,
 \label{eq:scale}
\end{equation}
a thin disc shaped like its sub-triangle, with its thin axis along the face normal, so the Gaussians form a closed surface layer. Color is sampled bilinearly from the base-color texture, and opacity is $0.99$, unless a glTF~\cite{khronosgltf} alpha mode drops (\texttt{MASK}) or scales (\texttt{BLEND}) it with the sampled alpha. Unlike an optimized splat, every Gaussian keeps the address of its sample: its source face $f(g)$, its barycentric weights $\bw_g$ and its UV coordinate. Anything defined on the mesh is carried over through this map. A per-face label $y_f$ becomes $y_{f(g)}$ by exact lookup, categorical vertex labels come from the nearest vertex so that identifiers are never blended, and metallic, roughness, occlusion, emissive and normal maps are sampled at the same UV coordinate as separate channels.
\label{sec:method:inverse}

\PAR{Density modes.} \Cref{eq:spacing,eq:kf} form the \emph{balanced} mode: one density analysis and one CPU conversion, with no rendering and no search over Gaussian counts. The Smithsonian full export and all city scenes except Helsinki are converted at full source resolution without a Gaussian cap. The rest of the corpus and arbitrary uploaded meshes use the default \emph{auto} mode, which sanitizes the input into a centered unit frame, starts from a lattice four times finer than balanced and coarsens it until the plan fits a $1.5$M-Gaussian target, never below the balanced resolution, and raises the resolution uniformly when thin parts or budget-capped texture cover a significant share of the surface. On $38$ test meshes it is never worse than balanced in LPIPS where balanced succeeds, repairs inputs on which balanced fails, such as a georeferenced offset ($0.862\to0.005$), and takes a median $0.96$\,s per asset at its own Gaussian count; \cref{tab:conversion} uses auto.

\label{sec:method:export}
\PAR{Structured export} (\cref{fig:pipeline}, stage 3). The Gaussians are written as a standard SPZ file~\cite{spz} that any SPZ-capable renderer or trainer can load. Face and barycentric correspondence, material IDs, PBR maps and labels follow as additional per-Gaussian channels, together with a record of the recipe; the release ships them for the Smithsonian export and ArtVIP, and the released converter regenerates them for other sources. Articulated assets are converted per rigid part and every Gaussian stores its part identifier, so posing a part becomes simple forward kinematics via the generated USD~\cite{openusd} stage. City meshes are published as trees of nodes at increasing detail. The converter keeps the tree and converts each node relative to its own origin, keeping positions within the fixed-point range of SPZ, and a renderer refines a node whose error projects to over $1.5$ pixels.
\subsection{Sources and composition}
\label{sec:dataset:composition}

\begin{table}[t]
\centering\small
\setlength{\tabcolsep}{3pt}
\caption{\textbf{Corpus composition.} Objects are converted entries before deduplication; cities are counted in Gaussians at the finest released level, with documented areas (E: provider scene envelope; U: union of tile bounds). Licenses are those of the sources. DL-DE/BY: Data Licence Germany, Attribution.}
\label{tab:dataset}
\begin{tabular}{@{}llr@{}}
\toprule
Source & License class & Count \\
\midrule
Sketchfab~\cite{deitke2023objaverse} & CC-BY family & $734$K \\
Smithsonian~\cite{smithsonian3d} & CC0 & $2.4$K \\
GitHub~\cite{deitke2023objaversexl}, textured & Per repository & $88.5$K \\
GitHub, untextured & Per repository & $409$K \\
TableVerse~\cite{wang2026tableverse} instances & CC BY 4.0 & $967$K \\
ArtVIP~\cite{artvip2026} objects\,/\,scenes & Apache-2.0 & $435$\,/\,$6$ \\
\midrule
Berlin~\cite{dhaouadi2026orthotrack}, $94$\,km$^2$ (U) & DL-DE/BY 2.0 & $22.0$B \\
Maroochydore~\cite{sccmaroochydore}, $57$\,km$^2$ (E) & CC BY 3.0 AU & $21.1$B \\
Caloundra~\cite{scc2019caloundra}, $19$\,km$^2$ (E) & CC BY 3.0 AU & $15.2$B \\
Helsinki~\cite{helsinki2017mesh}, $105$\,km$^2$ (U) & CC BY 4.0 & $6.0$B \\
Aachen~\cite{sattler2018benchmarking,panek2022meshloc} & CC BY-NC-SA & $0.83$B \\
LaMAR~\cite{lamar}, $8$ indoor\,/\,campus scans & CC BY-SA 4.0 & $2.77$B \\
\bottomrule
\end{tabular}
\end{table}

\begin{figure*}[t]
\centering
\includegraphics[width=\textwidth]{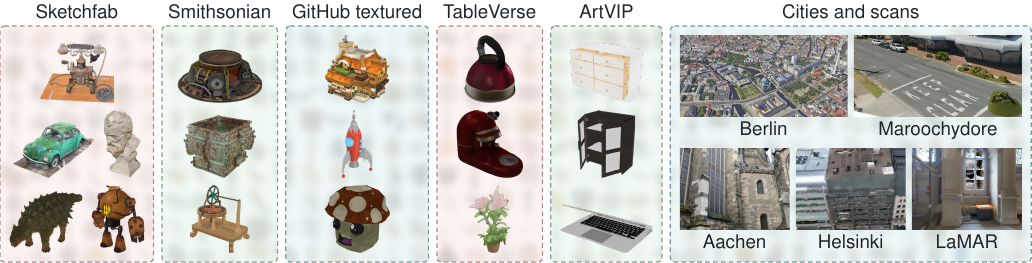} %
\caption{\textbf{Converted splats from every source.} Objects from each object source, rendered from the released splats, and shots of the converted city scenes and indoor scans (sources and licenses in \cref{tab:dataset}). Behind each group, a blurred mosaic of further converted Sketchfab objects.}
\label{fig:gallery}
\end{figure*}

\PAR{Objects.} The release contains about $2.20$M converted object entries (\cref{tab:dataset,fig:gallery}): $825{,}027$ textured standalone assets from Sketchfab, the Smithsonian collection and licensed GitHub repositories ($552{,}822$ pass curation), $408{,}917$ untextured GitHub meshes, and $967{,}496$ instances from $91{,}013$ TableVerse scenes. After duplicate auditing, we estimate $1.95$--$2.03$M unique assets. Object files use SPZ with a $1.5$M-Gaussian target ($3$M hard cap) and come with source manifests and fetch scripts; the Smithsonian full export is an additional uncapped variant.

\PAR{Articulated assets.} All $435$ ArtVIP objects and $6$ indoor scenes~\cite{artvip2026} are converted per rigid body, with their revolute and prismatic joints, axes, pivots and limits kept in USD.

\PAR{City scenes.}
\label{sec:dataset:city}
Five photogrammetry meshes are converted node by node with their LOD trees (\cref{tab:dataset}). The Sunshine Coast regional models of Maroochydore~\cite{sccmaroochydore} and Caloundra~\cite{scc2019caloundra} are converted completely at full source resolution, from $66{,}714$ and $52{,}579$ source leaves; Helsinki~\cite{helsinki2017mesh} takes the geometric limit of \cref{eq:spacing} per LOD level ($8.93$B Gaussians over all levels); Berlin is the MovingDrone mesh of OrthoTrack~\cite{dhaouadi2026orthotrack}, and Aachen a street-level mesh~\cite{sattler2018benchmarking,panek2022meshloc}. Together they hold $65.2$B Gaussians over more than $270$\,km$^2$ of documented coverage, a sum of provider envelopes and tile-bound unions that leaves Aachen unmeasured. We also convert all eight NavVis scan meshes of LaMAR~\cite{lamar}, from two ETH Zurich buildings and an old-town area of Zurich, at full source resolution from their vertex colors, which gives $2.77$B Gaussians in the global frame of each location. As conversions of existing captures, the scenes inherit the gaps, errors and redistribution terms of their sources.

\PAR{Curation and splits.}
\label{sec:method:curation}\label{sec:method:splits}
Conversions with degenerate geometry are removed, and objects with color, connectivity or extent issues are tagged as low-quality: of $734{,}095$ Sketchfab entries, $266{,}962$ are flagged and $5{,}243$ unscored, and both are excluded from the training and evaluation lists. The release split provides $2{,}257$ validation and $2{,}255$ test objects, a $1.92$M-object training pool and nested training tiers from $1$K objects up to the full pool. The duplicate audit finds byte-identical training files for $68$ of $2{,}000$ Sketchfab validation and test objects, and at least $13.4\%$ near-identical leakage among GitHub evaluation objects, which are split by object rather than by repository.
\section{Evaluating the conversion}
\label{sec:results}
\label{sec:exp:conversion}

We first measure how faithful and how fast the conversion is, against the published one-pass converters Mesh2Splat~\cite{mesh2splat} and mesh2gaussian~\cite{mesh2gaussian} (\cref{sec:results:fidelity}), then what the face correspondence adds beyond an optimized splat (\cref{sec:why}).

\subsection{Fidelity and cost}
\label{sec:results:fidelity}

We convert $20$ Khronos~\cite{khronossamples}, Sketchfab and Smithsonian objects, with every method emitting the same per-object number of Gaussians (median $1.15$M), and render the converted files without optimization from $16$ held-out cameras against unlit Blender Cycles~\cite{blender} renders of the source mesh (\cref{tab:conversion}). Ours reaches a mean LPIPS~\cite{zhang2018unreasonable} of $0.0132$, against $0.0261$ for mesh2gaussian and $0.0347$ for Mesh2Splat, and is better than both on all $20$ objects; Mesh2Splat renders $15$ of them and mesh2gaussian $14$ at least twice the best LPIPS, ours none. Our uniform face-area sampling ablation comes close on the mean ($0.0167$) and is better on $9$ objects, so the lattice is not always the most image-faithful sampler at a matched count. Photometric refinement narrows all gaps: after $1$K steps (about a minute) ours reaches $0.0050$, against $0.0085$ for Mesh2Splat and $0.0088$ for mesh2gaussian, and the baselines need more than four times as many steps to reach our LPIPS; standard 3DGS from random points reaches $0.0077$ after $30$K steps, with $15$--$20\times$ fewer Gaussians. The supplementary material adds 2DGS, a city crop and failure cases.

\begin{table}[t]
 \centering\small
 \setlength{\tabcolsep}{1.9pt}
 \caption{\textbf{Conversion fidelity without refinement.} Means over $20$ objects on $16$ held-out views, every method at our per-object count (median $1.15$M Gaussians). PSNR$_m$: foreground-masked PSNR. CD: symmetric Chamfer distance between Gaussian centers and the source surface, in \% of the object extent. Fail: objects at least twice the best method's LPIPS. Hard: of $9$ format and scale stress assets (\eg Draco~\cite{draco} files, georeferenced offsets, tiny units), those converted in the right frame ($^\ast$frame and color unchecked).}
 \label{tab:conversion}
 \begin{tabular}{@{}lrrrrr@{}}\toprule
 Method & LPIPS$\downarrow$ & PSNR$_m\uparrow$ & CD$\downarrow$ & Fail$\downarrow$ & Hard$\uparrow$ \\\midrule
 Mesh2Splat~\cite{mesh2splat} & $0.0347$ & $22.26$ & $\mathbf{0.093}$ & $15$ & $4$ \\
 mesh2gaussian~\cite{mesh2gaussian} & $0.0261$ & $23.99$ & $0.094$ & $14$ & $9^\ast$ \\
 Ours & $\mathbf{0.0132}$ & $\mathbf{27.70}$ & $0.095$ & $\mathbf{0}$ & $8$ \\\midrule
 \multicolumn{6}{@{}l}{\textit{Ablation}} \\
 Ours, uniform sampling & $0.0167$ & $27.20$ & $0.094$ & $0$ & -- \\\bottomrule
 \end{tabular}
\end{table}

\PAR{Speed.} On the same $20$ objects at matched counts and one RTX~6000 Ada, our fused GPU kernel emits the lattice, without the CPU density analysis, in a median $1.4$\,ms, against $13.9$\,ms for Mesh2Splat by its own timer ($2.6$\,s for its whole process) and $179$\,ms for mesh2gaussian; its aggregate throughput is close to Mesh2Splat's, as two multi-primitive objects take $237$ and $39$\,ms. The full auto recipe, with its density analysis, runs on four CPU threads in a median $1.9$\,s per object at these matched counts.

\PAR{Reconstruction with exact ground truth.}
\label{subsec:gsrec}
A converted scene can also serve as ground truth for splat reconstruction, with exact color and depth at any held-out pose. We render the LaMAR HGE splat~\cite{lamar} along five registered phone recordings and train five Gaussian-splatting methods on the remaining frames (\cref{tab:recon}). With every $8$th frame held out (easy), gsplat~\cite{gsplat} has the best color, while 3DGS and Scaffold-GS share the best depth metrics; with $5$--$7$\,s stretches held out (hard), every method loses $11$ to $15$\,dB, and no method is best in both color and geometry: 2DGS has the best depth but the worst color, which a benchmark that scores images alone cannot show.

\begin{table}[t]
\centering
\caption{\textbf{Novel-view reconstruction on LaMAR HGE~\cite{lamar}.} Means over five phone sessions at the held-out views of the easy (every 8th frame) and hard (five held-out stretches) splits. LPIPS uses AlexNet. Depth is each model's expected depth against the exact depth of the ground-truth splat; MAE (mean absolute error) is in meters and $\delta_{1.25}$ is the share of pixels within a factor of $1.25$. All methods train for $30$K iterations at their default settings, gsplat set to the original 3DGS values. Best in \textbf{bold}, second \underline{underlined}.}
\label{tab:recon}
\footnotesize
\setlength{\tabcolsep}{2pt}
\begin{tabular*}{\columnwidth}{@{\extracolsep{\fill}} c l ccc ccc}
\toprule
 & \multirow{3}{*}{Method} & \multicolumn{3}{c}{Photometric} & \multicolumn{3}{c}{Depth} \\
\cmidrule(lr){3-5}\cmidrule(lr){6-8}
 & & PSNR & SSIM & LPIPS & AbsRel & MAE & $\delta_{1.25}$ \\
 & & $\uparrow$ & $\uparrow$ & $\downarrow$ & $\downarrow$ & (m) $\downarrow$ & $\uparrow$ \\
\midrule
\multirow{5}{*}{\rotatebox[origin=c]{90}{\scriptsize Easy}}
 & 3DGS~\cite{kerbl3Dgaussians}       & \underline{31.70} & \underline{.949} & \underline{.213} & \textbf{.265} & \underline{1.17} & .613 \\
 & Mip-Splatting~\cite{yu2024mipsplatting} & 25.50 & .910 & .345 & .459 & 2.50 & .332 \\
 & 2DGS~\cite{huang20242dgs}          & 27.77 & .931 & .319 & .294 & 1.53 & .583 \\
 & Scaffold-GS~\cite{scaffoldgs}      & 30.90 & .947 & .235 & .377 & \textbf{1.03} & \textbf{.671} \\
 & gsplat~\cite{gsplat}               & \textbf{32.63} & \textbf{.960} & \textbf{.198} & \underline{.276} & 1.19 & \underline{.616} \\
\midrule
\multirow{5}{*}{\rotatebox[origin=c]{90}{\scriptsize Hard}}
 & 3DGS~\cite{kerbl3Dgaussians}       & 17.47 & \underline{.801} & \underline{.489} & \underline{.715} & \underline{3.09} & .355 \\
 & Mip-Splatting~\cite{yu2024mipsplatting} & 14.32 & .749 & .590 & .816 & 4.05 & .242 \\
 & 2DGS~\cite{huang20242dgs}          & 13.79 & .659 & .606 & \textbf{.649} & \textbf{3.05} & \textbf{.389} \\
 & Scaffold-GS~\cite{scaffoldgs}      & \textbf{18.16} & .788 & .490 & .890 & 3.33 & \underline{.380} \\
 & gsplat~\cite{gsplat}               & \underline{18.14} & \textbf{.822} & \textbf{.464} & .754 & 3.11 & .359 \\
\bottomrule
\end{tabular*}
\end{table}

\subsection{What conversion provides}
\label{sec:why}

An optimized splat reproduces the images it was fit to, while a converted splat also keeps the structure and source data of the mesh. Beyond the color and PBR maps that Mesh2Splat also exports, this gives semantic and instance identifiers and articulated parts, which neither baseline converter provides.

\PAR{Material channels enable relighting.} Base color, roughness, metallic, occlusion and normals are separate channels, so a converted splat can be shaded under new light (\cref{fig:teaser}c). We shade one asset, the Khronos SciFiHelmet~\cite{khronossamples} (about $328$K Gaussians), under four environment lights, each renderer scored against the same renderer shading the mesh attribute buffers. Our channels give LPIPS $0.0291$ against $0.0413$ for those of Mesh2Splat in GS-IR~\cite{liang2024gsir}, and $0.0343$ against $0.0384$ in a fused Gaussian PBR renderer; on a material atlas the two are tied.

\PAR{Semantic and part masks by label transport.}
\label{sec:exp:interior}
Any per-face label of the source mesh reaches every Gaussian by lookup during conversion, with no lifting, extra views or optimization. On a $1.20$M-Gaussian Replica~\cite{straub2019replica} region with per-face instance IDs, over eight held-out views, source lookup reaches an instance mIoU of $0.921$ on labeled mesh pixels, against $0.751$ for the official OccamLGS~\cite{cheng2025occamlgs} implementation, given oracle masks from $16$ views and scored on the same pixels. Scored over full images, which also penalizes label spill past the silhouette, the two reach $0.823$ and $0.672$.
The gap is mostly coverage: source labels cover every sampled surface, while observation and pruning leave OccamLGS with $79.1\%$ of the held-out surface.

\PAR{Structure for simulation: joints and levels of detail.} A simulator moves rigid bodies along joints, and a converted articulated asset carries its part identifiers and source joints, allowing a simulator to pose its Gaussians exactly (\cref{fig:teaser}d). Because the converter samples surfaces rather than views, the inside of a drawer also carries Gaussians when a joint opens it: every one of the $2{,}208$ faces of a shell enclosed by another mesh is covered, as with Mesh2Splat. At city scale the same structure decides what can be rendered at all, since the Berlin scene alone holds $22.0$B Gaussians. A photogrammetry mesh already has the hierarchy that image-based methods build during a large optimization~\cite{kerbl2024hierarchical,ren2024octreegs}, and a renderer loads only the nodes whose geometric error is visible: within $60$\,m of a Maroochydore~\cite{sccmaroochydore} street (a balanced conversion, not the released full-resolution scene), $56.7$K Gaussians at source level $5$ and $31.7$M at the leaves.
\section{Applications}
\label{sec:applications}

Four applications use the corpus scale or exact ground truth.
\subsection{Splat prediction heads}
\label{sec:prediction_heads}
Attaching foundation-model features to a splat usually means rendering views, running 2D encoders and lifting the results back onto the Gaussians, separately for every new splat. A corpus of this size makes it possible to learn that step instead. We lift CLIP~\cite{radford2021clip}, DINOv3~\cite{simeoni2025dinov3} and DeFM~\cite{defm} features from $16$ views onto $98$K objects once, and train a compact network to predict per-Gaussian features, together with a global CLIP embedding for text retrieval. Nested training tiers of $1$K to $98$K Sketchfab and Smithsonian objects, from object lists fixed before the public split, let us measure how much the data scale contributes to performance. Dense predictions are scored by centered cosine, after subtracting each object's mean prediction and target, on $1{,}150$ validation objects, and retrieval by recall at 1 (R@1) for $987$ Cap3D captions~\cite{luo2023cap3d} against $1{,}150$ test objects. The architecture, losses and training schedule are in the supplement.

\begin{figure}[t]
\centering
\includegraphics[width=\linewidth]{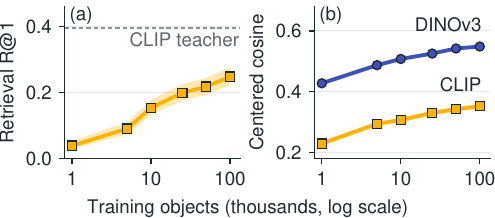}\\[2pt]
\includegraphics[width=\linewidth]{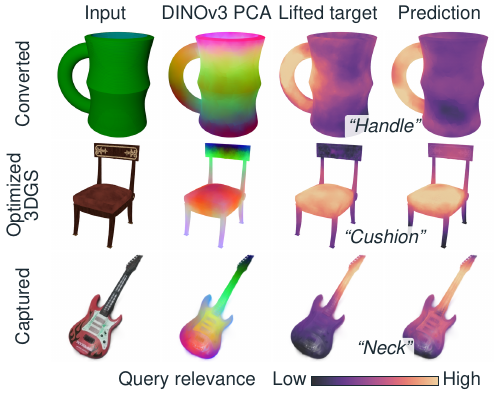}
\vspace{-17pt}
\caption{\textbf{Prediction heads improve with the training tier and annotate held-out splats in one forward pass.} Top: (a)~test retrieval R@1 and (b)~dense centered cosine against the training tier, with $95\%$ intervals; the dashed line is the rendered CLIP~\cite{radford2021clip} teacher. Bottom: from the earlier $98$K checkpoint (R@1 $0.207$), held-out converted, image-optimized and captured (uCO3D~\cite{liu2025uco3d}) splats, with the first three principal components of the predicted DINOv3~\cite{simeoni2025dinov3} features as RGB and the relevance of a text query from the lifted CLIP targets and from the predicted CLIP features.}
\label{fig:mh_scaling}\label{fig:mh_qualitative}
\vspace{-7pt}
\end{figure}

\PAR{Results.}
When every tier trains to convergence (so larger tiers also receive more updates; one seed), test retrieval R@1 rises from $0.040$ with $1$K training objects to $0.248$ with $98$K, against a ceiling of $0.395$ for the rendered CLIP teacher. Meanwhile, dense agreement rises from $0.428$ to $0.549$ for DINOv3 and from $0.230$ to $0.353$ for CLIP (\cref{fig:mh_scaling}). The predicted DINOv3 features follow object parts, a text query highlights the named part, and the heads transfer to image-optimized and captured splats (\cref{fig:mh_qualitative}, bottom).

\subsection{Gaussian pretraining}
\label{sec:app:pretraining}
\begin{figure}[t]
    \centering
    \includegraphics[width=\linewidth]{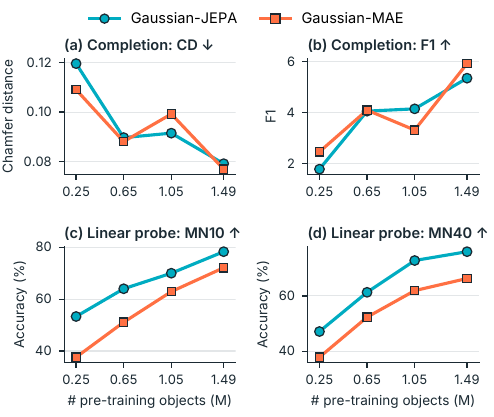}
    \vspace{-22pt}
    \caption{\textbf{Scaling Gaussian pretraining with Splataverse on Gaussian-JEPA~\cite{ren2026gaussianjepa} and Gaussian-MAE~\cite{ma2025shapesplat}.}
    (a)~Shape completion Chamfer distance.
(b)~Shape completion F1 score.
(c)~ModelNet10~\cite{wu2015modelnet} linear probe.
(d)~ModelNet40 linear probe.}
    \label{fig:scaling_curves}
\end{figure}

We pretrain Gaussian-MAE~\cite{ma2025shapesplat} and Gaussian-JEPA~\cite{ren2026gaussianjepa} with ViT encoders from scratch for $10$ epochs on four nested subsets of the quality-filtered collection, from $0.25$M to $1.49$M objects, and evaluate the frozen encoders. \Cref{fig:scaling_curves} shows four measures. (a)~The completion Chamfer distance falls from $0.1195$ to $0.0792$ for Gaussian-JEPA and from $0.1090$ to $0.0770$ for Gaussian-MAE. (b)~The completion F1 rises from $1.79\%$ to $5.35\%$ and from $2.47\%$ to $5.92\%$; Gaussian-MAE dips to $3.32\%$ at $1.05$M objects. (c)~The ModelNet10~\cite{wu2015modelnet} linear probe rises at every tier, from $53.3\%$ to $78.3\%$ and from $37.6\%$ to $72.1\%$. (d)~The ModelNet40 linear probe also rises at every tier, from $47.1\%$ to $76.0\%$ and from $37.8\%$ to $66.3\%$; on both probes, Gaussian-JEPA leads at every tier. Supplementary \cref{tab:scaling_pretrain} lists all numbers.

\subsection{Generalizable dexterous manipulation}
\label{sec:app:robot}

\begin{figure}[t]
    \centering
    \includegraphics[width=\columnwidth]{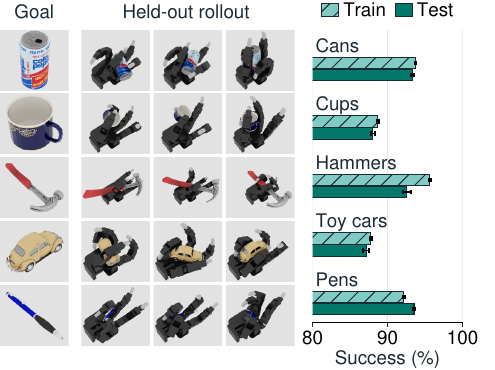} %
    \vspace{-22pt}
    \caption{\textbf{Category-level in-hand reorientation on unseen objects.} Per category, the goal image with the category-specific target orientation, a rollout of the policy on a held-out instance (first, middle and last frame), and success rates (\%) for image-goal policies~\cite{bhardwaj2026goaldex} trained on $32$ objects per category and evaluated on those objects and on $8$ unseen held-out instances (mean and standard deviation over evaluation seeds). Mean success is $91.6\%$ on training and $90.9\%$ on held-out objects.}
    \label{fig:dex_plots}\label{fig:dex_rollouts}
    \vspace{-7pt}
\end{figure}

Gaussian-splat rendering provides photorealistic observations for learning dexterous in-hand reorientation~\cite{bhardwaj2026goaldex,bhardwaj2026viserdex}, but prior demonstrations use few objects. The scale of Splataverse lets us ask whether visual policies trained on many instances of a category generalize to unseen instances. We consider image-goal-conditioned in-hand reorientation following~\cite{bhardwaj2026goaldex}. Using the CLIP prediction head of~\cref{sec:prediction_heads}, we retrieve $40$ objects for each of five everyday categories from the Splataverse-Sketchfab split and divide them into $32$ training and $8$ held-out instances. Each category has one semantic target orientation, such as upright for cups (\cref{fig:dex_rollouts}).

\PAR{Results.} Image-based policies are trained with reinforcement learning on the training objects and evaluated on held-out ones. Mean success falls only from $91.6\%$ on the training objects to $90.9\%$ on held-out objects (\cref{fig:dex_plots}). The train-to-test gap stays below $0.7$ points for cans, cups and toy cars, hammers drop $3.1$ points, and held-out pens exceed the training set ($93.5\%$ vs.\ $92.2\%$). Splataverse category collections thus support policies that generalize to unseen instances; we have not yet compared against fewer training objects.

\subsection{Visual SLAM}
\label{subsec:slam}
Real-world SLAM benchmarks measure accuracy against a reference that is itself an estimate (GNSS/INS, laser scans, motion capture), whose error sets the floor below which methods cannot be told apart. Synthetic benchmarks have exact poses, but in scenes that were modeled rather than captured. A converted city combines both: real geometry and texture from photogrammetry, with the exact pose and depth of every rendered frame.%

\begin{figure}
\vspace{-5pt}
    \centering
\hspace*{-8pt}
\includegraphics[width=0.95\linewidth]{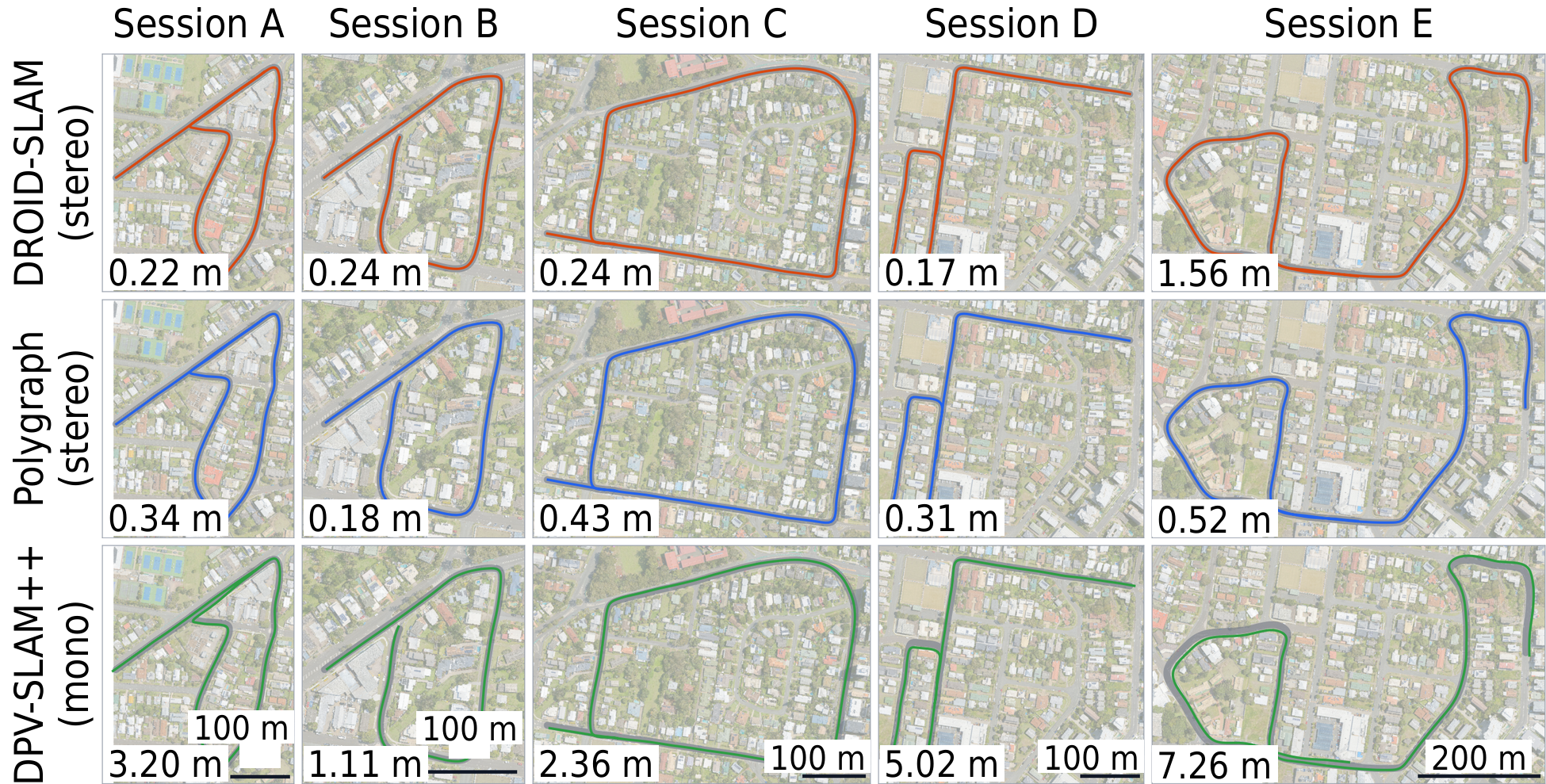}
\vspace{-8pt}
    \caption{\textbf{Visual benchmarking.}
Trajectory estimation on Caloundra. Columns are the five sessions (A--E); each cell shows the exact ground truth (gray) and the estimate (color) over the floor plan, after the per-session alignment of \cref{tab:slam} with ATE RMSE in meters.}
    \label{fig:visual_benchmarking}
    \vspace{-12pt}
\end{figure}

\PAR{Benchmark.} From the $15.19$B-Gaussian Caloundra scene (\cref{sec:dataset:city}) we render $5$ sessions with a KITTI-like stereo rig~\cite{kitti}, each in its own frame and overlapping the others along $32$--$77\%$ of its length, so a method must register them from images alone. We evaluate sparse-feature, learned, splat-based, multi-session and pose-graph systems~\cite{orbslam3,vins,droid,dpv,gigaslam,orbslamatlas,maplab2,lim2026loop,Polygraph} and report the absolute trajectory error (ATE RMSE) after per-session alignment~\cite{Polygraph}; construction, settings and an anchoring metric for multi-session consistency are in \cref{fig:visual_benchmarking} and the supplement.

\PAR{Results.} Stereo methods reach errors several times to an order of magnitude below the monocular ones (\cref{tab:slam}). ORB-SLAM3 and Polygraph on its odometry tie at $0.36$\,m; DROID-SLAM is the most accurate on three sessions but drifts on the longest. Among monocular methods DPV-SLAM++ has the lowest mean ($3.79$\,m), and the splat-based GigaSLAM the highest ($7.47$\,m), so it gains no advantage from its representation. Joint processing need not cost accuracy (ORB-SLAM3 Atlas, $0.35$\,m), but a low per-session error does not imply a consistent map: the maplab variants misplace sessions relative to each other by $8$ to $12$\,m. Any converted mesh yields such a benchmark, though with the baked lighting and static content of its source.

\begin{table}[h]
\centering
\caption{\textbf{Trajectory estimation on Caloundra~\cite{scc2019caloundra}.} ATE RMSE in meters per session (A--E) and mean, after aligning each session's estimate to the exact render poses (SE(3) for metric, Sim(3) for monocular methods). Multi-session methods process all five sessions jointly but are scored per session. Best in \textbf{bold}, second \underline{underlined}, within each group.}
\label{tab:slam}
\footnotesize
\setlength{\tabcolsep}{3pt}
\begin{tabular*}{\columnwidth}{@{\extracolsep{\fill}} c l cccccc}
\toprule
 & \multirow{2}{*}{Method} & \multicolumn{6}{c}{ATE RMSE [m] $\downarrow$} \\
\cmidrule(lr){3-8}
 & & A & B & C & D & E & Avg. \\
\midrule
\multirow{5}{*}{\rotatebox[origin=c]{90}{\scriptsize Mono}}
 & ORB-SLAM3~\cite{orbslam3}   & 6.94 & 2.12 & \textbf{1.43} & 4.04 & 12.57 & 5.42 \\
 & DROID-SLAM~\cite{droid}     & \textbf{1.15} & \underline{1.37} & 15.53 & \textbf{0.79} & \textbf{6.36} & \underline{5.04} \\
 & DPV-SLAM~\cite{dpv}       & 5.57 & \underline{1.37} & 13.13 & 4.45 & 8.35 & 6.57 \\
 & DPV-SLAM++~\cite{dpv}     & \underline{3.20} & \textbf{1.11} & \underline{2.36} & 5.02 & \underline{7.26} & \textbf{3.79} \\
 & GigaSLAM~\cite{gigaslam}       & 5.93 & 8.69 & 8.39 & \underline{2.36} & 11.96 & 7.47 \\
\midrule
\multirow{5}{*}{\rotatebox[origin=c]{90}{\scriptsize Stereo}}
 & ORB-SLAM3~\cite{orbslam3}   & \underline{0.32} & \textbf{0.18} & 0.46 & \underline{0.30} & \textbf{0.52} & \textbf{0.36} \\
 & DROID-SLAM~\cite{droid}     & \textbf{0.22} & \underline{0.24} & \textbf{0.24} & \textbf{0.17} & 1.56 & \underline{0.49} \\
 & VINS-Fusion~\cite{vins}    & 1.01 & 0.43 & 2.16 & 0.77 & \underline{1.29} & 1.13 \\
 & 2GO~\cite{lim2026loop}      & 0.62 & 0.47 & 0.67 & 0.58 & 1.31 & 0.73 \\
 & Polygraph~\cite{Polygraph}  & 0.34 & \textbf{0.18} & \underline{0.43} & 0.31 & \textbf{0.52} & \textbf{0.36} \\
\midrule
\multirow{4}{*}{\rotatebox[origin=c]{90}{\scriptsize Multi-session}}
 & ORB-SLAM3 Atlas~\cite{orbslamatlas} & \textbf{0.35} & \textbf{0.18} & \textbf{0.36} & \textbf{0.27} & \textbf{0.61} & \textbf{0.35} \\
 & Maplab-SP~\cite{maplab2}    & 1.33 & 1.15 & 1.26 & 1.06 & \underline{0.98} & 1.16 \\
 & Maplab-BIN~\cite{maplab2}   & 1.08 & 1.46 & 1.80 & 1.14 & 1.93 & 1.48 \\
 & Polygraph~\cite{Polygraph}  & \underline{0.40} & \underline{0.20} & \underline{0.60} & \underline{0.28} & 1.43 & \underline{0.58} \\
\bottomrule
\end{tabular*}
\end{table}

\section{Conclusion}
\label{sec:conclusion}
We presented Splataverse, a corpus of over $2$ million Gaussian splats, articulated assets and city scenes converted directly from existing meshes. Its converter sets density from the detail of each source face and records where every Gaussian came from, so materials, labels, parts and LOD trees carry into the splats. Four applications, from feature prediction and pretraining to robot learning and SLAM, use the corpus, and converted scenes serve as exact reconstruction ground truth. We hope Splataverse makes Gaussian splats as easy to learn from at scale as the meshes they come from.

\PAR{Limitations.} First, the lattice is not always the most image-faithful sampler at a matched count, and the scalar texel rule under-samples elongated faces and stretched UV maps; $1$K refinement steps close most of the gap, and opt-in edge refinement targets sliver faces. Second, conversion carries over only what the source holds: photogrammetry keeps its baked lighting, and unlabeled meshes gain no semantic ground truth, though the prediction heads of \cref{sec:prediction_heads} can annotate them. Third, $409$K entries are untextured GitHub meshes with only a fallback color; they are marked in the release and kept out of the textured training tiers, and could be textured generatively before conversion.

\PAR{Acknowledgments.} This work was supported by Swiss Federal Railways (SBB) via ETH Mobility Initiative, ETHAR,  funded by the Swiss National Science Foundation (grant number 51NF40\_225155), ETH Zurich (research grant no. 22-2 ETH-47), grants from NVIDIA utilizing NVIDIA RTX A6000s and IsaacLab, and support from Meta through the ETH Zurich Foundation. 
The research leading to these results has received funding from the Horizon Europe programme under grant agreement No. 101298421 (GRAIL project), as well as SNSF Advanced Grant 216260.
This work was partially supported by INSAIT, Sofia University “St. Kliment Ohridski” (Partially funded by the Ministry of Education and Science of Bulgaria’s support for INSAIT as part of the Bulgarian National Roadmap for Research Infrastructure).

\section*{LLM Usage Statement}
LLM-based coding assistants (Claude, Codex, Gemini) were used to help implement experiments, run baselines, script table and plot generators, and to revise the text of the manuscript.
The converter design, the experimental protocol and the claims are the authors' own.
Every reported number is produced by scripts the authors reviewed and was checked against the raw outputs; no results, data or citations were generated by an LLM without verification.
The authors take full responsibility for the content of this paper.

{
    \small
    \bibliographystyle{ieeenat_fullname}
    \bibliography{main}

@String(PAMI = {IEEE TPAMI})

@String(CVPR = {CVPR})

@String(ICCV = {ICCV})

@String(ECCV = {ECCV})

@String(BMVC = {BMVC})

@String(ICASSP = {ICASSP})

@String(ICLR = {ICLR})

@article{kerbl3Dgaussians,
  author  = {Kerbl, Bernhard and Kopanas, Georgios and Leimk{\"u}hler, Thomas and Drettakis, George},
  title   = {{3D} Gaussian Splatting for Real-Time Radiance Field Rendering},
  journal = {ACM Transactions on Graphics},
  volume  = {42},
  number  = {4},
  month   = jul,
  year    = {2023},
  url     = {https://repo-sam.inria.fr/fungraph/3d-gaussian-splatting/}
}

@inproceedings{huang20242dgs,
  author    = {Huang, Binbin and Yu, Zehao and Chen, Anpei and Geiger, Andreas and Gao, Shenghua},
  title     = {{2D} Gaussian Splatting for Geometrically Accurate Radiance Fields},
  booktitle = {ACM SIGGRAPH Conference Papers},
  year      = {2024}
}

@inproceedings{guedon2024sugar,
  author    = {Gu{\'e}don, Antoine and Lepetit, Vincent},
  title     = {{SuGaR}: Surface-Aligned Gaussian Splatting for Efficient {3D} Mesh Reconstruction and High-Quality Mesh Rendering},
  booktitle = {CVPR},
  year      = {2024}
}

@misc{mesh2splat,
  author       = {Scolari, Stefano},
  title        = {{Mesh2Splat}: Fast Mesh to {3D} {Gaussian} Splat Conversion},
  howpublished = {\url{https://github.com/electronicarts/mesh2splat}},
  note         = {Extended version of the author's Master's thesis, KTH, 2024},
  year         = {2025}
}

@misc{mesh2gaussian,
  author       = {{hwanhuh}},
  title        = {{Mesh2GaussianSplatting}: Fast Polygonal Mesh to {Gaussian} Splatting Converter},
  howpublished = {\url{https://github.com/hwanhuh/mesh2gaussian}},
  note         = {Software repository, accessed 2026}
}

@article{waczynska2024games,
  author  = {Waczy{\'n}ska, Joanna and Borycki, Piotr and Tadeja, S{\l}awomir and Tabor, Jacek and Spurek, Przemys{\l}aw},
  title   = {{GaMeS}: Mesh-Based Adapting and Modification of {Gaussian} Splatting},
  journal = {arXiv preprint arXiv:2402.01459},
  year    = {2024}
}

@inproceedings{deitke2023objaverse,
  author    = {Deitke, Matt and Schwenk, Dustin and Salvador, Jordi and Weihs, Luca and Michel, Oscar and VanderBilt, Eli and Schmidt, Ludwig and Ehsani, Kiana and Kembhavi, Aniruddha and Farhadi, Ali},
  title     = {Objaverse: A Universe of Annotated {3D} Objects},
  booktitle = {CVPR},
  year      = {2023}
}

@inproceedings{deitke2023objaversexl,
  author    = {Deitke, Matt and Liu, Ruoshi and Wallingford, Matthew and Ngo, Huong and Michel, Oscar and Kusupati, Aditya and Fan, Alan and Laforte, Christian and Voleti, Vikram and Gadre, Samir Yitzhak and VanderBilt, Eli and Kembhavi, Aniruddha and Vondrick, Carl and Gkioxari, Georgia and Ehsani, Kiana and Schmidt, Ludwig and Farhadi, Ali},
  title     = {Objaverse-{XL}: A Universe of 10{M}+ {3D} Objects},
  booktitle = {Thirty-seventh Conference on Neural Information Processing Systems Datasets and Benchmarks Track},
  year      = {2023},
  url       = {https://openreview.net/forum?id=Sq3CLKJeiz}
}

@article{chang2015shapenet,
  author  = {Chang, Angel X. and Funkhouser, Thomas and Guibas, Leonidas and Hanrahan, Pat and Huang, Qixing and Li, Zimo and Savarese, Silvio and Savva, Manolis and Song, Shuran and Su, Hao and Xiao, Jianxiong and Yi, Li and Yu, Fisher},
  title   = {{ShapeNet}: An Information-Rich {3D} Model Repository},
  journal = {arXiv preprint arXiv:1512.03012},
  year    = {2015}
}

@inproceedings{collins2022abo,
  author    = {Collins, Jasmine and Goel, Shubham and Deng, Kenan and Luthra, Achleshwar and Xu, Leon and Gundogdu, Erhan and Zhang, Xi and Yago Vicente, Tomas F. and Dideriksen, Thomas and Arora, Himanshu and Guillaumin, Matthieu and Malik, Jitendra},
  title     = {{ABO}: Dataset and Benchmarks for Real-World {3D} Object Understanding},
  booktitle = {CVPR},
  year      = {2022}
}

@misc{smithsonian3d,
  author       = {{Smithsonian Institution}},
  title        = {Smithsonian Open Access: {3D} Digitization},
  howpublished = {\url{https://3d.si.edu}},
  year         = {2020}
}

@inproceedings{luo2023cap3d,
  author    = {Luo, Tiange and Rockwell, Chris and Lee, Honglak and Johnson, Justin},
  title     = {Scalable {3D} Captioning with Pretrained Models},
  booktitle = {NeurIPS},
  year      = {2023}
}

@inproceedings{zhou2024feature3dgs,
  author    = {Zhou, Shijie and Chang, Haoran and Jiang, Sicheng and Fan, Zhiwen and Zhu, Zehao and Xu, Dejia and Chari, Pradyumna and You, Suya and Wang, Zhangyang and Kadambi, Achuta},
  title     = {Feature {3DGS}: Supercharging {3D} {Gaussian} Splatting to Enable Distilled Feature Fields},
  booktitle = {CVPR},
  year      = {2024}
}

@inproceedings{qin2024langsplat,
  author    = {Qin, Minghan and Li, Wanhua and Zhou, Jiawei and Wang, Haoqian and Pfister, Hanspeter},
  title     = {{LangSplat}: {3D} Language {Gaussian} Splatting},
  booktitle = {CVPR},
  year      = {2024}
}

@inproceedings{kerr2023lerf,
  author    = {Kerr, Justin and Kim, Chung Min and Goldberg, Ken and Kanazawa, Angjoo and Tancik, Matthew},
  title     = {{LERF}: Language Embedded Radiance Fields},
  booktitle = {ICCV},
  year      = {2023}
}

@inproceedings{ye2024gaussiangrouping,
  author    = {Ye, Mingqiao and Danelljan, Martin and Yu, Fisher and Ke, Lei},
  title     = {Gaussian Grouping: Segment and Edit Anything in {3D} Scenes},
  booktitle = {ECCV},
  year      = {2024}
}

@inproceedings{radford2021clip,
  author    = {Radford, Alec and Kim, Jong Wook and Hallacy, Chris and Ramesh, Aditya and Goh, Gabriel and Agarwal, Sandhini and Sastry, Girish and Askell, Amanda and Mishkin, Pamela and Clark, Jack and Krueger, Gretchen and Sutskever, Ilya},
  title     = {Learning Transferable Visual Models From Natural Language Supervision},
  booktitle = {ICML},
  year      = {2021}
}

@article{simeoni2025dinov3,
  author  = {Sim{\'e}oni, Oriane and Vo, Huy V. and Seitzer, Maximilian and Baldassarre, Federico and Oquab, Maxime and others},
  title   = {{DINOv3}},
  journal = {Transactions on Machine Learning Research},
  year    = {2026}
}

@inproceedings{zhou2022maskclip,
  author    = {Zhou, Chong and Loy, Chen Change and Dai, Bo},
  title     = {Extract Free Dense Labels from {CLIP}},
  booktitle = {ECCV},
  year      = {2022}
}

@article{defm,
  title   = {{DeFM}: Learning Foundation Representations from Depth for Robotics},
  author  = {Patel, Manthan and Frey, Jonas and Mittal, Mayank and Yang, Fan and Hansson, Alexander and Bar, Amir and Cadena, Cesar and Hutter, Marco},
  journal = {IEEE Transactions on Robotics},
  year    = {2026}
}

@inproceedings{zhao2021pointtransformer,
  author    = {Zhao, Hengshuang and Jiang, Li and Jia, Jiaya and Torr, Philip and Koltun, Vladlen},
  title     = {Point Transformer},
  booktitle = {ICCV},
  year      = {2021}
}

@inproceedings{liu2023openshape,
  author    = {Liu, Minghua and Shi, Ruoxi and Kuang, Kaiming and Zhu, Yinhao and Li, Xuanlin and Han, Shizhong and Cai, Hong and Porikli, Fatih and Su, Hao},
  title     = {{OpenShape}: Scaling Up {3D} Shape Representation Towards Open-World Understanding},
  booktitle = {NeurIPS},
  year      = {2023}
}

@inproceedings{zhou2024uni3d,
  author    = {Zhou, Junsheng and Wang, Jinsheng and Ma, Baorui and Liu, Yu-Shen and Huang, Tiejun and Wang, Xinlong},
  title     = {{Uni3D}: Exploring Unified {3D} Representation at Scale},
  booktitle = {ICLR},
  year      = {2024}
}

@misc{spz,
  author       = {{Niantic}},
  title        = {{SPZ}: A Compressed File Format for {3D} {Gaussian} Splats},
  howpublished = {\url{https://github.com/nianticlabs/spz}},
  year         = {2024}
}

@inproceedings{lin2024vastgaussian,
  author    = {Lin, Jiaqi and Li, Zhihao and Tang, Xiao and Liu, Jianzhuang and Liu, Shiyong and Liu, Jiayue and Lu, Yangdi and Wu, Xiaofei and Xu, Songcen and Yan, Youliang and Yang, Wenming},
  title     = {{VastGaussian}: Vast {3D} {Gaussians} for Large Scene Reconstruction},
  booktitle = {CVPR},
  year      = {2024}
}

@inproceedings{liu2024citygaussian,
  author    = {Liu, Yang and Guan, He and Luo, Chuanchen and Fan, Lue and Wang, Naiyan and Peng, Junran and Zhang, Zhaoxiang},
  title     = {{CityGaussian}: Real-Time High-Quality Large-Scale Scene Rendering with {Gaussians}},
  booktitle = {ECCV},
  year      = {2024}
}

@article{kerbl2024hierarchical,
  author  = {Kerbl, Bernhard and Meuleman, Andreas and Kopanas, Georgios and Wimmer, Michael and Lanvin, Alexandre and Drettakis, George},
  title   = {A Hierarchical {3D} {Gaussian} Representation for Real-Time Rendering of Very Large Datasets},
  journal = {ACM Transactions on Graphics},
  volume  = {43},
  number  = {4},
  year    = {2024}
}

@article{ren2024octreegs,
  author  = {Ren, Kerui and Jiang, Lihan and Lu, Tao and Yu, Mulin and Xu, Linning and Ni, Zhangkai and Dai, Bo},
  title   = {{Octree-GS}: Towards Consistent Real-Time Rendering with {LOD}-Structured {3D} {Gaussians}},
  journal = PAMI,
  year    = {2025}
}

@misc{ogci3s,
  author       = {{Open Geospatial Consortium}},
  title        = {{OGC} Indexed {3D} Scene Layer ({I3S}) and Scene Layer Package Format Specification},
  howpublished = {OGC Community Standard 17-014},
  year         = {2017}
}

@inproceedings{zhang2018unreasonable,
  author    = {Zhang, Richard and Isola, Phillip and Efros, Alexei A. and Shechtman, Eli and Wang, Oliver},
  title     = {The Unreasonable Effectiveness of Deep Features as a Perceptual Metric},
  booktitle = {CVPR},
  year      = {2018}
}

@inproceedings{dhaouadi2026orthotrack,
  title     = {{OrthoTrack}: Continuous 6-{DoF} {UAV} Trajectory Estimation via Orthophoto-Anchored Tracking},
  author    = {Dhaouadi, Oussema and Bauer, Zuria and Meier, Johannes and Wysocki, Olaf and Pollefeys, Marc and Cremers, Daniel},
  booktitle = {European Conference on Computer Vision (ECCV)},
  year      = {2026}
}

@inproceedings{sattler2018benchmarking,
  author    = {Sattler, Torsten and Maddern, Will and Toft, Carl and Torii, Akihiko and Hammarstrand, Lars and Stenborg, Erik and Safari, Daniel and Okutomi, Masatoshi and Pollefeys, Marc and Sivic, Josef and Kahl, Fredrik and Pajdla, Tomas},
  title     = {Benchmarking {6DOF} Outdoor Visual Localization in Changing Conditions},
  booktitle = {CVPR},
  year      = {2018}
}

@inproceedings{panek2022meshloc,
  author    = {Panek, Vojtech and Kukelova, Zuzana and Sattler, Torsten},
  title     = {{MeshLoc}: Mesh-Based Visual Localization},
  booktitle = {ECCV},
  year      = {2022}
}

@inproceedings{pfister2000surfels,
  author    = {Pfister, Hanspeter and Zwicker, Matthias and van Baar, Jeroen and Gross, Markus},
  title     = {Surfels: Surface Elements as Rendering Primitives},
  booktitle = {SIGGRAPH},
  year      = {2000}
}

@inproceedings{rusinkiewicz2000qsplat,
  author    = {Rusinkiewicz, Szymon and Levoy, Marc},
  title     = {{QSplat}: A Multiresolution Point Rendering System for Large Meshes},
  booktitle = {SIGGRAPH},
  year      = {2000}
}

@inproceedings{zwicker2001surface,
  author    = {Zwicker, Matthias and Pfister, Hanspeter and van Baar, Jeroen and Gross, Markus},
  title     = {Surface Splatting},
  booktitle = {SIGGRAPH},
  year      = {2001}
}

@article{zwicker2002ewa,
  author  = {Zwicker, Matthias and Pfister, Hanspeter and van Baar, Jeroen and Gross, Markus},
  title   = {{EWA} Splatting},
  journal = {IEEE Transactions on Visualization and Computer Graphics},
  volume  = {8},
  number  = {3},
  pages   = {223--238},
  year    = {2002}
}

@inproceedings{yu2024mipsplatting,
  author    = {Yu, Zehao and Chen, Anpei and Huang, Binbin and Sattler, Torsten and Geiger, Andreas},
  title     = {Mip-Splatting: Alias-Free {3D} {Gaussian} Splatting},
  booktitle = {CVPR},
  year      = {2024}
}

@inproceedings{zhang2024gaussiancube,
  author    = {Zhang, Bowen and Cheng, Yiji and Yang, Jiaolong and Wang, Chunyu and Zhao, Feng and Tang, Yansong and Chen, Dong and Guo, Baining},
  title     = {{GaussianCube}: A Structured and Explicit Radiance Representation for {3D} Generative Modeling},
  booktitle = {NeurIPS},
  year      = {2024}
}

@inproceedings{ma2025shapesplat,
  author    = {Ma, Qi and Li, Yue and Ren, Bin and Sebe, Nicu and Konukoglu, Ender and Gevers, Theo and Van Gool, Luc and Paudel, Danda Pani},
  title     = {{ShapeSplat}: A Large-scale Dataset of {Gaussian} Splats and Their Self-Supervised Pretraining},
  booktitle = {International Conference on 3D Vision (3DV)},
  year      = {2025}
}

@inproceedings{liu2025uco3d,
  author    = {Liu, Xingchen and Tayal, Piyush and Wang, Jianyuan and Zarzar, Jesus and Monnier, Tom and Tertikas, Konstantinos and Duan, Jiali and Toisoul, Antoine and Zhang, Jason Y. and Neverova, Natalia and Vedaldi, Andrea and Shapovalov, Roman and Novotny, David},
  title     = {{UnCommon} Objects in {3D}},
  booktitle = {CVPR},
  year      = {2025}
}

@inproceedings{li2025scenesplat,
  author    = {Li, Yue and Ma, Qi and Yang, Runyi and Li, Huapeng and Ma, Mengjiao and Ren, Bin and Popovic, Nikola and Sebe, Nicu and Konukoglu, Ender and Gevers, Theo and Van Gool, Luc and Oswald, Martin R. and Paudel, Danda Pani},
  title     = {{SceneSplat}: {Gaussian} Splatting-based Scene Understanding with Vision-Language Pretraining},
  booktitle = {ICCV},
  year      = {2025}
}

@article{wang2026tableverse,
  author  = {Wang, Boyuan and Zhang, Yue and Xue, Xutao and Song, Xueyu and Sun, Yu},
  title   = {{TableVerse}: A Large-scale Tabletop Dataset with Real-world Grounded Layouts for Generalizable Manipulation},
  journal = {arXiv preprint arXiv:2607.21017},
  year    = {2026}
}

@article{orbslam3,
  author  = {Campos, Carlos and Elvira, Richard and Rodr{\'\i}guez, Juan J. G{\'o}mez and Montiel, Jos{\'e} M. M. and Tard{\'o}s, Juan D.},
  title   = {{ORB-SLAM3}: An Accurate Open-Source Library for Visual, Visual-Inertial, and Multimap {SLAM}},
  journal = {IEEE Transactions on Robotics},
  volume  = {37},
  number  = {6},
  pages   = {1874--1890},
  year    = {2021}
}

@inproceedings{droid,
  author    = {Teed, Zachary and Deng, Jia},
  title     = {{DROID-SLAM}: Deep Visual {SLAM} for Monocular, Stereo, and {RGB-D} Cameras},
  booktitle = {NeurIPS},
  year      = {2021}
}

@article{maplab2,
  author  = {Cramariuc, Andrei and Bernreiter, Lukas and Tschopp, Florian and Fehr, Marius and Reijgwart, Victor and Nieto, Juan and Siegwart, Roland and Cadena, Cesar},
  title   = {maplab 2.0 -- A Modular and Multi-Modal Mapping Framework},
  journal = {IEEE Robotics and Automation Letters},
  volume  = {8},
  number  = {2},
  pages   = {520--527},
  year    = {2023}
}

@article{lim2026loop,
 author = {Lim, Tian Yi and Sun, Boyang and Pollefeys, Marc and Blum, Hermann},
 title = {Loop Closure from Two Views: Revisiting {PGO} for Scalable Trajectory Estimation through Monocular Priors},
 journal = {IEEE Robotics and Automation Letters},
 year = {2026},
 publisher = {IEEE}
}

@article{Polygraph,
  author  = {Lukovic, Petar and Lim, Tian Yi and Pollefeys, Marc and Speciale, Pablo and Blum, Hermann and Bauer, Zuria},
  title   = {{Polygraph}: Large-Scale Multi-Session Trajectory Optimization using Pose Graphs},
  journal = {arXiv preprint arXiv:2611.21163},
  year    = {2026}
}

@inproceedings{artvip2026,
  title     = {{ArtVIP}: Articulated Digital Assets of Visual Realism, Modular Interaction, and Physical Fidelity for Robot Learning},
  author    = {Jin, Zhao and Che, Zhengping and Li, Tao and Zhao, Zhen and Wu, Kun and Zhang, Yuheng and Zhao, Yinuo and Liu, Zehui and Zhang, Qiang and Ju, Xiaozhu and Tian, Jing and Xue, Yousong and Tang, Jian},
  booktitle = {ICLR},
  year      = {2026}
}

@inproceedings{liu2026gmr,
 author = {Liu, Xinpeng and Okura, Fumio},
 title = {{Gaussian} Mesh Renderer for Lightweight Differentiable Rendering},
 booktitle = {ICASSP},
 year = {2026}
}

@inproceedings{li2026chorus,
 author = {Li, Yue and Ma, Qi and Yang, Runyi and Ma, Mengjiao and Ren, Bin and Popovic, Nikola and Sebe, Nicu and Gevers, Theo and Van Gool, Luc and Paudel, Danda Pani and Oswald, Martin R.},
 title = {{Chorus}: Multi-Teacher Pretraining for Holistic {3D Gaussian} Scene Encoding},
 booktitle = {CVPR},
 year = {2026},
 pages = {21431--21442}
}

@inproceedings{ma2025scenesplatpp,
 author = {Ma, Mengjiao and Ma, Qi and Li, Yue and Cheng, Jiahuan and Yang, Runyi and Ren, Bin and Popovic, Nikola and Wei, Mingqiang and Sebe, Nicu and Konukoglu, Ender and Van Gool, Luc and Gevers, Theo and Oswald, Martin R. and Paudel, Danda Pani},
 title = {{SceneSplat++}: A Large Dataset and Comprehensive Benchmark for Language {Gaussian} Splatting},
 booktitle = {NeurIPS Datasets and Benchmarks},
 year = {2025}
}

@inproceedings{shao2024splattingavatar,
 author = {Shao, Zhijing and Wang, Zhaolong and Li, Zhuang and Wang, Duotun and Lin, Xiangru and Zhang, Yu and Fan, Mingming and Wang, Zeyu},
 title = {{SplattingAvatar}: Realistic Real-Time Human Avatars with Mesh-Embedded {Gaussian} Splatting},
 booktitle = {CVPR},
 year = {2024}
}

@inproceedings{ma2025mags,
 author = {Ma, Shaojie and Luo, Yawei and Yang, Wei and Yang, Yi},
 title = {{MaGS}: Reconstructing and Simulating Dynamic {3D} Objects with Mesh-adsorbed {Gaussian} Splatting},
 booktitle = {ICCV},
 year = {2025}
}

@inproceedings{liang2024gsir,
 author = {Liang, Zhihao and Zhang, Qi and Feng, Ying and Shan, Ying and Jia, Kui},
 title = {{GS-IR}: {3D} Gaussian Splatting for Inverse Rendering},
 booktitle = {CVPR},
 pages = {21644--21653},
 year = {2024}
}

@inproceedings{cheng2025occamlgs,
 author = {Cheng, Jiahuan and Zaech, Jan-Nico and Van Gool, Luc and Paudel, Danda Pani},
 title = {Occam's {LGS}: An Efficient Approach for Language Gaussian Splatting},
 booktitle = {BMVC},
 year = {2025}
}

@inproceedings{bhardwaj2026goaldex,
  title     = {GoalDex: Learning Image-Goal-Conditioned Policies for Dexterous In-Hand Manipulation},
  author    = {Bhardwaj, Arjun and Mittal, Mayank and Wilder-Smith, Maximum and Patil, Vaishakh and Hutter, Marco},
  booktitle = {Conference on Robot Learning (CoRL)},
  year      = {2026}
}

@inproceedings{bhardwaj2026viserdex,
  author    = {Arjun Bhardwaj and Maximum Wilder-Smith and Mayank Mittal and Vaishakh Patil and Marco Hutter},
  title     = {{ViserDex}: Visual Sim-to-Real for Robust Dexterous In-hand Reorientation},
  booktitle = {Proceedings of Robotics: Science and Systems},
  year      = {2026},
  address   = {Sydney, Australia},
  month     = {July},
  doi       = {10.15607/RSS.2026.XXII.150}
}

@article{ren2026gaussianjepa,
  title   = {Gaussian-JEPA: Joint-Embedding Predictive Learning for 3D Gaussian Splats},
  author  = {Ren, Bin and Ma, Qi and Li, Yue and Han, Zongyan and Li, Yidi and Fu, Yuqian and Anwer, Rao Muhammad and Gevers, Theo and Khan, Fahad Shahbaz and Khan, Salman},
  journal = {arXiv preprint arXiv:2608.15651},
  year    = {2026}
}

@misc{helsinki2017mesh,
  author       = {{City of Helsinki}},
  title        = {Helsinki {3D} City Model: Reality Mesh 2017},
  howpublished = {\url{https://kartta.hel.fi/3d/mesh/Helsinki_2017/}},
  year         = {2017}
}

@inproceedings{wu2023omniobject3d,
  title={OmniObject3D: Large-Vocabulary 3D Object Dataset for Realistic Perception, Reconstruction and Generation},
  author={Wu, Tong and Zhang, Jiarui and Fu, Xiao and Wang, Yuxin and Ren, Jiawei and Pan, Liang and Wu, Wayne and Yang, Lei and Wang, Jiaqi and Qian, Chen and Lin, Dahua and Liu, Ziwei},
  booktitle={Proceedings of the IEEE/CVF Conference on Computer Vision and Pattern Recognition (CVPR)},
  year={2023}
}

@inproceedings{lin2025depthanything3,
  title={Depth Anything 3: Recovering the Visual Space from Any Views},
  author={Lin, Haotong and Chen, Sili and Liew, Jun Hao and Chen, Donny Y. and Li, Zhenyu and Zhao, Yang and Peng, Sida and Guo, Hengkai and Zhou, Xiaowei and Shi, Guang and Feng, Jiashi and Kang, Bingyi},
  booktitle={ICLR},
  year={2026}
}

@article{gigaslam,
  title   = {{GigaSLAM}: Large-Scale Monocular {SLAM} with Hierarchical {Gaussian} Splats},
  author  = {Deng, Kai and Zhang, Yigong and Yang, Jian and Xie, Jin},
  journal = {arXiv preprint arXiv:2503.08071},
  year    = {2025}
}

@inproceedings{kitti,
  author = {Andreas Geiger and Philip Lenz and Raquel Urtasun},
  title = {Are we ready for Autonomous Driving? The KITTI Vision Benchmark Suite},
  booktitle = {Conference on Computer Vision and Pattern Recognition (CVPR)},
  year = {2012}
}

@inproceedings{orbslamatlas,
  title     = {{ORBSLAM-Atlas}: A Robust and Accurate Multi-Map System},
  author    = {Elvira, Richard and Tard{\'o}s, Juan D. and Montiel, J. M. M.},
  booktitle = {IEEE/RSJ International Conference on Intelligent Robots and Systems (IROS)},
  pages     = {6253--6259},
  year      = {2019}
}

@article{vins,
  author  = {Qin, Tong and Pan, Jie and Cao, Shaozu and Shen, Shaojie},
  title   = {A General Optimization-based Framework for Local Odometry Estimation with Multiple Sensors},
  journal = {arXiv preprint arXiv:1901.03638},
  year    = {2019}
}

@inproceedings{dpv,
  title     = {Deep Patch Visual {SLAM}},
  author    = {Lipson, Lahav and Teed, Zachary and Deng, Jia},
  booktitle = {ECCV},
  pages     = {424--440},
  year      = {2024}
}

@inproceedings{scaffoldgs,
  title     = {Scaffold-{GS}: Structured {3D} {G}aussians for View-Adaptive Rendering},
  author    = {Lu, Tao and Yu, Mulin and Xu, Linning and Xiangli, Yuanbo and Wang, Limin and Lin, Dahua and Dai, Bo},
  booktitle = {Proceedings of the IEEE/CVF Conference on Computer Vision and Pattern Recognition (CVPR)},
  year      = {2024},
  eprint    = {2312.00109},
  archivePrefix = {arXiv}
}

@article{gsplat,
  title   = {gsplat: An Open-Source Library for {G}aussian Splatting},
  author  = {Ye, Vickie and Li, Ruilong and Kerr, Justin and Turkulainen, Matias and Yi, Brent and Pan, Zhuoyang and Seiskari, Otto and Ye, Jianbo and Hu, Jeffrey and Tancik, Matthew and Kanazawa, Angjoo},
  journal = {Journal of Machine Learning Research},
  volume  = {26},
  number  = {34},
  pages   = {1--17},
  year    = {2025}
}

@inproceedings{lamar,
  title     = {{LaMAR}: Benchmarking Localization and Mapping for Augmented Reality},
  author    = {Sarlin, Paul-Edouard and Dusmanu, Mihai and Sch{\"o}nberger, Johannes L. and Speciale, Pablo and Gruber, Lukas and Larsson, Viktor and Miksik, Ondrej and Pollefeys, Marc},
  booktitle = {European Conference on Computer Vision (ECCV)},
  year      = {2022}
}

@misc{scc2019caloundra,
  author       = {{Sunshine Coast Council}},
  title        = {{3D} Regional Model: Caloundra},
  howpublished = {\url{https://tiles-ap1.arcgis.com/YQyt7djuXN7rQyg4/arcgis/rest/services/3D_Regional_Model_Caloundra/SceneServer}},
  note         = {Captured 2019, CC BY 3.0 AU},
  year         = {2019}
}

@misc{blender,
  author = {{Blender Online Community}},
  title = {Blender -- a {3D} modelling and rendering package},
  howpublished = {\url{https://www.blender.org}},
  organization = {Blender Foundation},
  year = {2024}
}

@article{straub2019replica,
  title   = {The {Replica} Dataset: A Digital Replica of Indoor Spaces},
  author  = {Straub, Julian and Whelan, Thomas and Ma, Lingni and Chen, Yufan and Wijmans, Erik and Green, Simon and Engel, Jakob J. and Mur-Artal, Raul and Ren, Carl and Verma, Shobhit and others},
  journal = {arXiv preprint arXiv:1906.05797},
  year    = {2019}
}

@inproceedings{wu2015modelnet,
  title     = {{3D} {ShapeNets}: A Deep Representation for Volumetric Shapes},
  author    = {Wu, Zhirong and Song, Shuran and Khosla, Aditya and Yu, Fisher and Zhang, Linguang and Tang, Xiaoou and Xiao, Jianxiong},
  booktitle = {CVPR},
  year      = {2015}
}

@misc{khronosgltf,
  author       = {{Khronos Group}},
  title        = {{glTF} 2.0 Specification},
  howpublished = {\url{https://registry.khronos.org/glTF/specs/2.0/glTF-2.0.html}},
  year         = {2021}
}

@misc{khronossamples,
  author       = {{Khronos Group}},
  title        = {{glTF} Sample Assets},
  howpublished = {\url{https://github.com/KhronosGroup/glTF-Sample-Assets}},
  note         = {Accessed 2026}
}

@misc{ogc3dtiles,
  author       = {{Open Geospatial Consortium}},
  title        = {{3D} Tiles Specification},
  howpublished = {OGC Community Standard 18-053r2},
  year         = {2019}
}

@misc{openusd,
  author       = {{Pixar Animation Studios}},
  title        = {Universal Scene Description ({OpenUSD})},
  howpublished = {\url{https://openusd.org}},
  note         = {Accessed 2026}
}

@misc{sccmaroochydore,
  author       = {{Sunshine Coast Council}},
  title        = {{3D} Regional Model: Maroochydore Street Level},
  howpublished = {\url{https://tiles-ap1.arcgis.com/YQyt7djuXN7rQyg4/arcgis/rest/services/3D_Regional_Model_Maroochydore_Street_Level/SceneServer}},
  note         = {CC BY 3.0 AU, accessed 2026}
}

@misc{draco,
  author       = {{Google}},
  title        = {Draco: {3D} Data Compression},
  howpublished = {\url{https://github.com/google/draco}},
  note         = {Accessed 2026}
}
}

\clearpage
\setcounter{page}{1}
\maketitlesupplementary
\renewcommand{\topfraction}{0.9}
\renewcommand{\bottomfraction}{0.8}
\renewcommand{\textfraction}{0.07}
\renewcommand{\floatpagefraction}{0.75}
\renewcommand{\dbltopfraction}{0.9}
\renewcommand{\dblfloatpagefraction}{0.5}
\setcounter{topnumber}{3}
\setcounter{bottomnumber}{2}
\setcounter{totalnumber}{5}
\setcounter{dbltopnumber}{3}
\widowpenalty=10000
\clubpenalty=10000
\displaywidowpenalty=10000

\FloatBarrier
\section{Conversion details}
\label{sec:suppl:method}

\begin{figure*}[tp]
    \centering
    \includegraphics[width=\textwidth]{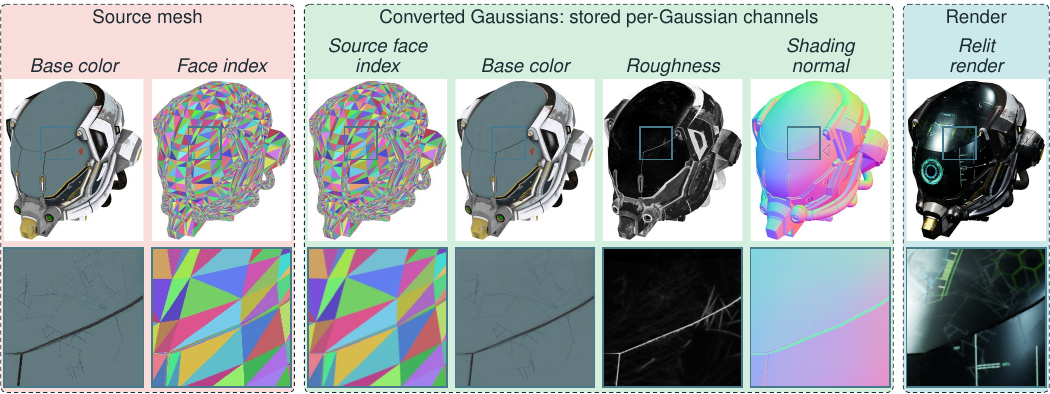} %
    \caption{\textbf{One asset through the pipeline}, the Khronos DamagedHelmet ($15{,}452$ source faces), shown from one camera with a zoom of the boxed region below. Left (stage 1): the source mesh's base-color texture and its faces, each in a hashed color. Middle (stage 2): channels stored on the $26.63$M converted Gaussians, rendered with the same rasterizer: the recorded source face index with the same hash, base color, roughness and the shading normal. Right: the Gaussians relit from their stored material channels. The face-index panels agree face by face. Blended colors appear only where discs of neighboring faces overlap in the image. This asset is converted uncapped, at the texel scale of every material texel without the source-detail analysis of the balanced mode, with cell-shaped Gaussians and the optional vertex shading normals.}
    \label{fig:suppl:example}
\end{figure*}

This section collects implementation details of the converter in \cref{sec:method}, and \cref{fig:suppl:example} follows one asset through the pipeline.

\subsection{Texel-scale rule and footprints}
\label{sec:suppl:texel_rule}
With $\ell_f=0$, \cref{eq:spacing} reduces to $\hat h_f=\min(s\,\delta_f,D/128)$.

A finely textured face has a small $\delta_f$ and receives dense samples, and a face stretched over few texels has a large $\delta_f$ and needs few. Faces with degenerate UVs use the median texel scale of the valid faces. Meshes without authored UVs receive a synthesized per-face atlas, so their sampling density is proportional to surface area. The export record distinguishes these fallbacks (\cref{sec:method:export}).

The texel scale is a scalar summary of each face and does not see whether a texture actually contains detail at that resolution. The balanced mode therefore adds a one-pass analysis of the source detail on the CPU. A geometric limit caps the spacing at the object's largest extent divided by $128$. For the base-color texture and each available material map, the analysis builds a mip pyramid and chooses the coarsest level whose sampled band energy stays below a root-mean-square value of $0.03$ in normalized channel units. The finest spacing required by the geometry or by any analyzed map sets the face's lattice. This threshold controls a source-detail proxy, not a perceptual error.

\begin{figure}[tbp]
    \centering
    \includegraphics[width=\linewidth]{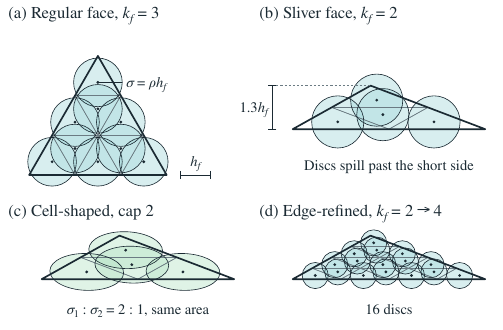} %
    \caption{\textbf{Lattice sampling and footprints} (1-$\sigma$ outlines, computed with the released converter code). (a) A regular face with $k_f=3$ receives $9$ round discs at its sub-triangle centroids. (b) On a sliver face, round discs spill past the short side and under-sample the long one. (c) Cell-shaped Gaussians, which the converter uses, follow each sub-triangle's shape with an axis ratio capped at $2$, at the same count and footprint area. On a regular face they are the discs of (a). (d) The optional edge refinement raises the sliver's lattice from $2$ to $4$.}
    \label{fig:sampling}
\end{figure}

Each face receives the lattice of \cref{eq:kf}. The samples are the centroids of its $k_f^2$ congruent sub-triangles (\cref{fig:sampling}a), and $h_f=\sqrt{A_f}/k_f$ is the face's sample spacing, for an equilateral face proportional to the distance between neighboring samples.

The two constants tie the Gaussian footprint to the texture. Each Gaussian's tangential standard deviation is $\rho h_f$ with $\rho=0.806$, calibrated on regular patches at opacity $0.99$ so that the background shows through the gaps between samples by at most about $1/255$. Given $\rho$, the spacing factor is $s=\sqrt{2\ln2}/(\pi\rho)$, which places the half-amplitude response of the Gaussian footprint at the Nyquist frequency of the texel scale. The pair is a reproducible default rather than a guarantee: on elongated faces the largest gap between samples exceeds $h_f$, and anisotropic UV maps hold detail in one direction that the scalar $\delta_f$ averages away (\cref{fig:sampling}b; measured in \cref{sec:exp:sampling_limits}).

The two tangential scales make a disc that covers its lattice cell, and the thin third axis follows the face normal, so the Gaussians form a closed surface layer rather than a volume. Equal scales would fit an equilateral cell but over-cover the short direction of an elongated one (\cref{fig:sampling}b). The converter therefore takes the in-plane covariance from the second moments of the sample's sub-triangle, rescales it so that $\sigma_g^1\sigma_g^2=(\rho h_f)^2$ keeps the disc's footprint area, and caps the axis ratio at $2$ (\cref{eq:scale}, \cref{fig:sampling}c). An equilateral cell gives a round disc, and the count does not depend on the shape.

\subsection{Auto mode}
\label{sec:suppl:auto}
The \emph{auto} mode uses the balanced plan of \cref{eq:spacing,eq:kf} at a finer starting resolution and adds the following steps, all on the CPU. Every decision and its measurement is written to a per-asset quality report.
\begin{enumerate}
\item \textbf{Sanitize.} Faces with non-finite corners and exact duplicate faces, including reversed back-to-back copies, are dropped and counted. The mesh is moved to a centered, unit-extent frame, so no threshold depends on source units, and a face map to the source identifiers is kept.
\item \textbf{Analyze and plan.} The texture detail per face is measured once with the balanced mip-band analysis, and the lattice is set as in balanced, but from a geometric limit of $D/512$. If the plan exceeds the Gaussian target, texture density is capped first, then any opt-in refinements are dropped, then the resolution steps down one rung at a time, never below the balanced limit of $D/128$. If even that exceeds the target, the least-degraded plan under a $3$M hard cap is kept and the asset is marked budget-limited.
\item \textbf{Escalate.} Two area fractions are read from the plan, without rendering: faces whose planned spacing exceeds their local feature size (thin parts), and faces whose texture asked for a finer lattice than the Gaussian target allowed (capped texture). If thin parts cover more than $3\%$ of the surface or capped texture more than $10\%$, the resolution is raised uniformly by two ladder steps, up to twice and within the Gaussian target. If thin parts remain and no finer step fits, the asset is flagged.
\item \textbf{Emit.} One CPU emission of the final plan with cell-shaped Gaussians (axis ratio at most $2$), with vertex colors, constant colors and glTF alpha handled as in balanced.
\item \textbf{Materials.} Linear base color, roughness, metallic, occlusion, emissive, material alpha and a shading normal are sampled into per-Gaussian PBR channels.
\end{enumerate}

\paragraph{Evaluation.}
We test auto against balanced and against the same mode started at the balanced limit $D/128$. The $39$ test meshes are Khronos samples, scanned and untextured classics, NeRF-synthetic scenes, a thin-structure scan with $1$M faces, Smithsonian and Sketchfab objects, two SimReady assets and six synthetic stress cases. For each mesh, we render the outputs with gsplat at $768$\,px from $12$ views against an unlit mesh reference and report LPIPS, with ties within $0.002$. The thresholds above were chosen on these meshes. Against balanced, auto is better on $29$ and tied on $2$ of the $31$ meshes balanced converts, and not worse on any. It repairs the inputs on which balanced fails, such as a georeferenced offset of $5.2\times10^6$\,m (LPIPS $0.862\to0.005$), a $10^{-4}$ unit scale ($0.610\to0.007$) and a NaN vertex. Against the same mode started at $D/128$, it is better on $27$ of $38$ meshes, tied on $11$. 

\paragraph{Cost.}
Without rendering, a full auto conversion of these meshes, each at its own Gaussian count, takes a median $0.96$\,s on the CPU, $5.3$\,s at the 90th percentile and $12.7$\,s at most, for a $2$M-face mesh.

\subsection{Color, alpha and correspondence}
\label{sec:suppl:correspondence}
Color is sampled bilinearly from the base-color texture at the sample's interpolated UV coordinate $\bt(\bw_g)$, with the source's wrapping convention, and multiplied by the material's color factor:
\begin{equation}
 \mathbf c_g=\mathcal B\bigl(I,\operatorname{wrap}(\bt(\bw_g))\bigr)\odot\mathbf c_{\mathrm{factor}}.
 \label{eq:suppl:color}
\end{equation}
Opacity is $0.99$ for opaque materials. When a glTF material declares an alpha mode, alpha is sampled at the same UV coordinate: \texttt{MASK} materials drop Gaussians below the material's cutoff, \texttt{BLEND} materials scale their opacity, and \texttt{OPAQUE} materials ignore alpha as the specification requires. This covers cutouts such as foliage cards and partial transparency through opacity, but not refraction or order-dependent blending.

Each Gaussian records its source face $f(g)$, its barycentric weights $\bw_g$ and its UV coordinate (\cref{sec:method}). The label lookup through this record happens at conversion time, whereas rendered label maps also depend on footprints, visibility and compositing, which we evaluate separately (\cref{sec:suppl:alpha_timing}). Material maps are sampled at the same UV coordinate as separate channels, and \cref{sec:suppl:materials} details their layouts and color conventions.

\paragraph{Export record.}
(\cref{fig:pipeline}, stage 3) The standard payload is an SPZ file~\cite{spz} with centers, scales, rotations, opacity and degree-0 color. The correspondence, material channels and identifiers do not fit this payload and are written as additional per-Gaussian channels, together with an export record of the density mode and the UV fallback used. A standard SPZ file alone does not distinguish these cases, so a user selecting data for a task should read the record. Floating-point barycentrics and quantized SPZ positions have finite precision, so identifiers transfer exactly but positions do not round-trip bit for bit (\cref{sec:suppl:precision}).

\paragraph{Articulation.}
Articulated assets are converted per rigid part, and every Gaussian stores its part identifier. Posing a part with rotation $\bR$ and translation $\mathbf d$ moves its Gaussians as $\bx'=\bR\bx+\mathbf d$ and $\bSigma'=\bR\bSigma\bR^\top$, so orientations transform along with positions. A source-node transform $\bA$ that includes scale instead transforms the covariance as $\bA\bSigma\bA^\top$, and the orientation and scales are recovered from the result. For ArtVIP, a USD stage imports the source joint types, axes, pivots and limits, and a URDF input similarly supplies its kinematics alongside per-link splats. A skinned glTF is a different case: its node hierarchy gives links and a rest pose, but no physical joint types or limits, and the converter does not infer them. The Gaussians describe appearance and do not replace a simulator's physics model.

\paragraph{Scene hierarchy.}
The converter keeps the node tree of city-scale photogrammetry instead of merging overlapping levels into one flat scene. It converts each node independently and stores its positions relative to a node origin, which keeps them within the fixed-point range of SPZ, while scene metadata records each node's world transform and coordinate system. At render time, the LOD selector refines a node when its recorded geometric error, expressed through its texel scale, projects to more than $1.5$ pixels. Coverage gaps and reconstruction errors of the source photogrammetry remain properties of the converted scene. Repeated assets in static scenes and very large single meshes have dedicated export paths (\cref{sec:suppl:scenes}).

\subsection{Materials and color conventions}
\label{sec:suppl:materials}
The per-face material sampler stores base color separately from roughness, metallic,
occlusion, emissive and normals. In glTF metallic--roughness textures, green supplies
roughness and blue supplies metallic, multiplied by the corresponding scalar factors.
Occlusion uses its own texture's red channel. Tangent-space normals are decoded from
$[0,1]$ to $[-1,1]$, transformed by the UV tangent/bitangent/normal frame and normalized.
By default this frame is built on the face normal. As an opt-in, the source's own
vertex normals are interpolated with each Gaussian's barycentric weights and
renormalized, and the tangent frame is orthogonalized against that normal, so
relit splats of smooth-shaded meshes shade smoothly rather than faceted. Primitives
without authored vertex normals keep the face normal. Gaussian positions and
shapes still follow the faces, and only the stored shading normal changes.
The material export retains texture-domain base-color values, and the PBR adapters convert
base color from sRGB to linear before shading and convert displayed RGB back to sRGB.
The reported common-shader test evaluates this implemented conversion convention,
not a validation of every source format's color management.

Lighting is supplied to the renderer, not recovered or exported from a mesh's RGB
texture. A photogrammetry texture may already contain baked lighting, and missing
material maps remain missing or use declared defaults. Palette-textured meshes, in which every face maps all
three corners to a single swatch, use the texture as a color lookup rather than
a surface parameterization, so each vertex's swatch is read as a vertex color
instead of averaging the texture. The material export therefore
supports known-material reuse when the source provides it, rather than intrinsic
material or illumination estimation across the whole corpus.

\subsection{Precision of correspondence}
\label{sec:suppl:precision}
Floating-point barycentric
coordinates and quantized SPZ positions have finite precision, so export does not
promise bit-exact positional round-tripping.
Photometric refinement moves centers away from their original sampled positions even
when the stored identifiers stay attached.

\subsection{Backends}
\label{sec:method:gpu}
The GPU backend is a fused Warp kernel that uses closed-form lattice indexing to emit Gaussian parameters and correspondence without materializing the subdivided mesh. A tensor implementation provides a CPU backend. Their conversion times are reported in \cref{tab:suppl:baselines}.

\subsection{Scene instancing and partitioned builds}
\label{sec:suppl:scenes}
Repeated static scene assets are converted once per distinct mesh/material payload and kept as USD references or point instances. Each placement transforms centers
and the full covariance with its affine matrix, and normals with the inverse
transpose.

Large single-mesh scenes can also be built in parts. Every part is planned with
the whole scene's reference extent, so the extent-dependent spacing ceiling and
optional floor match those of an unpartitioned conversion. Parts may be spatial tiles or groups of
materials. Grouping by material lets each worker decode only its own textures. Material groups are re-binned into spatial tiles by source-face centroid, and each tile stores positions relative to its origin.

\subsection{Source formats}
\label{sec:suppl:formats}
\Cref{tab:format_support} lists the source formats the converter accepts, as well as what features each supports. This does assume functional source meshes as fully degenerate meshes or pure point data (such as a point cloud PLY file) will not work.

\begin{table*}[tp]
    \centering
    \small
    \setlength{\tabcolsep}{5pt}
    \caption{\textbf{Source formats accepted by the converter.} \checkmark: supported; $\circ$: partial; --: not available.
    $^{a}$Converted to glTF by headless Blender after resetting any saved pose to the rest pose, then read on the glTF path. PBR maps are those the Blender glTF exporter emits.
    $^{b}$Node hierarchies and skins give links and a rest pose, but no joint type, axis or limits.
    $^{c}$No authored UVs: a per-face atlas is synthesized so that sampling density is proportional to surface area.
    $^{d}$Link textures are reduced to their mean color, and per-vertex colors are kept.
    $^{e}$Base color (UsdPreviewSurface or MDL, with its UV transform) and opacity cutouts only.
    $^{f}$Only where the file stores it and trimesh decodes it.
    $^{g}$Joint type, axis and limits from UsdPhysics. UsdSkel-only rigs give a rest pose, as for glTF.
    Draco-compressed glTF requires a decoded copy. Dataset-specific pipelines additionally convert 3DS, Esri I3S, Cesium 3D Tiles and NVIDIA SimReady packages.}
    \label{tab:format_support}
\begin{tabular}{@{}llcccccc@{}}
\toprule
Format & Extensions & \begin{tabular}[c]{@{}c@{}}Authored\\UVs\end{tabular} & \begin{tabular}[c]{@{}c@{}}Base-color\\texture\end{tabular} & \begin{tabular}[c]{@{}c@{}}PBR\\maps\end{tabular} & \begin{tabular}[c]{@{}c@{}}Vertex\\color\end{tabular} & \begin{tabular}[c]{@{}c@{}}Multi-\\part\end{tabular} & Articulation \\
\midrule
glTF                     & \texttt{.glb}, \texttt{.gltf}                      & \checkmark          & \checkmark          & \checkmark          & \checkmark & \checkmark & $\circ$ \\
FBX               & \texttt{.fbx}                                     & \checkmark          & \checkmark          & $\circ$         & \checkmark & \checkmark & $\circ$ \\
Blender            & \texttt{.blend}                                   & \checkmark          & \checkmark          & $\circ$         & \checkmark & \checkmark & $\circ$ \\
USD                      & \texttt{.usd}, \texttt{.usda}, \texttt{.usdc}     & \checkmark          & \checkmark          & $\circ$         & \checkmark & \checkmark & \checkmark\\
URDF / xacro             & \texttt{.urdf}, \texttt{.xacro}                   & --$^{c}$            & --$^{d}$            & --                  & \checkmark & \checkmark & \checkmark \\
\midrule
OBJ                      & \texttt{.obj}                                     & \checkmark          & \checkmark          & --                  & \checkmark & \checkmark & -- \\
COLLADA                  & \texttt{.dae}, \texttt{.zae}                      & $\circ$         & $\circ$         & --                  & $\circ$ & \checkmark & -- \\
PLY                      & \texttt{.ply}                                     & $\circ$         & $\circ$         & --                  & \checkmark & --         & -- \\
OFF                      & \texttt{.off}                                     & --$^{c}$            & --                  & --                  & $\circ$ & --        & -- \\
STL                      & \texttt{.stl}                                     & --$^{c}$            & --                  & --                  & --         & --         & -- \\
Other trimesh formats    & \texttt{.3mf}, \texttt{.3dxml}, \texttt{.ctm},     & $\circ$         & $\circ$         & --                  & $\circ$ & $\circ$ & -- \\
                         & \texttt{.xaml}, \texttt{.step}, \texttt{.stp}, \texttt{.xyz} & & & & & & \\
\bottomrule
\end{tabular}
\end{table*}

\section{Dataset details}
\label{sec:suppl:sources}

\subsection{Composition}
\begin{figure}[tbp]
 \centering
 \includegraphics[width=\linewidth]{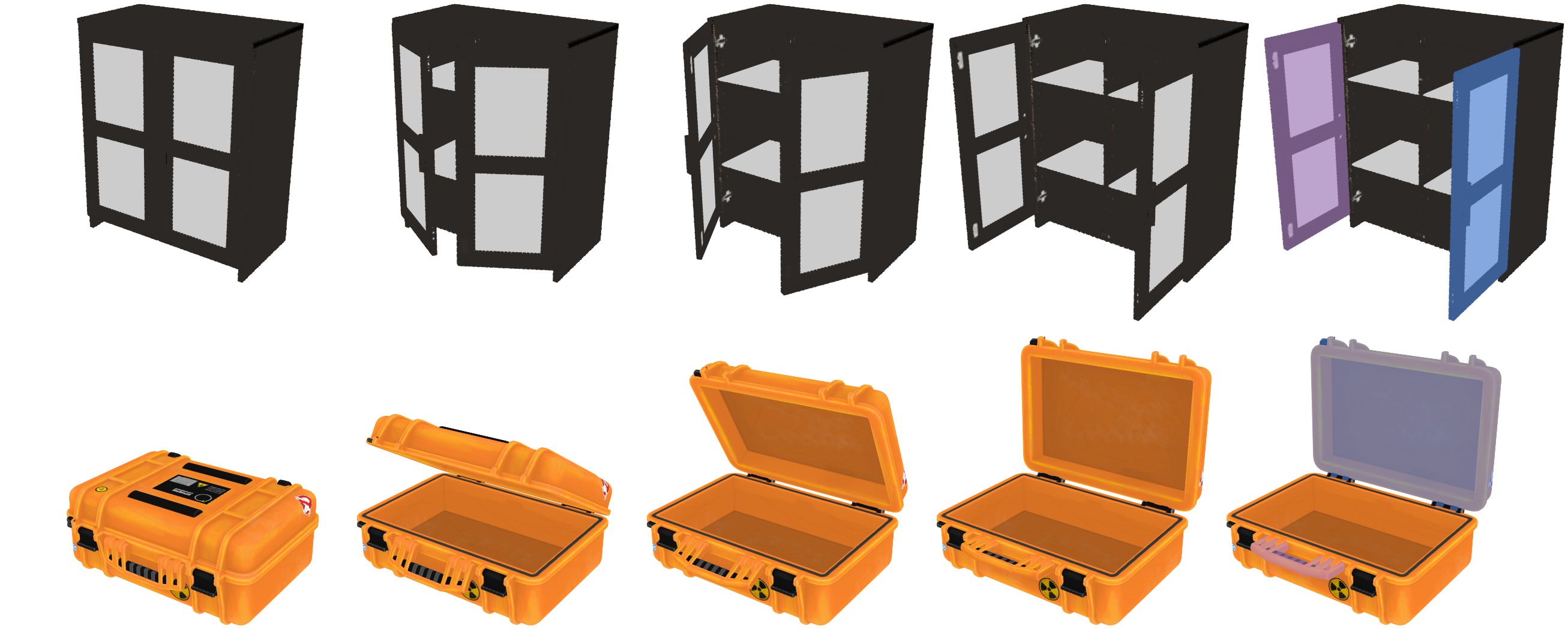} %
 \caption{\textbf{Articulated assets converted per rigid part.} Each row shows an ArtVIP asset from its rest state through two intermediate states to fully open, then the open state colored by the stored part identifier. The joint structure comes from the source asset.}
 \label{fig:artvip}
\end{figure}

\begin{figure*}[p]
\centering
\includegraphics[width=\textwidth]{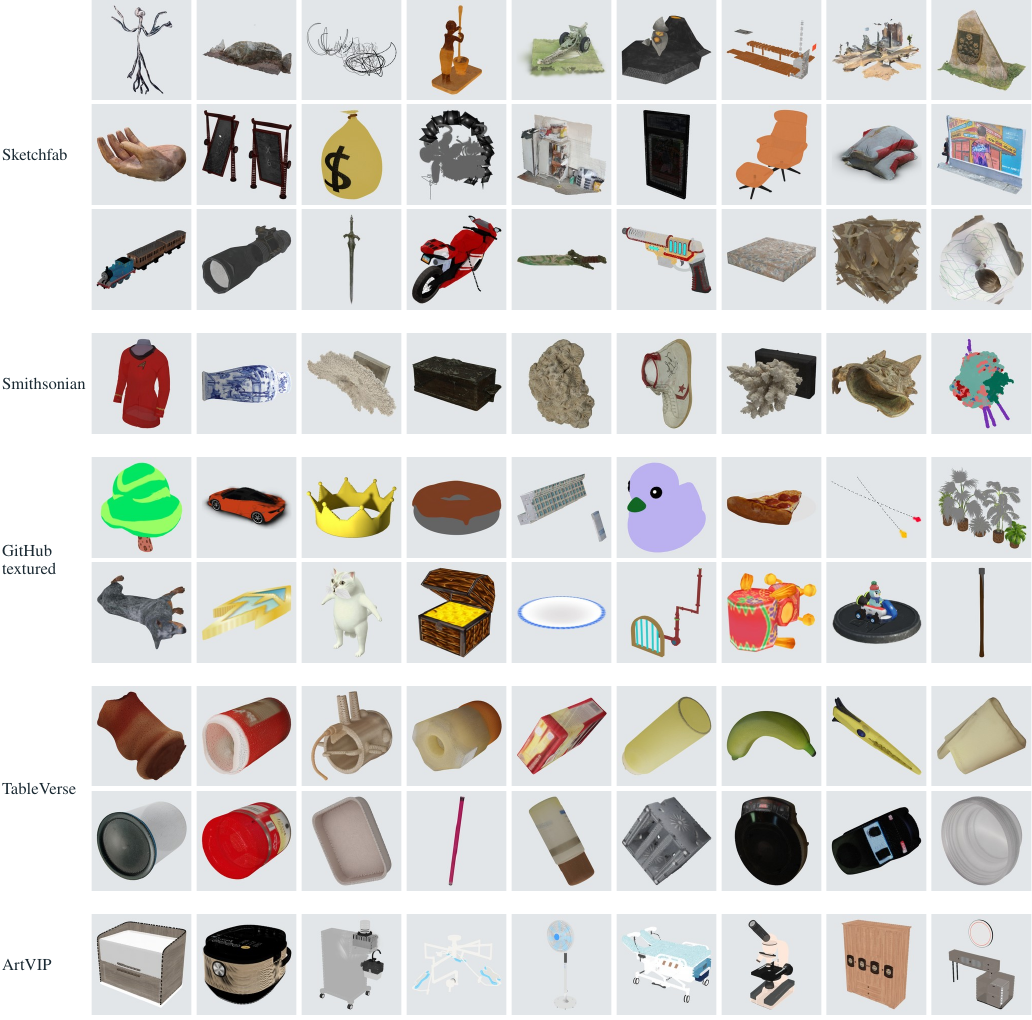} %
\caption{\textbf{Random sample of the textured corpus.} Seeded random draws of the released splats of each textured source, in draw order, rendered from a fixed three-quarter view. Draws whose rendered color is flat (per-channel standard deviation below $0.05$, such as plain white or black objects) are skipped, as are draws that failed to load. The untextured GitHub meshes are not shown. Smithsonian objects are drawn from the training split, since its test split consists almost entirely of uncolored scans, and only $9$ of $104$ loaded draws pass the color check. The sample is lightly filtered: Sketchfab draws with strongly blurred textures and a portrait figure, and GitHub draws of a cube or of flat planes, are replaced by the next draw that passes. Weak cases remain, such as fragmented Sketchfab objects and partly blurred regions.}
\label{fig:suppl:contact_corpus}
\end{figure*}

The release contains about $2.20$M converted object entries plus city scenes: $967{,}496$ TableVerse scene instances, $408{,}917$ untextured GitHub meshes, and $825{,}027$ textured standalone assets. Of the latter, $552{,}822$
pass curation. 
We report entries, estimated unique assets and scenes separately. Per-source interfaces appear in
\cref{tab:release_interfaces}, and \cref{fig:suppl:contact_corpus} shows a random sample of the textured sources.

\subsection{Curation, splits and duplicates}
\label{sec:suppl:dedup}
\label{sec:suppl:robustness}
The curation of \cref{sec:method:curation} flags low-quality objects from splat-only color, connectivity, extent and scale statistics. Smithsonian scans are exempt from the
flat-color test. The nested training tiers hold $1$K, $5$K, $10$K, $25$K, $50$K, $100$K, $250$K and $1$M objects and the full textured pool.
The duplicate audit finds at least $13.4\%$ near-identical
train leakage among GitHub evaluation objects and $68/2{,}000$ Sketchfab validation/test
objects ($3.4\%$) with byte-identical files in training. Our learned
evaluations use Sketchfab and Smithsonian only, and removing
$66$ duplicate-linked evaluation objects changes dense scores by at most $0.003$.

\subsection{Release contents and interfaces}
The Smithsonian export adds provenance and material channels, and
ArtVIP includes part/instance IDs and joints (\cref{fig:artvip}). For other main sources, auxiliary
channels are regenerated from the source mesh by the released converter. Source license
fields, non-commercial restrictions and release identifiers are exposed in the manifests.

The standard release uses capped object files. The Smithsonian full export is an
uncapped variant of the same source objects, not additional distinct assets.
The standard SPZ payload does not encode face indices, barycentric coordinates, semantic IDs or PBR
maps. These fields are separate products of the converter, so their availability
must be distinguished from the count of standard splat files
(\cref{tab:release_interfaces}).

To try the converter on one's own meshes, the supplementary files include a Blender add-on (\nolinkurl{blender_addon/splataverse_blender-0.3.1.zip}) that converts a mesh into a splat, imports splats and articulated assets natively, moves the parts of an articulated asset along its joints and, with a separately installed GS-IR~\cite{liang2024gsir}, optionally relights the splats under the scene lights. The supplementary video \nolinkurl{blender_addon/splataverse_blender_addon.mp4} shows these steps.

\begin{table}[tbp]
\centering\footnotesize
\setlength{\tabcolsep}{2.5pt}
\caption{\textbf{Released city scenes.} Gaussians at the finest released level (for Helsinki, $8.93$B over all levels). Area: E, provider scene envelope; U, union of tile bounds; --, not quantified. Nodes are source leaves (Queensland), source tiles (Berlin), all LOD nodes (Helsinki) or leaf tiles (Aachen). DL-DE/BY 2.0: Data Licence Germany, Attribution, Version 2.0.}
\label{tab:suppl:cities}
\begin{tabular}{@{}lrrrl@{}}
\toprule
Scene & Gaussians & Nodes & Area (km$^2$) & License \\
\midrule
Caloundra & $15.19$B & $52{,}579$ & $19.0$ (E) & CC BY 3.0 AU \\
Maroochydore & $21.13$B & $66{,}714$ & $56.8$ (E) & CC BY 3.0 AU \\
Berlin~\cite{dhaouadi2026orthotrack} & $22.05$B & $719$ & $93.9$ (U) & DL-DE/BY 2.0 \\
Helsinki~\cite{helsinki2017mesh} & $5.99$B & $30{,}813$ & $104.84$ (U) & CC BY 4.0 \\
Aachen~\cite{sattler2018benchmarking,panek2022meshloc} & $0.83$B & $274$ & -- & CC BY-NC-SA \\
\midrule
Total & $65.19$B & & $274.5$ & \\
\bottomrule
\end{tabular}
\end{table}

\begin{table*}[tp]
\centering\small
\caption{\textbf{Source-specific interfaces.} ``Regenerate'' means rerunning the per-face
converter from an accessible source mesh. It does not imply those fields ship with
every standard SPZ. Source restrictions remain in force.}
\label{tab:release_interfaces}
\begin{tabular}{@{}>{\raggedright\arraybackslash}p{.15\textwidth}>{\raggedright\arraybackslash}p{.25\textwidth}>{\raggedright\arraybackslash}p{.25\textwidth}>{\raggedright\arraybackslash}p{.27\textwidth}@{}}\toprule
Source / unit & Standard released representation & Auxiliary information & Scope \\\midrule
Sketchfab; GitHub textured objects & Degree-0 SPZ and object/source metadata & Regenerate face map and materials when present; source labels only if available & Evaluation duplicates audited (\cref{sec:suppl:dedup}); GitHub split by object, not repository \\
GitHub untextured objects & SPZ with geometry-based color/atlas fallback & Regenerate geometry/provenance; no source texture implied & Geometry-only contribution to the largest tier \\
Smithsonian scanned objects & Standard capped SPZ; separate uncapped full-export variant & Face/barycentric and material channels in export & $94$ public shards with manifests \\
TableVerse scene instances & Per-instance SPZ and scene membership & Retained scene grouping; other channels require source regeneration & Split by scene; repeated instances are counted separately \\
ArtVIP rigid parts and scenes & Per-part splats referenced by USD & Part/instance IDs; source joints, axes, pivots and limits & $435$ objects and $6$ scenes; source dynamics are retained, not inferred \\
City nodes & Node-local SPZ and hierarchy/coordinate metadata & LOD tree and source scene structure & Scene-specific access and redistribution terms; no blanket claim that additional or material channels are complete \\\bottomrule
\end{tabular}
\end{table*}

\subsection{City scenes}
\label{sec:suppl:cities}
\begin{figure*}[tp]
\centering
\includegraphics[width=\textwidth]{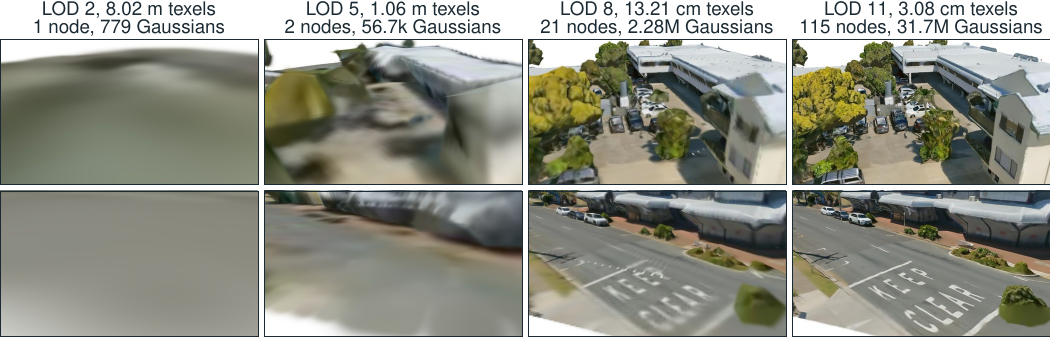} %
\caption{\textbf{City-scale conversion retains the source LOD hierarchy.} One Maroochydore street region at source
levels $2$, $5$ and $8$ and at the leaf level (columns), from a parking-lot view and a road-marking view (rows). Each
level's I3S nodes are converted with the balanced recipe and cropped to $60$\,m around the region. Labels give the median
source texel size, the nodes that reach the crop and the Gaussians inside it. The LOD 11 column also contains level-10 nodes
where a branch has no finer children. This is a qualitative LOD comparison, not a localization result.}
\label{fig:suppl:city_lod}
\end{figure*}

\Cref{tab:suppl:cities} lists the released city scenes and how each count and area is measured. Counts are Gaussians at the finest released level. The two Queensland scenes are the complete full-resolution conversions of the provider's 3D Regional Models, and their areas are the provider's scene envelopes, the $XY$ bounding rectangles in EPSG:7856 ($3.82\times4.97$\,km and $7.67\times7.42$\,km). Berlin's area is the union of the horizontal bounding rectangles of its $719$ source tiles in EPSG:25833. Its outer envelope is $720.2$\,km$^2$ and includes gaps. Helsinki's area is the union of its leaf-tile bounds. None of these areas measures occupied mesh surface or municipal coverage, so we report their sum, $274.5$\,km$^2$, only as documented coverage. A $500$\,m crop of the Maroochydore scene ($1.65$B Gaussians in $1{,}819$ level-10 nodes) and a set of finest Sunshine Coast tiles ($6.89$B) are subsets of the Maroochydore release and are not counted again. \Cref{fig:suppl:city_lod} shows four levels of one Maroochydore street region (\cref{sec:why}).

\section{Conversion and source-attribute tests}
\label{sec:suppl:attribute_tests}
This section gives the protocols and results behind \cref{sec:exp:conversion,sec:why}. \Cref{tab:method_capabilities} lists which of these attributes each compared method exports.

\begin{table}[tbp]
    \centering
    \caption{\textbf{Source structure and export capabilities.} $^{a}$The face and barycentric channels support numerical mesh recovery only when the stored constraints sufficiently determine the source vertices, subject to finite export precision. We do not evaluate mesh recovery in this paper. $^{b}$Multi-channel rasterizers can fit semantic features alongside RGB, which does not imply exact inheritance of source IDs.}
    \label{tab:method_capabilities}
    \resizebox{\linewidth}{!}{%
\begin{tabular}{@{}lccccc@{}}
\toprule
Method & Color & PBR maps & \begin{tabular}[c]{@{}c@{}}Semantic /\\instance IDs\end{tabular} & Articulation & Mesh recovery \\
\midrule
3DGS optimization  & \checkmark & --         & \checkmark$^{b}$ & --         & --                \\
2DGS optimization  & \checkmark & --         & \checkmark$^{b}$ & --         & TSDF (approx.)    \\
Mesh2Splat         & \checkmark & \checkmark & --               & --         & --                \\
mesh2gaussian      & \checkmark & --         & --               & --         & --                \\
\midrule
\textbf{Ours}      & \checkmark & \checkmark & \checkmark       & \checkmark & \checkmark$^{a}$  \\
\bottomrule
\end{tabular}
    }
\end{table}

\subsection{Conversion fidelity and cost}
\label{sec:suppl:refinement}
\label{sec:suppl:codec_control}
\begin{figure*}[p]
\centering
\includegraphics[width=\textwidth]{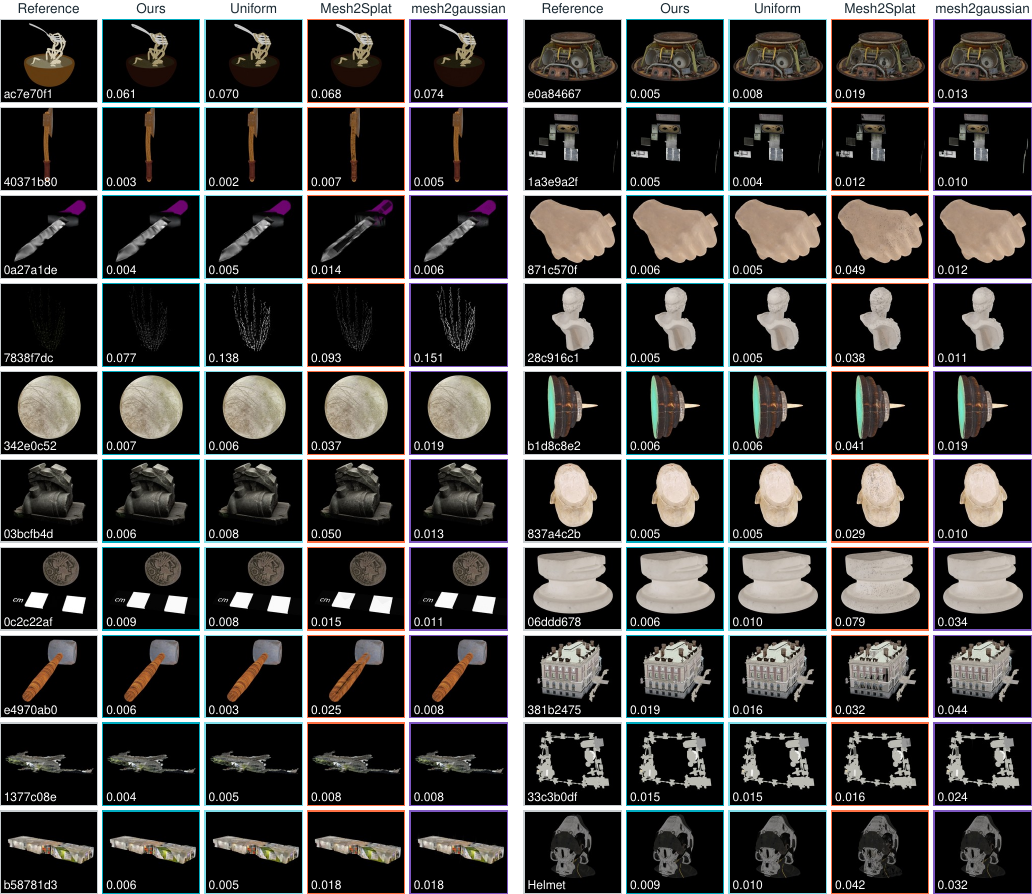} %
\caption{\textbf{Conversion without refinement on the $20$ fidelity objects.} The first held-out view of each object, on the black background of the protocol: the reference render, ours, our uniform-sampling ablation and the two baselines, at matched Gaussian counts. Numbers are each object's LPIPS averaged over its $16$ held-out views.}
\label{fig:suppl:contact_step0}
\end{figure*}

\begin{figure*}[p]
\centering
\includegraphics[width=\textwidth]{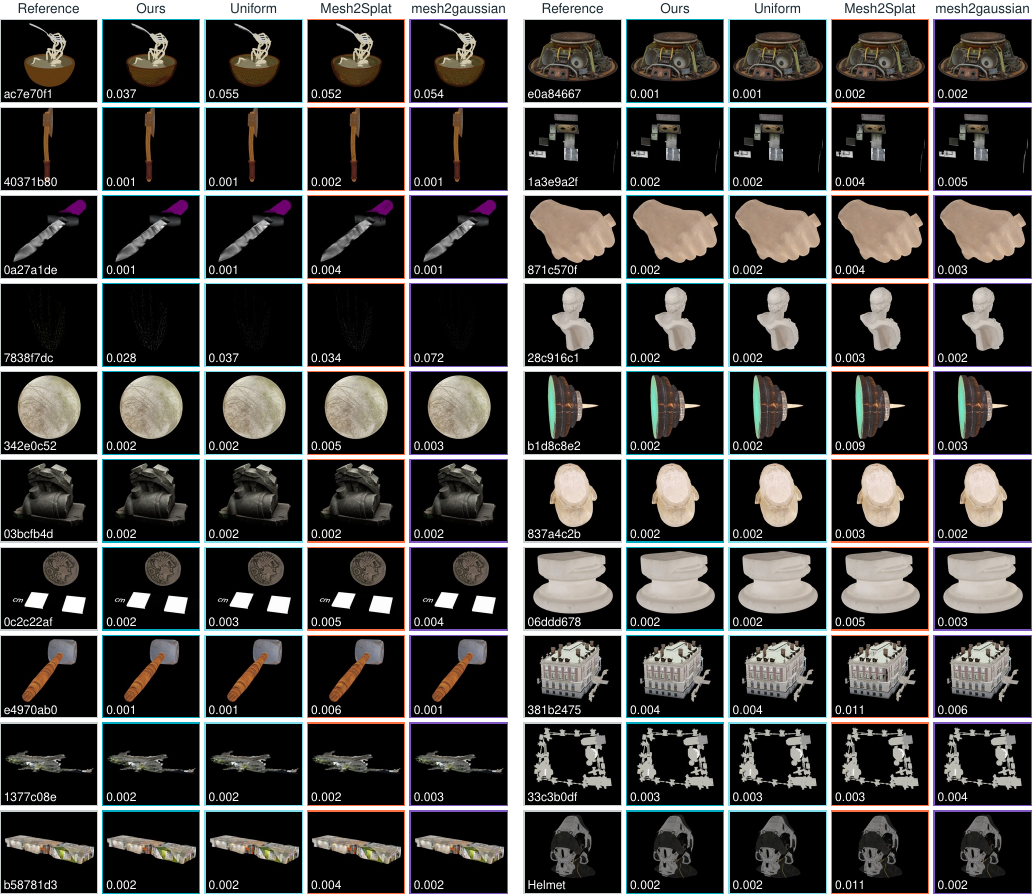} %
\caption{\textbf{Conversion after $1$K refinement steps.} The objects and layout of \cref{fig:suppl:contact_step0}, after every method's splat is refined for $1$K steps. Numbers are each object's LPIPS averaged over its $16$ held-out views.}
\label{fig:suppl:contact_step1000}
\end{figure*}

We evaluate $20$ Khronos, Sketchfab and Smithsonian objects with $96$ training and
$16$ held-out cameras at $512^2$. Unlit Blender Cycles~\cite{blender} renders provide source references, and
Gaussian evaluation uses antialiased rasterization and $4\times4$ supersampling.
We report LPIPS~\cite{zhang2018unreasonable}, foreground-masked PSNR and the symmetric Chamfer distance between Gaussian centers and $100$K points sampled on the source surface, in \% of the object extent. Chamfer scores only centers, so it favors any converter that places them on the surface. It measures how far refinement moves Gaussians away from it. \Cref{fig:suppl:contact_step0,fig:suppl:contact_step1000} show one held-out view of every object before and after refinement.

\begin{figure}[tbp]
 \centering
 \includegraphics[width=\linewidth]{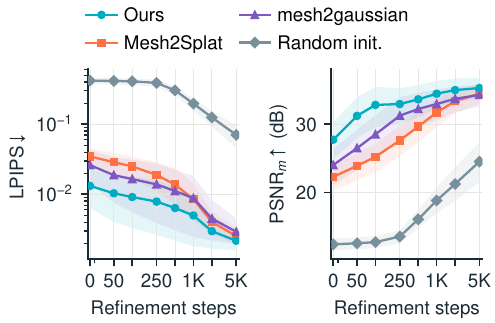} %
 \caption{\textbf{Refinement from each initialization.} LPIPS and masked PSNR on held-out views against photometric refinement steps, with means over $20$ objects with $95\%$ object-bootstrap bands.}
 \label{fig:finetune}
\end{figure}

\paragraph{Controlled refinement.}
Uniform samples use face-area placement and bilinear texture lookup at exactly our
per-object count, and Mesh2Splat and mesh2gaussian are matched to within $2\%$. Two specular-glossiness inputs are
canonicalized for Mesh2Splat while preserving geometry, UVs and effective diffuse textures.
All methods use identical four-view Adam updates, foreground-normalized $L_1$,
learning rates and $2\times2$ training supersampling, without densification or pruning.
\Cref{fig:finetune,tab:suppl:refinement} show that refinement narrows every gap. After $1$K steps, Mesh2Splat and
mesh2gaussian reach LPIPS $0.0085$ and $0.0088$, above the $0.0079$ that ours reaches after $250$ steps. By $5$K
steps all initializations lie within $0.001$ LPIPS. Refinement moves Gaussians off the surface for every method, and ours drifts least (Chamfer $0.095$ to $0.135$, against $0.146$ and $0.153$ for the baselines). With identical updates, $5$K steps take a median $313$--$341$\,s per object for the three
converters on one RTX~2080~Ti.

\paragraph{Standard 3DGS.}
For reference, we fit standard 3DGS~\cite{kerbl3Dgaussians} to the same $96$ training views of each object: $100$K random points in the object's bounding box, the default gsplat densification, SH degree $3$, one view per step and the original learning rates. It reaches LPIPS $0.0077$ at $7$K steps and does not improve by $30$K, where held-out PSNR$_m$ has fallen slightly, from $29.99$ to $29.57$\,dB (\cref{tab:suppl:refinement}). Its $30$K steps take about as long as our $5$K-step refinement on the same GPU type (median $397$ against $336$\,s on the $10$ objects where both ran on an RTX~2080~Ti), and ours is better on all $20$ objects in LPIPS and PSNR$_m$. Its centers also stay farther from the surface (Chamfer $0.74\%$ against $0.135\%$), and densification stops at about $0.08$M Gaussians per object, $15$--$20\times$ fewer than the converted splats. The controlled comparison uses $0.1\times$ the 3DGS learning rates because the full-rate recipe started from our converted splat is worse than our refinement of that splat (LPIPS $0.0096$ against $0.0050$ after $1$K steps).

\paragraph{Standard 2DGS.}
We fit 2DGS~\cite{huang20242dgs} with the same initialization, views and steps, using the gsplat implementation with its trainer defaults: default densification and no normal-consistency or depth-distortion loss. Held-out views are rendered with the 2DGS rasterizer. It reaches LPIPS $0.0135$ at $7$K and $0.0123$ at $30$K steps, PSNR$_m$ $32.2$\,dB and Chamfer $0.71\%$ (\cref{tab:suppl:refinement}). With the two regularizers at their default weights, it collapses after $7$K steps on our views (PSNR$_m$ $31.5$ to $17.4$\,dB at $30$K), because the unmasked normal loss rewards opaque surfels in the empty black background. Restricting the normal loss to the foreground of the references avoids the collapse and reaches LPIPS $0.0162$ and Chamfer $0.57\%$ at $30$K. Its $30$K steps take about as long as our $5$K-step refinement (median $357$ against $342$\,s on the $12$ objects where both ran on an RTX~2080~Ti), and ours is better on $20$ of $20$ objects in LPIPS and Chamfer and on $19$ in PSNR$_m$.

\begin{table}[tbp]
 \centering\small
 \setlength{\tabcolsep}{4pt}
 \caption{\textbf{Fidelity after refinement.} Means over $20$ objects on $16$ held-out views, every initialization at our count. 3DGS, random: standard 3DGS from $100$K random points with densification, about $0.08$M Gaussians after $30$K steps; 2DGS, random: standard 2DGS from the same points with the gsplat trainer defaults, about $0.04$M surfels. CD: center-based Chamfer distance in \% of the object extent. Time is the median over the $13$ objects that ran on RTX~2080~Ti GPUs, so it compares across rows but not with other tables.}
 \label{tab:suppl:refinement}
 \begin{tabular}{@{}lrrrrr@{}}\toprule
 Initialization & Steps & LPIPS$\downarrow$ & PSNR$_m\uparrow$ & CD$\downarrow$ & Time \\\midrule
 Mesh2Splat & $1$K & $0.0085$ & $31.68$ & $0.136$ & $68$\,s \\
 mesh2gaussian & $1$K & $0.0088$ & $32.91$ & $0.146$ & $62$\,s \\
 Ours & $1$K & $\mathbf{0.0050}$ & $\mathbf{34.42}$ & $\mathbf{0.131}$ & $68$\,s \\\midrule
 Mesh2Splat & $5$K & $0.0025$ & $34.42$ & $0.146$ & $341$\,s \\
 mesh2gaussian & $5$K & $0.0029$ & $34.24$ & $0.153$ & $313$\,s \\
 Ours & $5$K & $\mathbf{0.0022}$ & $\mathbf{35.25}$ & $\mathbf{0.135}$ & $341$\,s \\\midrule
 3DGS, random & $7$K & $0.0077$ & $29.99$ & $0.89$ & $91$\,s \\
 3DGS, random & $30$K & $0.0077$ & $29.57$ & $0.74$ & $402$\,s \\\midrule
 2DGS, random & $7$K & $0.0135$ & $31.46$ & $0.75$ & $84$\,s \\
 2DGS, random & $30$K & $0.0123$ & $32.25$ & $0.71$ & $348$\,s \\\bottomrule
 \end{tabular}
\end{table}

\paragraph{Objects versus a city scene.}
We repeat the comparison on one city crop: the $26$ finest-level tiles of the Helsinki mesh~\cite{helsinki2017mesh} around Senate Square, merged into one textured mesh of $114$K faces covering $154\times159$\,m. A camera sphere around a city looks up through the ground and resolves only about $0.5$\,m per pixel, so the $96$ training and $16$ held-out views at $512^2$ mix aerial orbits at the object distance with close oblique views from $25$--$60$\,m, at about $5$--$12$\,cm per pixel. The references, evaluation, Chamfer distance and refinement are unchanged, and every converter again emits our count, here $1.23$M Gaussians. Absolute LPIPS is thus not comparable between the settings, but the ranking is.

Before refinement, ours is the best converter on the city as on the objects (\cref{tab:suppl:city}), with LPIPS $0.235$ against $0.267$ for mesh2gaussian and $0.372$ for Mesh2Splat, which leaves triangular holes in large ground triangles at this count. After $1$K refinement steps ours and the uniform ablation are tied in LPIPS ($0.140$), ahead of mesh2gaussian ($0.166$) and Mesh2Splat ($0.233$), and ours keeps the highest PSNR$_m$ at every step. Held-out LPIPS keeps falling up to $5$K steps for every initialization. Standard 2DGS reaches LPIPS $0.289$ after $30$K steps. Standard 3DGS from $100$K random points fails on the city: most points start in the air, and after $30$K steps it reaches LPIPS $0.363$ with centers $5.2$\,m from the surface on average. A feed-forward method, Depth Anything~3~\cite{lin2025depthanything3} with its Gaussian head, predicts splats from the training views and our poses in $0.7$--$6.9$\,s on an A100 for $8$--$64$ views, but stays far behind every converter: on objects its best setting reaches LPIPS $0.148$ against our $0.013$, using our input masks to remove its background Gaussians (ours is better on all $20$ objects), and $0.585$ on the city. Its errors are not from pose alignment, whose mean rotation error is below $0.4^\circ$ on objects. Synthetic, unlit objects on an empty background are far from its training data, so this measures how well a feed-forward model substitutes for conversion here, not its quality on captured scenes. \Cref{tab:suppl:city_cost} compares the cost of our splats for objects and the city. This is a single crop of an open plaza without street-level views, not a city-scale benchmark.

\begin{table}[tbp]
 \centering\small
 \setlength{\tabcolsep}{2.2pt}
 \caption{\textbf{Objects versus a city crop.} Means over the $20$ objects and the Helsinki crop, each on $16$ held-out views, every converter at our count. The two settings use different camera layouts, so compare rankings within a column. CD: center-based Chamfer distance in \% of the object or scene extent. M2S: Mesh2Splat; m2g: mesh2gaussian; uniform is our ablation; 3DGS, 2DGS: standard 3DGS and 2DGS from random points. $^\ast$Depth Anything~3 feed-forward splatting, zero-shot from our training views and poses, best setting per column (objects: $16$ views with background removed by the input masks; city: $64$ views with its own export pruning); its mean CD is dominated by stray Gaussians.}
 \label{tab:suppl:city}
 \begin{tabular}{@{}lrrrrrrr@{}}\toprule
 & & \multicolumn{2}{c}{LPIPS$\downarrow$} & \multicolumn{2}{c}{PSNR$_m\uparrow$} & \multicolumn{2}{c}{CD$\downarrow$} \\
 \cmidrule(lr){3-4}\cmidrule(lr){5-6}\cmidrule(l){7-8}
 Method & Steps & Obj. & City & Obj. & City & Obj. & City \\\midrule
 M2S & $0$ & $0.0347$ & $0.372$ & $22.26$ & $17.80$ & $\mathbf{0.093}$ & $0.085$ \\
 m2g & $0$ & $0.0261$ & $0.267$ & $23.99$ & $21.98$ & $0.094$ & $0.084$ \\
 Uniform & $0$ & $0.0167$ & $0.241$ & $27.20$ & $23.94$ & $0.094$ & $0.084$ \\
 Ours & $0$ & $\mathbf{0.0132}$ & $\mathbf{0.235}$ & $\mathbf{27.70}$ & $\mathbf{25.21}$ & $0.095$ & $\mathbf{0.081}$ \\\midrule
 M2S & $1$K & $0.0085$ & $0.233$ & $31.68$ & $24.45$ & $0.136$ & $0.102$ \\
 m2g & $1$K & $0.0088$ & $0.166$ & $32.91$ & $26.71$ & $0.146$ & $0.105$ \\
 Uniform & $1$K & $0.0063$ & $0.1400$ & $34.24$ & $27.85$ & $\mathbf{0.130}$ & $\mathbf{0.097}$ \\
 Ours & $1$K & $\mathbf{0.0050}$ & $\mathbf{0.1398}$ & $\mathbf{34.42}$ & $\mathbf{28.14}$ & $0.131$ & $\mathbf{0.097}$ \\\midrule
 3DGS & $7$K & $0.0077$ & $0.500$ & $29.99$ & $18.24$ & $0.89$ & $2.15$ \\
 3DGS & $30$K & $0.0077$ & $0.363$ & $29.57$ & $18.83$ & $0.74$ & $2.22$ \\
 2DGS & $7$K & $0.0135$ & $0.413$ & $31.46$ & $21.22$ & $0.75$ & $0.51$ \\
 2DGS & $30$K & $0.0123$ & $0.289$ & $32.25$ & $20.30$ & $0.71$ & $1.50$ \\\midrule
 DA3$^\ast$ & -- & $0.148$ & $0.585$ & $14.65$ & $13.55$ & $3.85$ & $337$ \\\bottomrule
 \end{tabular}
\end{table}

\begin{table}[tbp]
 \centering\small
 \setlength{\tabcolsep}{4pt}
 \caption{\textbf{Cost of our splats, objects versus the city crop.} Object values are means over $20$ objects (median conversion time $1.9$\,s, \cref{tab:suppl:baselines}). Conversion with $4$ threads on a workstation CPU with the auto recipe. Refinement and its peak GPU memory on an RTX~2080~Ti. PLY: standard 3DGS layout with degree-$0$ color.}
 \label{tab:suppl:city_cost}
 \begin{tabular}{@{}lrr@{}}\toprule
 & Objects & City \\\midrule
 Gaussians & $0.98$M & $1.23$M \\
 SPZ file & $7.6$\,MB & $12.0$\,MB \\
 PLY file & $66.9$\,MB & $83.4$\,MB \\
 Conversion time & $2.5$\,s & $1.4$\,s \\
 Conversion peak RAM & $2.0$\,GB & $2.2$\,GB \\
 Refinement, $1$K steps & $67$\,s & $40$\,s \\
 Refinement peak GPU memory & $0.80$\,GB & $0.88$\,GB \\\bottomrule
 \end{tabular}
\end{table}

\paragraph{Conversion cost.}
\Cref{tab:suppl:baselines} times every converter at matched counts with the auto recipe. Our GPU row is the fused kernel that emits the lattice. The density analysis of the auto recipe has no GPU path and runs on the CPU. The aggregate throughput of our kernel is close to that of Mesh2Splat because two multi-primitive objects take $237$ and $39$\,ms in a per-primitive loop.

\begin{table}[tbp]
    \centering
    \caption{\textbf{Conversion speed} on the $20$ objects of \cref{tab:conversion} at matched counts (median $1.15$M Gaussians), median per object. GPU rows: one RTX~6000 Ada, five warm repeats (Mesh2Splat: three fresh processes), mesh loading excluded. CPU rows: one workstation.}
    \label{tab:suppl:baselines}\label{sec:suppl:baselines}
    \footnotesize
    \setlength{\tabcolsep}{3pt}
\begin{tabular}{@{}llrl@{}}
\toprule
Method & Device & Median & Timed scope \\
\midrule
Ours, fused kernel & GPU & $\mathbf{1.4}$\,ms & Lattice emission \\
Mesh2Splat~\cite{mesh2splat} & GPU (EGL) & $13.9$\,ms & Its own timer \\
Mesh2Splat, all & GPU (EGL) & $2.57$\,s & Whole process \\
mesh2gaussian~\cite{mesh2gaussian} & GPU (CUDA) & $179$\,ms & Whole convert call \\
\midrule
Ours, auto recipe & CPU, $4$ threads & $1.9$\,s & Analysis and emission \\
Mesh2Splat & CPU (GL) & $6.0$\,s & Whole process \\
\bottomrule
\end{tabular}
\end{table}

\subsection{Failure cases}
\label{sec:suppl:failures}
\Cref{tab:suppl:failures} lists the zero-step LPIPS of every object. We count a failure when a method renders an
object at least twice the LPIPS of the best method on it. Mesh2Splat shows salt-and-pepper speckle on smooth
textures and black holes where faces are missing, while mesh2gaussian renders softer textures, speckle on large flat faces
and opaque, thick versions of alpha-blended strands, since it writes a constant opacity. Where ours is not the best, its largest gap is on a
building ($0.019$ against $0.016$ for uniform). All
methods render the bowl darker than its reference, which points to the reference material.

\paragraph{Hard assets.}
Nine assets stress formats and scales: two NeRF-synthetic scenes, the glTF flight helmet, a Draco-compressed
mandible, two Sketchfab assets whose full plans exceed the $3$M hard cap, a shuttlecock, a georeferenced duck and a bunny in
$10^{-4}$ units. Ours converts eight. The Draco file is rejected with an unsupported-format error, and three, the two NeRF-synthetic
scenes and the shuttlecock, are flagged because their thin parts stay under-sampled within the $1.5$M-Gaussian target. Mesh2Splat converts four: on four multi-node assets its bounding box misses the
mesh by $50$--$100\%$ of the extent, it crashes on the Draco file, and at its default resolution it emits up to
$30.5$M Gaussians without a count control. mesh2gaussian runs on all nine at $1.1$--$35.7$M Gaussians, in its own
normalized frame.

\begin{table}[tbp]
 \centering\footnotesize
 \setlength{\tabcolsep}{1.6pt}
 \caption{\textbf{Per-object LPIPS without refinement}, every method at our count. Bold: best per object; $^\dagger$at least twice the best. M2S: Mesh2Splat; m2g: mesh2gaussian.}
 \label{tab:suppl:failures}
 \begin{tabular}{@{}llrrrr@{}}\toprule
 Object & Source & Ours & Uniform & M2S & m2g \\\midrule
 \texttt{03bcfb4d} & Sketchfab & $\mathbf{0.0059}$ & $0.0076$ & $0.0498^\dagger$ & $0.0135^\dagger$ \\
 \texttt{06ddd678} & Smithsonian & $\mathbf{0.0063}$ & $0.0098$ & $0.0792^\dagger$ & $0.0340^\dagger$ \\
 \texttt{0a27a1de} & Sketchfab & $\mathbf{0.0042}$ & $0.0052$ & $0.0139^\dagger$ & $0.0063$ \\
 \texttt{0c2c22af} & Sketchfab & $0.0092$ & $\mathbf{0.0079}$ & $0.0146$ & $0.0110$ \\
 \texttt{1377c08e} & Sketchfab & $\mathbf{0.0044}$ & $0.0046$ & $0.0079$ & $0.0081$ \\
 \texttt{1a3e9a2f} & Smithsonian & $0.0048$ & $\mathbf{0.0037}$ & $0.0123^\dagger$ & $0.0101^\dagger$ \\
 \texttt{28c916c1} & Smithsonian & $\mathbf{0.0045}$ & $0.0047$ & $0.0378^\dagger$ & $0.0109^\dagger$ \\
 \texttt{33c3b0df} & Smithsonian & $\mathbf{0.0150}$ & $0.0152$ & $0.0159$ & $0.0235$ \\
 \texttt{342e0c52} & Sketchfab & $0.0068$ & $\mathbf{0.0063}$ & $0.0372^\dagger$ & $0.0186^\dagger$ \\
 \texttt{381b2475} & Smithsonian & $0.0189$ & $\mathbf{0.0162}$ & $0.0324^\dagger$ & $0.0439^\dagger$ \\
 \texttt{40371b80} & Sketchfab & $0.0035$ & $\mathbf{0.0021}$ & $0.0074^\dagger$ & $0.0053^\dagger$ \\
 \texttt{7838f7dc} & Sketchfab & $\mathbf{0.0767}$ & $0.1378$ & $0.0926$ & $0.1513$ \\
 \texttt{837a4c2b} & Smithsonian & $0.0054$ & $\mathbf{0.0050}$ & $0.0289^\dagger$ & $0.0100^\dagger$ \\
 \texttt{871c570f} & Smithsonian & $0.0055$ & $\mathbf{0.0050}$ & $0.0493^\dagger$ & $0.0115^\dagger$ \\
 \texttt{ac7e70f1} & Sketchfab & $\mathbf{0.0611}$ & $0.0702$ & $0.0678$ & $0.0744$ \\
 \texttt{b1d8c8e2} & Smithsonian & $\mathbf{0.0061}$ & $0.0064$ & $0.0413^\dagger$ & $0.0187^\dagger$ \\
 \texttt{b58781d3} & Sketchfab & $0.0058$ & $\mathbf{0.0054}$ & $0.0184^\dagger$ & $0.0181^\dagger$ \\
 \texttt{e0a84667} & Smithsonian & $\mathbf{0.0053}$ & $0.0080$ & $0.0194^\dagger$ & $0.0129^\dagger$ \\
 \texttt{e4970ab0} & Sketchfab & $0.0058$ & $\mathbf{0.0032}$ & $0.0252^\dagger$ & $0.0078^\dagger$ \\
 \texttt{khronos} & Khronos & $\mathbf{0.0086}$ & $0.0097$ & $0.0418^\dagger$ & $0.0321^\dagger$ \\
 \bottomrule
 \end{tabular}
\end{table}

\subsection{Source labels}
\label{sec:suppl:alpha_timing}
The per-face map preserves attributes at sampled surface locations. We separately
evaluate their rendered appearance, where footprints and visibility also matter.

\begin{figure*}[tp]
\centering
\includegraphics[width=\textwidth]{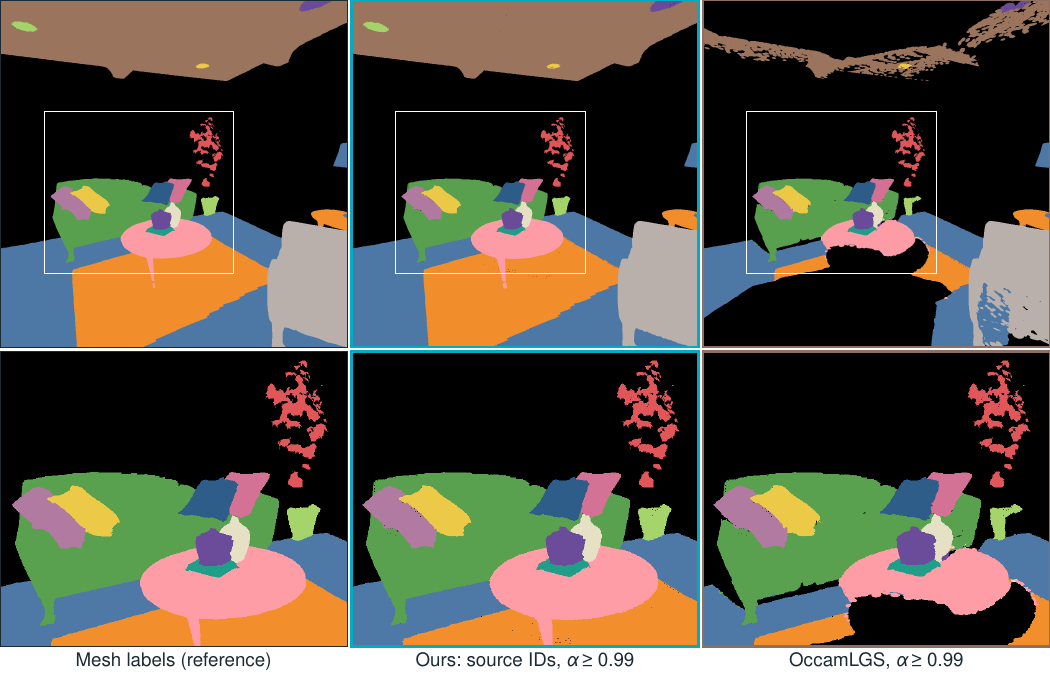}
\caption{\textbf{Source-label transport and boundary control.} One held-out native-$1024^2$
Replica view, with the full view on top and a zoom on the
sofa, plant and table below. Our panel is the saved prediction after rejecting foreground with accumulated alpha below $0.99$, a threshold selected on four
training cameras and frozen for eight held-out views. OccamLGS receives $16$ oracle-mask views and the same alpha gate. All panels share one
instance-to-color map. This is a source-only quality control,
not a jointly tuned semantic-method ranking.}
\label{fig:suppl:source_labels}
\end{figure*}

On a $1.20$M-Gaussian Replica apartment region, the mIoU below conditions on labeled mesh pixels, and a separate
full-image audit also penalizes prediction outside the mesh silhouette.
Across eight held-out $1024^2$ views, a common
one-hot renderer gives instance mIoU $0.921$ for source lookup versus $0.751$ for
official OccamLGS~\cite{cheng2025occamlgs} supplied with oracle masks from $16$ views.
A dominant-contributor ID renderer selected on training views raises source mIoU to
$0.930$ for instances and $0.946$ for classes, with about $99\%$ pixel accuracy
(\cref{fig:suppl:source_labels}). Source lookup has full label coverage, while observation
and pruning leave OccamLGS with $79.1\%$ held-out surface coverage. OccamLGS observes
$28.1\%$ of labeled Gaussians with $99.3\%$ accuracy on those observations, so the
main difference here is finite-view coverage and pruning rather than a semantic
classifier error.

\paragraph{Full-image agreement.}
Rescoring the same saved renders without retuning and including predicted spill outside
the reference silhouette gives selected source-ID silhouette IoU $0.958$ (precision
$0.958$, recall $1.000$), versus OccamLGS $0.762$ (precision $0.958$, recall $0.791$).
Instance mIoU over GT-present classes with full-image unions is $0.823$ for selected
source IDs, $0.810$ for source one-hot and $0.672$ for OccamLGS. These lower values
expose boundary spill hidden by foreground-conditioned scoring. This is a one-region, eight-camera audit, not a scene replication.

\paragraph{Training-selected boundary control.}
We additionally reject source-ID predictions whose accumulated Gaussian alpha is below
$0.99$. The threshold maximizes full-image instance mIoU on four fixed training cameras
from a declared grid and is frozen before held-out scoring. Over the same eight held-out
views, silhouette IoU rises $0.9575\to0.9954$ (precision $0.9975$, recall $0.9978$)
and full-image instance mIoU rises $0.8226\to0.9167$. Labeled-pixel accuracy falls
slightly, $0.9896\to0.9874$, as uncertain boundary pixels are rejected.
No ground-truth clipping or geometry/ID modification is used. This is a quality control on one region, not a
matched threshold-tuning comparison with OccamLGS.

\begin{figure}[tbp]
\centering
\includegraphics[width=1\linewidth]{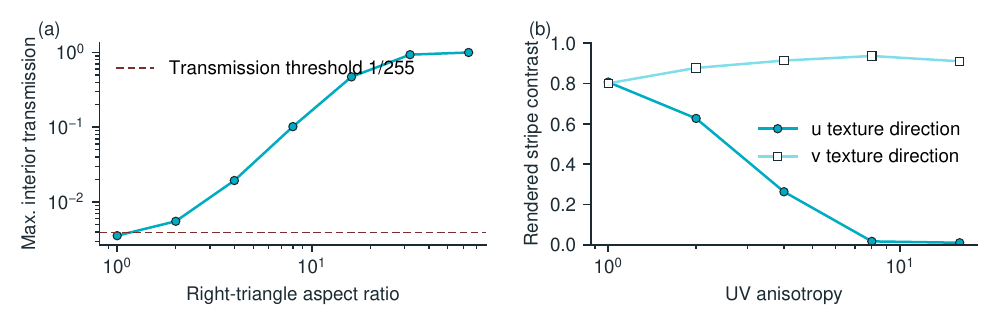}
\caption{\textbf{Adverse sampling cases.} Left: sampled interior transmission for right
triangles at fixed lattice settings. Maxima are lower bounds on worst cases, not
proofs of coverage. Right: rendered quarter-Nyquist stripe contrast under directional
UV stretch. The scalar texel rule loses directional detail even below the nominal
frequency, motivating the stated limits rather than a general Nyquist guarantee.}
\label{fig:sampling_failure_cases}
\end{figure}

\subsection{Known materials and rendering cost}
\label{sec:suppl:cycles_rgb_ids}
\begin{figure*}[p]
\centering
\includegraphics[width=\textwidth]{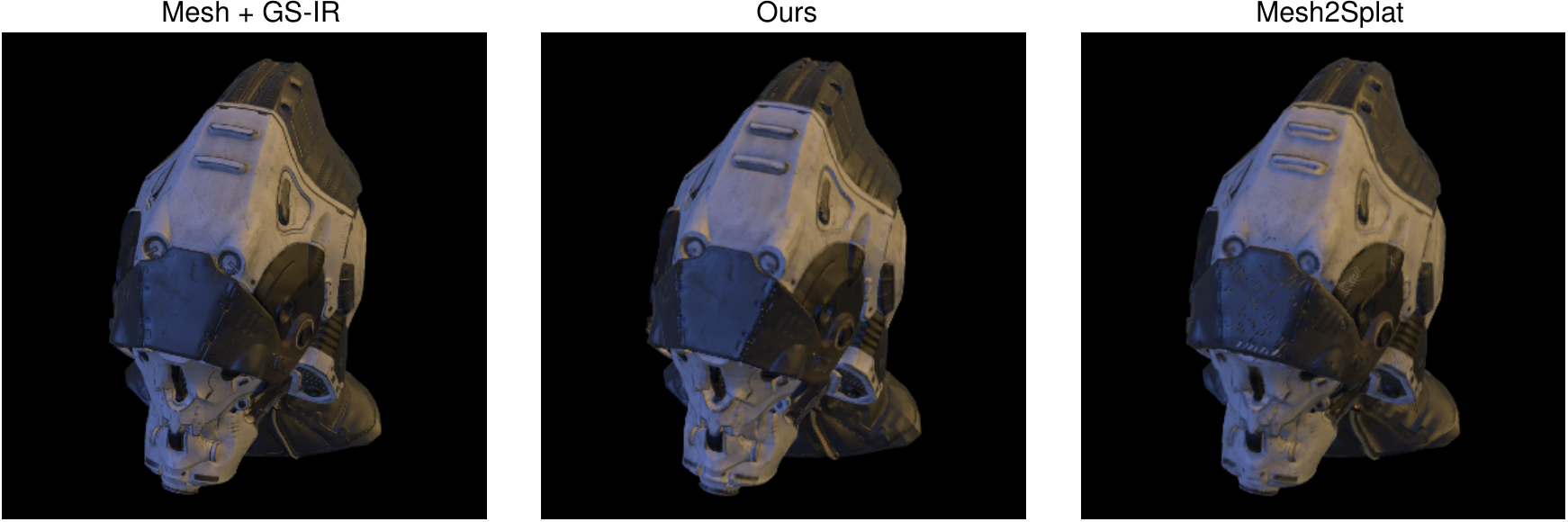}
\caption{\textbf{Known-material reuse.} Native $1024^2$, one provided HDR light and one held-out
camera. Each row uses independent source-mesh attribute buffers shaded by that row's
renderer. The same source maps, camera and light feed all converters. The common crop
and $+2$EV exposure are display-only. LPIPS is computed on the original renders.
The figure tests material transfer within each shader but does not establish intrinsic
albedo recovery or equal physical accuracy of the two renderers.}
\label{fig:native_material_reuse_main}
\end{figure*}

\begin{figure*}[p]
\centering
\includegraphics[width=\textwidth]{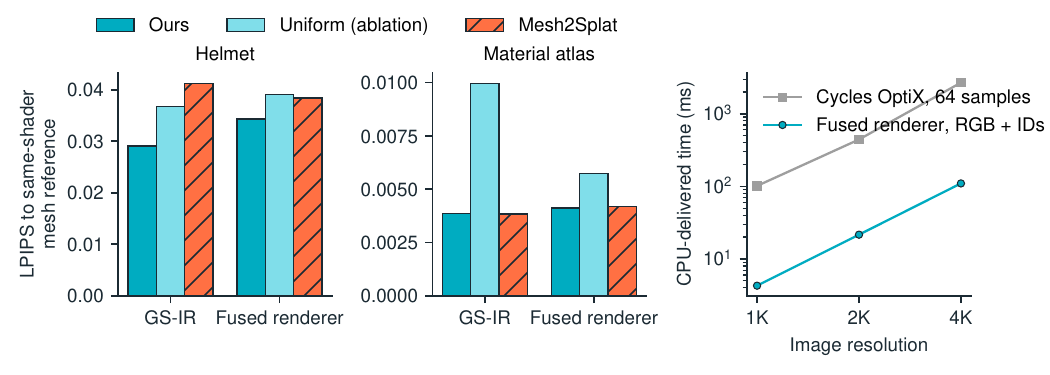}
\caption{\textbf{Known-material fidelity and a separate rendering workload.} Left and middle:
LPIPS at native $1024^2$, each Gaussian renderer compared with mesh attribute buffers
shaded by that same renderer. Bars compare converters within a shader, not shader quality
across renderers. Right: CPU-delivered RGB plus IDs on the same GPU for the helmet.
Cycles computes path tracing while Gaussian shading uses approximate IBL. This is a
workload-cost comparison at different image quality, not an intrinsic mesh/splat speed ratio.}
\label{fig:known_material_fidelity_cost}
\end{figure*}

\looseness=-1 We transfer known source materials, not inferred illumination: albedo, normals,
roughness and metallic are exported to official GS-IR~\cite{liang2024gsir}
and a fused Gaussian PBR renderer. On a helmet and material atlas (about $328$K and $400$K Gaussians), two cameras and
four provided environment lights are tested at $1024^2$. These
assets supply explicit PBR maps. Each renderer shades independent
mesh attribute buffers as its own reference. Helmet LPIPS for ours/Mesh2Splat is
$0.0291/0.0413$ with GS-IR and $0.0343/0.0384$ with the fused renderer, and the atlas is
effectively tied. In a separate $4$K workload, the $23{,}358$-triangle helmet is represented by
$327{,}850$ Gaussians. Fused Gaussian RGB plus object/material IDs costs $110$\,ms including CPU delivery, versus $2.68$\,s for Cycles OptiX at $64$
samples on the same GPU. This compares approximate environment shading with path tracing,
whose image quality and visibility models differ. Both references and costs are in \cref{fig:native_material_reuse_main,fig:known_material_fidelity_cost}.

\subsection{Sampling limits}
\label{sec:suppl:sampling_tests}\label{sec:exp:sampling_limits}
\looseness=-1 The scalar texel rule is a default, not a directional guarantee (\cref{fig:sampling_failure_cases}). At $\rho=0.806$,
a $4{:}1$ right triangle reaches $1.94\%$ interior transmission, above the
$1/255\simeq0.392\%$ target. At $8{:}1$ UV stretch, rendered below-Nyquist stripes
retain about $2\%$ contrast in one direction versus $94\%$ in the other. Regular
patches stay below the transmission target at grazing angles up to $85^\circ$ in a standard rasterizer, but antialiasing
can narrowly exceed the transmission threshold even front-on. Both our converter and
Mesh2Splat cover all $2{,}208$ inner-shell faces in a nested-shell test, confirming
that direct surface sampling also reaches occluded geometry.

\section{Prediction head details}
\label{sec:suppl:heads}
This section keeps the full setup and results of the prediction heads that \cref{sec:prediction_heads} summarizes.

\paragraph{Details of \cref{fig:mh_scaling}.}
\label{sec:suppl:heads_fig}
Top: (a)~text-to-object retrieval R@1 for $987$ caption queries against $1{,}150$ test objects and (b)~dense centered cosine on $1{,}150$ validation objects, with every tier trained until its validation R@1 stops improving. Bands are $95\%$ intervals.
The dashed line is the rendered CLIP teacher, and split-half ceilings of the dense targets are $0.93$ for DINOv3 and $0.85$ for CLIP (\cref{tab:suppl:ceiling}).
Bottom: a converted validation object, an image-optimized 3DGS of a validation object and a captured uCO3D~\cite{liu2025uco3d} splat, none in the training set, with the first three principal components of the predicted DINOv3 features as RGB and the relevance of a text query from the lifted CLIP targets and from the predicted CLIP features.
Relevance is the cosine of the centered features with the centered query embedding, each map clipped to its own $2$--$98$th percentiles. Lifted targets exist only at $1{,}629$--$3{,}951$ observed rows per object and are interpolated to all Gaussians.
All panels use the default model ($98$K tier, $380$K updates).

\paragraph{Inputs and targets.}
Each Gaussian contributes $14$ input values: its center, normalized per object, its three log-scales, its rotation quaternion, its opacity and its color.
Following the multi-teacher setting of Chorus~\cite{li2026chorus}, the targets are per-Gaussian features of three frozen teachers: CLIP~\cite{radford2021clip} ViT-B/32 as dense MaskCLIP features~\cite{zhou2022maskclip}, DINOv3~\cite{simeoni2025dinov3} ViT-B/16 and the depth model DeFM~\cite{defm}.
We render $16$ views per object, run each teacher, and accumulate its features at the projected Gaussian centers, weighted by alpha-transmittance. Gaussians that no view observes are not supervised.
The cache stores the targets for a sample of about $4{,}096$ Gaussians and the neighborhoods of the patch centers per object, which keeps the cache for $98$K objects near $1$\,TB.
A fourth target is the mean global CLIP image embedding of the renders, used for text retrieval.
DeFM targets exist only for Smithsonian objects and describe normalized shape rather than metric size.

\paragraph{Architecture.}
The network has $2.59$M parameters.
Its first stage reads every Gaussian of the object without subsampling: a per-object spatial hash grid aggregates the $64$ nearest Gaussians around each of up to $1{,}024$ patch centers with a Gaussian distance kernel.
Three point-transformer stages~\cite{zhao2021pointtransformer} with $16$ neighbors then reduce the patches hierarchically, with $64$ to $256$ channels, and a pooled token summarizes the object.
Three two-layer MLP heads map the patch tokens to the CLIP ($512$), DINOv3 ($768$) and DeFM ($1{,}024$) feature spaces, and a dense decoder interpolates them back to every Gaussian, conditioned on the pooled token. A fourth head maps the pooled token to the global CLIP embedding.

\paragraph{Losses.}
Each dense head is trained with a decomposed loss: one term matches the per-object mean feature, one matches the structure of the object-centered features, and a within-object InfoNCE term with temperature $0.1$ makes each patch prediction closest to its own target among the patches of the same object.
A patch-level InfoNCE term across all objects of the step adds an alignment weight of $1$ on centered features.
The global head is trained with a contrastive loss against the global CLIP image embeddings of all objects in the step, with weight $1$.

\paragraph{Training.}
We train on nested Sketchfab and Smithsonian tiers of $1$K, $5$K, $10$K, $25$K, $50$K and $98$K objects. These runs use their own fixed object lists from the same sources (\cref{sec:suppl:benchmark}).
Each step processes $8$ objects, on one GPU for the smaller tiers and two for $50$K and $98$K, with random rotations and, with probability $0.5$, a random crop of the object.
We use AdamW with learning rate $3\times10^{-4}$ and weight decay $0.05$.
All tiers first train for about $40$K updates. Since that budget shows each object of the $50$K tier only $6.4$ times, we then continue every tier from its last checkpoint until it converges.
Continued runs restart the optimizer with a $2{,}000$-step warm-up and measure caption R@1 on the validation objects every $5{,}000$ steps. When R@1 has not improved by more than $0.003$ over six checks, the learning rate drops fivefold, and after two drops, the next plateau ends the run.
Model selection and stopping use the validation objects, so final numbers are reported on a separate test split of $1{,}150$ objects and $987$ Cap3D captions, built in the same way and disjoint from every training tier.

\paragraph{Evaluation.}
Dense heads are scored by centered cosine over $1{,}150$ held-out validation objects: per object, we subtract the mean prediction and the mean target before taking the cosine, so the score measures structure within the object.
For retrieval, we embed Cap3D captions~\cite{luo2023cap3d} with the CLIP text encoder and rank the objects of a split by their predicted global embedding: $994$ captions over the $1{,}150$ validation objects for training-time checks and model selection, and $987$ captions over the $1{,}150$ test objects for reported results.

\paragraph{Noise ceiling.}
\begin{table}[t]
\centering\small
\setlength{\tabcolsep}{4pt}
\caption{\textbf{Split-half ceiling of the dense targets.} Centered cosine of the $98$K model trained to convergence, agreement $r$ between targets lifted from the even and the odd eight of the $16$ views, and the ceiling $\sqrt{2r/(1+r)}$, on the validation objects (DeFM: the $150$ Smithsonian objects). Higher is better.}
\label{tab:suppl:ceiling}
\begin{tabular}{@{}lrrrrr@{}}
\toprule
Head & Objects & Model $\uparrow$ & $r$ & Ceiling & Model\,/\,ceiling $\uparrow$ \\
\midrule
DINOv3 & $1{,}150$ & $0.549$ & $0.755$ & $0.928$ & $0.591$ \\
CLIP & $1{,}150$ & $0.353$ & $0.561$ & $0.848$ & $0.416$ \\
DeFM & $150$ & $0.629$ & $0.741$ & $0.923$ & $0.681$ \\
\bottomrule
\end{tabular}
\end{table}

To put the dense scores in context, we estimate how well a predictor of the lifted targets can score at best.
We lift every validation object again with the same recipe, keeping the contributions of the even and of the odd eight views apart. Combined, the two halves reproduce the stored targets (centered cosine of at least $0.99999$ for every object and head).
We score the halves against each other with the same centered cosine and mask, restricted to Gaussians seen by both halves ($94\%$ of the scored points on average).
Treating the score as a correlation, the split-half agreement $r$ gives a full-target reliability of $2r/(1+r)$ by the Spearman--Brown formula, and its square root approximates the best score of a predictor of the view-independent part of the target.
\Cref{tab:suppl:ceiling} lists the result: the $98$K model trained to convergence reaches $59\%$ of the DINOv3 ceiling, $68\%$ of the DeFM ceiling and $42\%$ of the CLIP ceiling.
The CLIP gap lies mostly on Sketchfab objects, where the model reaches $38\%$ of a $0.833$ ceiling, against $66\%$ of $0.931$ on Smithsonian objects.
The ceiling is approximate: centered cosine is a mean of per-Gaussian cosines rather than a correlation, the fixed turntable views make part of the target deterministic, so a model could in principle exceed it, and points seen by only one half are excluded, which may make $r$ slightly optimistic.

\paragraph{Full results.}
Trained to convergence, the $98$K model reaches test R@1 $0.248$ and R@5 $0.486$, against $0.395$ and $0.616$ for the rendered CLIP teacher, and a validation centered cosine of $0.549$ for DINOv3, $0.353$ for CLIP and $0.629$ for DeFM.
The numbers below, and the qualitative and transfer results, use the earlier checkpoint it continues from, which trains on $98{,}148$ objects for $380$K updates, warm-started from the $50$K run.
On the validation objects it reaches a centered cosine of $0.529$ for DINOv3, $0.327$ for CLIP and $0.597$ for DeFM on the $150$ Smithsonian objects. The frozen test set of the earlier split, $1{,}119$ objects, gives $0.532$, $0.330$ and $0.596$.
Retrieval reaches R@1 $0.207$ and R@5 $0.444$, against $0.393$ and $0.627$ for the rendered CLIP teacher.
On $154$ validation objects that we also fit with image-optimized 3DGS, DINOv3 agreement drops from $0.531$ to $0.476$, while R@1 is $0.212$ on both, and on $190$ captured uCO3D splats, DINOv3 reaches $0.419$ and CLIP $0.247$.

\paragraph{Scaling details.}
Trained on nested tiers from $1$K to $50$K objects for about $40$K updates each, retrieval R@1 rises from $0.039$ to $0.130$ on the validation queries, and excluding $66$ duplicate-linked queries leaves the trend unchanged ($0.042$ to $0.136$).
DINOv3 agreement rises from $0.421$ to $0.479$ and CLIP from $0.230$ to $0.285$, but both flatten beyond $25$K objects.
At a fixed number of updates, each object is seen $320$ times at $1$K but only $6.4$ times at $50$K, so this plateau reflects undertraining as much as data.
Longer schedules continue the trend: the $50$K tier at $185$K updates reaches R@1 $0.195$, and the $98$K model $0.207$.
These runs use more compute and a warm start, so they are not a compute-matched data ablation, and every point comes from one training seed with $95\%$ bootstrap intervals.

\paragraph{Fixed object lists for the prediction heads.}
\label{sec:suppl:benchmark}
The prediction heads of \cref{sec:prediction_heads} are trained on object lists and a feature-lifting cache that were fixed before the public split of \cref{sec:method:splits} was finalized, and we keep these lists. The $50$K run has $49{,}790$ training objects after filtering. The $1{,}150$-object validation pool is not an independent test split. A retrospective reconstruction of the $50$K training cohort identifies $47{,}711$ Sketchfab and $2{,}079$ Smithsonian objects, with no GitHub objects. The duplicate sensitivity checks do not replace a corrected public split (\cref{sec:suppl:dedup}). The frozen test set of $1{,}119$ objects removes $28$ known exact, strict, cross-source or package-linked objects from $1{,}147$ cache-available test entries. This is not an exhaustive near-duplicate guarantee.

\FloatBarrier
\section{Gaussian pretraining details}
\label{sec:suppl:pretraining}
\Cref{tab:scaling_pretrain} lists the completion and linear-probe results behind \cref{fig:scaling_curves}.

\begin{table}[t]
\centering\footnotesize
\caption{\textbf{Splat pretraining at increasing corpus size.}
Both methods use ViT encoders pretrained from scratch for $10$ epochs.
Completion reports Chamfer distance (CD) and F1, averaged over three
independently trained decoders with frozen encoders.
LP reports final-epoch ModelNet accuracy with frozen backbones.
Accuracy and F1 are in $\%$.
Best available results within each method are \textbf{bold},
and second best are \underline{underlined}.}
\label{tab:scaling_pretrain}
\setlength{\tabcolsep}{5pt}
\begin{tabular}{@{}lrrrr@{}}
\toprule
\multicolumn{5}{@{}l}{\textit{Gaussian-JEPA}~\cite{ren2026gaussianjepa}} \\
& \multicolumn{2}{c}{Completion}
& \multicolumn{2}{c}{LP $\uparrow$} \\
\cmidrule(lr){2-3}\cmidrule(lr){4-5}
\#Objects & CD $\downarrow$ & F1 $\uparrow$ & MN10 & MN40 \\
\midrule
$0.25$M & 0.1195 & 1.79 & 53.3 & 47.1 \\
$0.65$M & \underline{0.0897} & 4.06 & 64.0 & 61.3 \\
$1.05$M & 0.0915 & \underline{4.15} & \underline{70.0} & \underline{72.8} \\
$1.49$M & \textbf{0.0792} & \textbf{5.35}
         & \textbf{78.3} & \textbf{76.0} \\
\midrule
\multicolumn{5}{@{}l}{\textit{Gaussian-MAE}~\cite{ma2025shapesplat}} \\
& \multicolumn{2}{c}{Completion}
& \multicolumn{2}{c}{LP $\uparrow$} \\
\cmidrule(lr){2-3}\cmidrule(lr){4-5}
\#Objects & CD $\downarrow$ & F1 $\uparrow$ & MN10 & MN40 \\
\midrule
$0.25$M & 0.1090 & 2.47 & 37.6 & 37.8 \\
$0.65$M & \underline{0.0881} & \underline{4.10} & 51.1 & 52.3 \\
$1.05$M & 0.0992 & 3.32 & \underline{62.9} & \underline{61.9} \\
$1.49$M & \textbf{0.0770} & \textbf{5.92}
         & \textbf{72.1} & \textbf{66.3} \\
\bottomrule
\end{tabular}
\end{table}

\section{Dexterous manipulation details}
\label{sec:supp_inhand_generalization}

\paragraph{Object selection.}
To study whether the scale of Splataverse can support generalization in vision-based robot learning, we construct an image-goal-conditioned dexterous in-hand reorientation benchmark spanning five everyday object categories: \emph{cans}, \emph{cups}, \emph{hammers}, \emph{toy cars}, and \emph{pens}. We retrieve objects from the Splataverse-Sketchfab split using the CLIP-based prediction head described in \cref{sec:prediction_heads}. For each category, we select 40 Gaussian-splat assets, resulting in 200 objects in total.

\begin{figure*}[t]
    \centering
    \includegraphics[width=\textwidth]{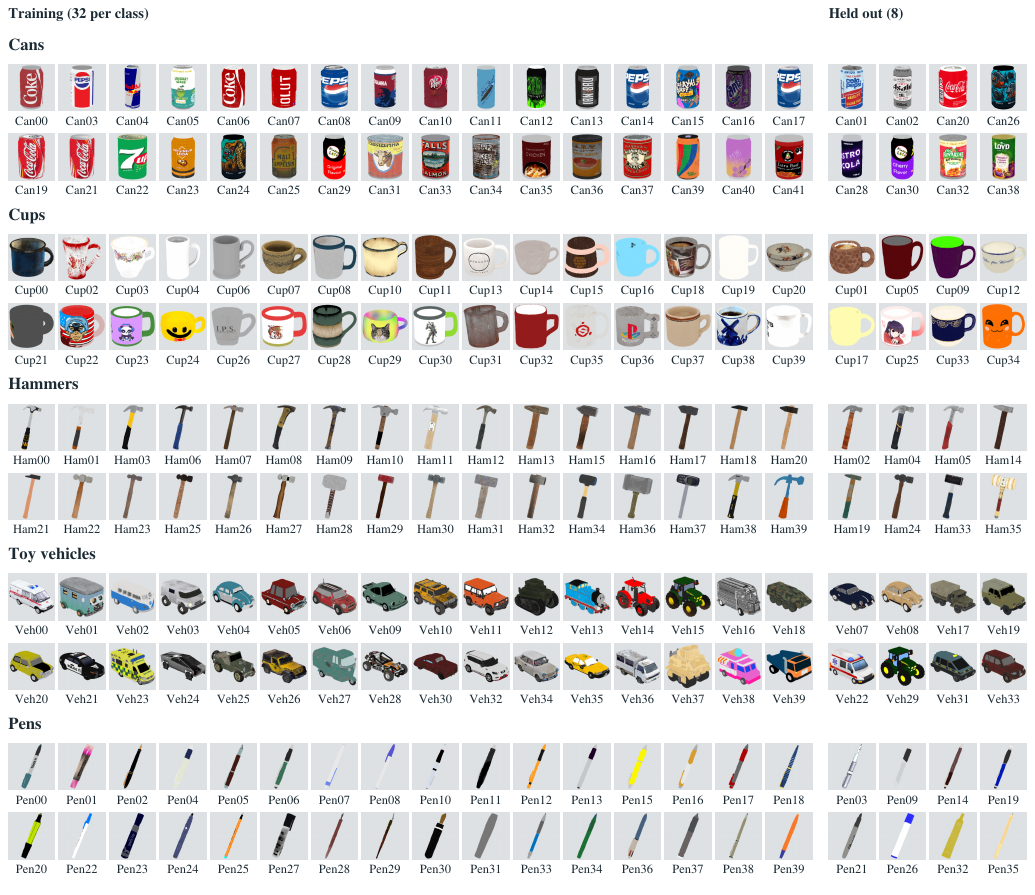}
    \caption{
    \textbf{Splataverse objects used for intra-category dexterous manipulation.}
    We select 40 Gaussian-splat assets from each of five semantic categories: cans, cups, hammers, toy cars, and pens. For each category, 32 objects are used for policy training (left) and 8 are held out for evaluation (right). The held-out instances are never observed during training and are used to evaluate intra-category generalization across variations in geometry, appearance, and texture.
    }
    \label{fig:robot_object_splits}
\end{figure*}

For each category, we randomly split the 40 objects into 32 training and 8 held-out test instances, as shown in~\cref{fig:robot_object_splits}.

\paragraph{Category-specific reorientation goals.}
We follow the image-goal-conditioned in-hand reorientation formulation of~\cite{bhardwaj2026goaldex}, in which the policy receives visual observations of the manipulated object together with an image specifying the desired configuration. Rather than sampling arbitrary target orientations from \(SO(3)\), we define a semantically meaningful target configuration for each category.

All objects in~\cref{fig:robot_object_splits} are visualized in their respective target configurations. Cans are oriented upright, while cups are additionally aligned with the handle pointing to the right. Hammers and pens are oriented such that their functional end, i.e., the hammer head or pen tip, lies between the thumb and index finger. Toy vehicles are aligned with the front of the vehicle facing toward the front of the palm. The target configuration is shared across all instances within a category, requiring the policy to achieve a consistent semantic orientation despite variations in geometry and appearance.

\paragraph{Policy training and evaluation.}
We follow the image-based policy formulation and training procedure of GoalDex~\cite{bhardwaj2026goaldex}. The policy architecture, observation and action spaces, simulation setup, and success criterion remain unchanged. For each category, we train the policy using reinforcement learning on the corresponding 32 training objects, with Gaussian-splat renders as visual observations.

We evaluate the trained policy on both the training set and the eight held-out instances without additional optimization or fine-tuning. We report the fraction of successful reorientation episodes for each split. Since the semantic category and manipulation objective remain fixed while the test object instances are unseen, this protocol directly measures intra-category generalization.

\paragraph{Results.}
Quantitative results are reported in \cref{fig:dex_plots}. Performance on held-out objects closely follows that on the corresponding training sets across all five categories. For cans, success changes from \(93.74\%\) on the training set to \(93.30\%\) on held-out objects; for cups, from \(88.72\%\) to \(88.05\%\); for hammers, from \(95.62\%\) to \(92.56\%\); and for toy cars, from \(87.78\%\) to \(87.14\%\). For pens, held-out performance is slightly higher, increasing from \(92.19\%\) to \(93.53\%\). Across all categories, the mean success rate is \(91.61\%\) on training objects and \(90.92\%\) on held-out objects. These results indicate that policies trained on category-level Splataverse collections can transfer the learned manipulation objective to unseen instances despite variations in object geometry and appearance.

\section{Visual benchmarking}
\label{sec:supp_benchmarking}

\begin{figure*}[tp]
\centering
\begin{minipage}[t]{0.5627\textwidth}
  \centering
  \includegraphics[width=\linewidth]{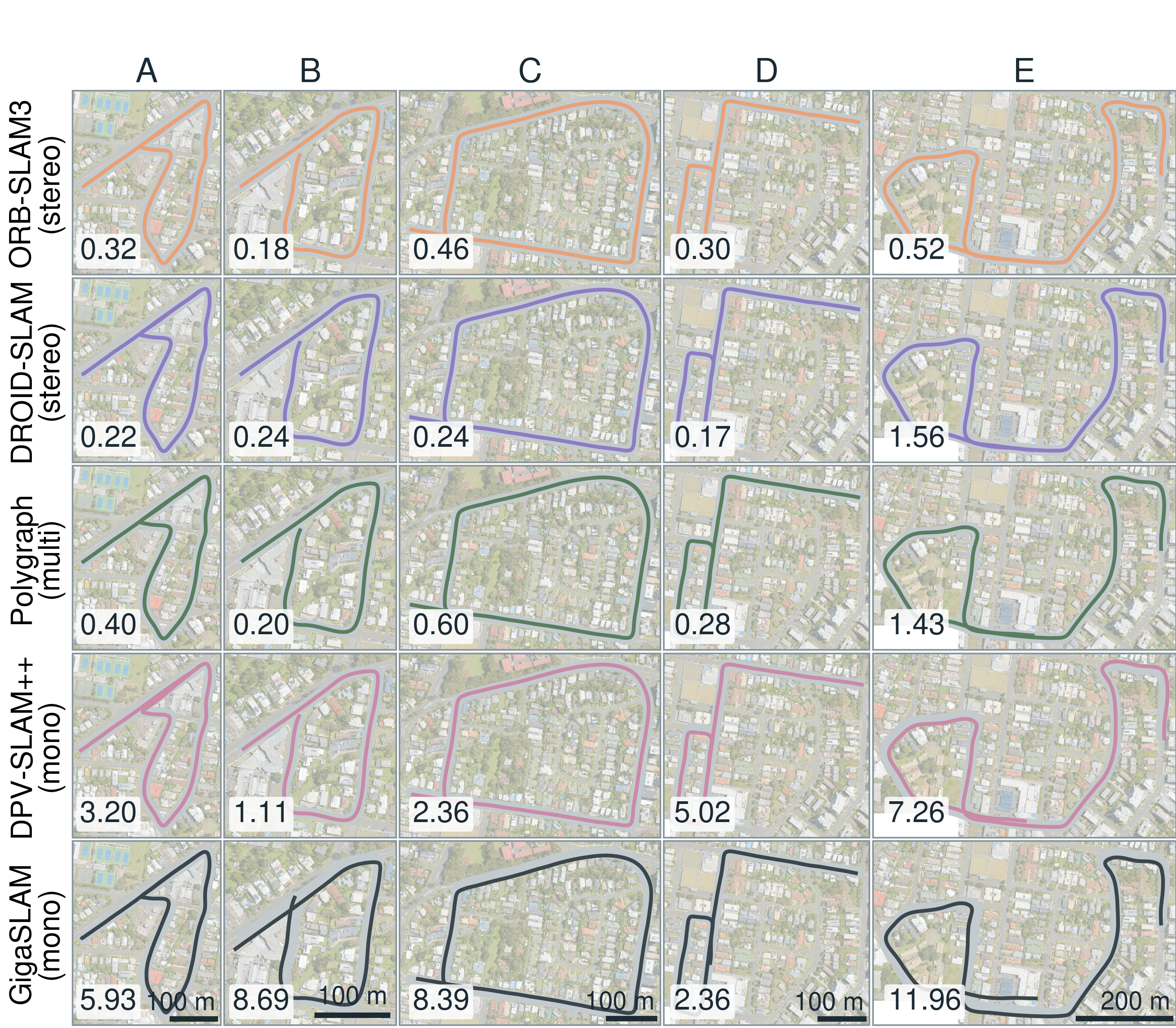}\\[2pt]
  (a)
\end{minipage}\hfill
\begin{minipage}[t]{0.4188\textwidth}
  \centering
  \includegraphics[width=\linewidth]{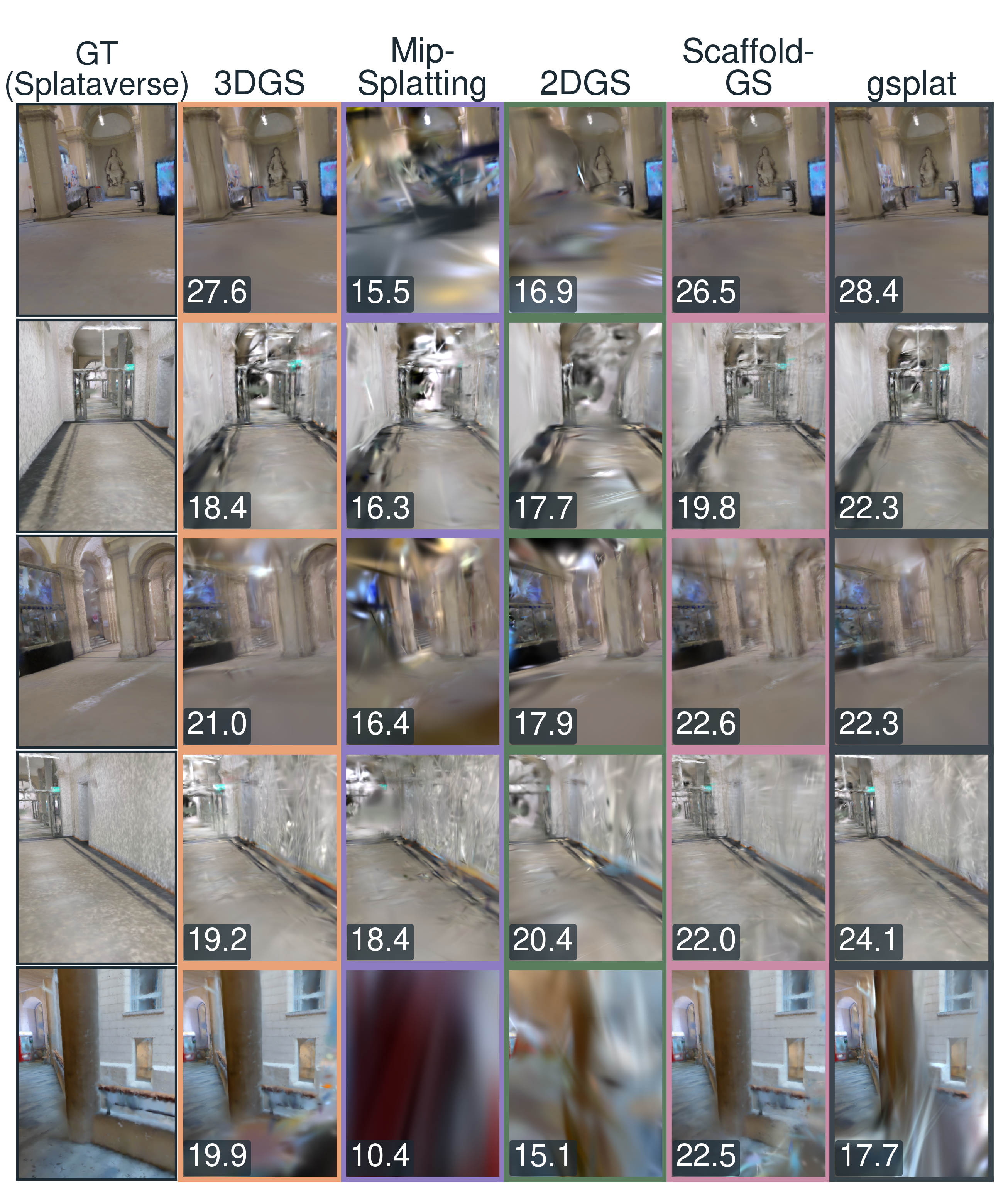}\\[2pt]
  (b)
\end{minipage}
\caption{\textbf{Visual benchmarking.}
(a)~Trajectory estimation on Caloundra. Columns are the five sessions (A--E). Each cell shows the exact ground truth (gray) and the estimate (color) over the floor plan, after the per-session alignment used for scoring
(rigid for the stereo methods, similarity for the monocular ones). The number is the ATE RMSE in meters.
(b)~Gaussian splat reconstruction on LaMAR HGE, hard split. One held-out view per session (rows) as rendered from the ground-truth splat and by each method, with the PSNR in dB.
The views were picked by hand from ten difficulty levels for a sharp ground truth and are harder than the average held-out view.}
\label{fig:visual_benchmarking_supp}
\end{figure*}

\subsection{Visual SLAM}
\label{sec:suppl:slam}
This section gives the full description of the benchmark summarized in \cref{subsec:slam}, and \cref{fig:visual_benchmarking_supp}a shows the estimated trajectories.

\paragraph{Benchmark construction.}
We use the Caloundra regional mesh~\cite{scc2019caloundra} of the corpus (\cref{sec:dataset:city}), converted at full source resolution, which gives $15.19$B Gaussians over a $19.0$\,km$^2$ scene of streets, facades and buildings. From this splat we rendered 5 sessions, each an independent trajectory that begins in its own coordinate frame and overlaps the others along $32$--$77\%$ of its length (the share of its path within $10$\,m of the path of another session). Sessions are not continuations of a single capture, no session is designated as a reference in advance, and no 3D map is shared, so a method must discover the relative frames from image content alone. Rendering, trajectories, thinning and the camera rig, which follows KITTI~\cite{kitti}, are given below. The supplementary video \nolinkurl{slam/caloundra_slam_sessions.mp4} drives the five sessions through the converted Caloundra splat and then shows session C with the trajectories estimated by ORB-SLAM3 (stereo) and by DPV-SLAM++, GigaSLAM and DROID-SLAM (monocular), drawn over the ground-truth render poses.

\paragraph{Methods.}
We evaluate ORB-SLAM3~\cite{orbslam3} and VINS-Fusion~\cite{vins} (sparse features), and DROID-SLAM~\cite{droid} and DPV-SLAM / DPV-SLAM++~\cite{dpv} (learned, dense and sparse patches, respectively), which together cover sparse-feature and learned odometry; GigaSLAM~\cite{gigaslam} as a native splat system; ORB-SLAM3 Atlas~\cite{orbslamatlas}, which merges sub-maps of different sessions into one map; maplab~2.0~\cite{maplab2}, which merges sessions through a shared landmark map, with SuperPoint (SP) or binary (BIN) features; and 2GO~\cite{lim2026loop} and Polygraph~\cite{Polygraph}, which optimize pose graphs without a 3D map (2GO per session, Polygraph per session and jointly on all sessions).
All methods are given the same rendered images, with identical intrinsics and frame rate. Inputs and the changes to default settings are given below.

\paragraph{Metrics.}
Following Polygraph~\cite{Polygraph}, we report the absolute trajectory error (ATE RMSE, in meters) after per-session alignment to the ground truth, rigid for metric methods and a similarity transform for monocular ones, so every method is scored on its own accuracy. We report ATE per session as well as in aggregate, because a system that merges long sessions correctly and silently drops a short one is not well described by its mean. For multi-session methods we additionally report reference-anchored consistency: the longest session is aligned to the ground truth and the one transform is applied to the other, so the remaining error shows whether the sessions were placed consistently in one shared frame, which ATE alone cannot show. Common keyframes per group are listed below.

\paragraph{Detailed results.}
A metric stereo pair remains the strongest input on these drives: the stereo methods reach errors several times to an order of magnitude below the monocular ones (\cref{tab:slam}). ORB-SLAM3 and Polygraph on its odometry are tied at $0.36$\,m, so the additional loop closures of Polygraph change little in a single session. DROID-SLAM is the most accurate on sessions A, C and D, but drifts on the longest session E ($1.56$\,m), which raises its mean to $0.49$\,m. VINS-Fusion reaches $1.13$\,m. With its default settings, 2GO is less accurate than the ORB-SLAM3 odometry it builds on ($0.73$\,m against $0.36$\,m). The monocular methods, scored after a Sim(3) alignment, stay at several meters. DPV-SLAM++ has the lowest mean ($3.79$\,m), and its loop closure reduces the error of DPV-SLAM ($6.57$\,m) by about $40\%$. DROID-SLAM is the most accurate monocular method on three of the five sessions, but like DPV-SLAM it fails on session C ($15.53$\,m and $13.13$\,m). GigaSLAM has the highest mean error ($7.47$\,m), so on these drives the splat-based system gains no advantage from its representation.

Joint processing need not cost per-session accuracy: ORB-SLAM3 Atlas ($0.35$\,m) is on par with single-session ORB-SLAM3. Polygraph, in contrast, loses accuracy in the joint setting ($0.58$\,m against $0.36$\,m), mostly on session E ($1.43$\,m). Both maplab variants stay above $1$\,m.

A low per-session error, however, does not imply a consistent multi-session map, which only the anchoring error reveals (\cref{tab:anchoring}). ORB-SLAM3 Atlas places the sessions most consistently ($0.79$\,m / $0.20^\circ$ on average) and is the best on every session except the translation of session D, where Polygraph is closer ($0.23$\,m). Polygraph follows with $1.17$\,m / $0.23^\circ$. The maplab variants, whose per-session ATE of $1.2$ to $1.5$\,m looks moderate, misplace the sessions by $8$ to $12$\,m and about $3^\circ$ on average, and by up to $23$\,m for session C with SuperPoint features: their sessions are individually accurate but not registered into one frame.

\paragraph{Rendering and rig.} We thin this splat so that everything within $30$\,m is kept, $25\%$ of the splats up to $60$\,m, $\frac{1}{16}$ up to $110$\,m and $\frac{1}{64}$ up to $160$\,m. We render RGB at $1241 \times 376$ and $9.65$\,Hz. The trajectories follow drivable OpenStreetMap roads (hand-picked waypoints, smoothed into terrain-following, speed-limited path) and are perturbed with Gaussian-process noise in lateral position, attitude, and speed, so motion exhibits realistic lane wander and vehicle wobble. The rig follows the camera layout of KITTI~\cite{kitti}: a grayscale stereo pair and a color stereo pair with baselines of about $0.53$--$0.54$\,m, mounted $1.65$\,m above the road, using the intrinsics of KITTI~\cite{kitti} sequences $00$--$02$.

\paragraph{Inputs and settings.} Stereo methods use the color stereo pair, and monocular methods its left camera. The pose-graph methods (maplab, 2GO and Polygraph) use the stereo ORB-SLAM3 odometry. %
All methods run as close to their authors' default setting as possible. The learned methods DROID-SLAM and DPV-SLAM receive every frame instead of the frame subsampling of their demos (stride 1 rather than 3 and 2), which are meant for a video at a much higher frame rate than our 9.65\,Hz. With the demo stride the baseline between the frames is about 4\,m, and DROID-SLAM loses track on session A. (DROID-SLAM also uses a keyframe buffer of 1024 instead of 512, which does not change the result on session A). ORB-SLAM3 Atlas and maplab have no stock multi-session procedure for this setting, so we run them with our own scripts. Finally, we run ORB-SLAM3 Atlas using the code of~\cite{orbslam3}.

\paragraph{Keyframes.} Considering different methods produce different keyframes as output, we take common keyframes for evaluation per each group. Metric methods are scored on the keyframes of Polygraph~\cite{Polygraph} (after $5$\,m of travel or $28.6^\circ$ of rotation), monocular methods on those of GigaSLAM~\cite{gigaslam}. Polygraph and 2GO~\cite{lim2026loop} write poses only at keyframes.

\begin{table}[t]
\centering
\caption{\textbf{Multi-session anchoring.} Translation [m] / rotation [$^\circ$] offset of each session in the shared map, relative to the reference session E. The map is aligned to the ground truth with the rigid transform (SE(3)) that fits E. Each other session is then compared with its own best rigid fit to the ground truth, so the number measures how consistently the method places the sessions in one frame and excludes each session's own drift. Translation is the mean displacement of the session's poses. Best in \textbf{bold}, second \underline{underlined}, separately for translation and rotation.}
\label{tab:anchoring}
\footnotesize
\setlength{\tabcolsep}{4pt}
\begin{tabular}{l cccc}
\toprule
 & \multicolumn{4}{c}{Translation [m] $\downarrow$ / Rotation [$^\circ$] $\downarrow$} \\
\cmidrule(lr){2-5}
 & Maplab-SP & Maplab-BIN & \shortstack{ORB-SLAM3\\Atlas} & Polygraph \\
 & \cite{maplab2} & \cite{maplab2} & \cite{orbslamatlas} & \cite{Polygraph} \\
\midrule
A    & 5.23 / 2.60  & 7.90 / 2.74  & \textbf{0.95} / \textbf{0.26} & \underline{1.57} / \underline{0.28} \\
B    & 9.68 / 2.37  & 13.98 / 3.33 & \textbf{1.02} / \textbf{0.25} & \underline{1.53} / \underline{0.31} \\
C    & 22.97 / 2.97 & 8.62 / 3.02  & \textbf{0.68} / \textbf{0.20} & \underline{1.35} / \underline{0.26} \\
D    & 10.10 / 4.51 & 1.82 / 1.68  & \underline{0.50} / \textbf{0.08} & \textbf{0.23} / \underline{0.09} \\
\midrule
Mean & 11.99 / 3.11 & 8.08 / 2.69  & \textbf{0.79} / \textbf{0.20} & \underline{1.17} / \underline{0.23} \\
\bottomrule
\end{tabular}
\end{table}

\subsection{Gaussian splat reconstruction}
\label{sec:suppl:gsrec}
A splat made from a mesh can be rendered at any pose with an exact camera and depth map, so the Gaussians themselves serve as ground truth. %

\PAR{Benchmark construction.}
We use the indoor splat of LaMAR HGE~\cite{lamar} and the registered iOS phone recordings of the same dataset. For five recordings made on different days, we take the registered camera poses (about 5\,Hz), interpolate them to 10\,Hz, and render the splat along them with a single pinhole camera at $720 \times 960$. From these frames we hold out test views in two ways, and every method is trained on the remaining frames only. A method receives the training images, their poses, and a sparse point cloud triangulated from them. The held-out frames are never shown. Frame selection and splat thinning are given below.

In the \emph{easy} split every 8th frame is held out (72 to 87 test views per recording), so each test view has training views immediately before and after it, $0.5$\,s away (interpolation). In the \emph{hard} split we hold out five stretches of consecutive frames, 13 or 14 frames each ($5.2$ to $7$\,s of walking), and remove a buffer of the same length on both sides of every stretch, so that the nearest training frame is at least 13 frames away from any test view. This tests extrapolation far from every training view.

\PAR{Methods.}
We evaluate 3DGS~\cite{kerbl3Dgaussians} and its re-implementation gsplat~\cite{gsplat}; Mip-Splatting~\cite{yu2024mipsplatting}, which adds filters against aliasing; 2DGS~\cite{huang20242dgs}, which replaces the volumes by oriented surface discs; and Scaffold-GS~\cite{scaffoldgs}, which decodes Gaussians from anchor points with small networks. All methods are trained for $30$K iterations at full resolution from the same sparse points, with the settings their authors provide. The settings we changed, in gsplat, are given below.

\PAR{Metrics.}
We report PSNR, SSIM and LPIPS at the held-out views, and for depth the expected (alpha-blended) depth of each model against the exact depth of the ground-truth splat: AbsRel ($|d-g|/g$), MAE in meters and the share of pixels within $1.25$ of the true depth ($\delta_{1.25}$). Depth is scored only on pixels where both the reference and the model have depth. All numbers are means over the five sessions.

\PAR{Results.}
On the easy split all methods reconstruct the held-out views well (\cref{tab:recon}; \cref{fig:visual_benchmarking_supp}b shows hard-split views). gsplat is the best photometrically ($32.63$\,dB, SSIM $.960$, LPIPS $.198$), followed by its reference implementation 3DGS ($31.70$\,dB), which has the lowest depth error (AbsRel $.265$, against $.276$ for gsplat). Scaffold-GS reaches $30.90$\,dB and has the lowest MAE ($1.03$\,m) and the highest share of pixels within $1.25$ of the true depth ($.671$). 2DGS is behind in color ($27.77$\,dB), and Mip-Splatting at its default settings is the weakest on every metric ($25.50$\,dB, AbsRel $.459$).

The hard split removes the nearby training views, and every method loses $11$ to $15$\,dB (to $13.8$-$18.2$\,dB) while its depth error rises about two- to three-fold. The ranking changes. Scaffold-GS and gsplat have the best color ($18.16$ and $18.14$\,dB; gsplat has the best SSIM and LPIPS), but 2DGS has the best depth (AbsRel $.649$, MAE $3.05$\,m, $\delta_{1.25}$ $.389$), although it also has the lowest coverage ($79\%$ of the reference pixels). Its discs leave holes where no depth is scored. Scaffold-GS has the largest depth error ($.890$). In the unseen stretches $23\%$ of its pixels are more than twice too far away, and they carry about $74\%$ of the error. No method is the best in both color and geometry on the hard split, which a benchmark that scores images only cannot show. The supplementary video \nolinkurl{reconstruction/lamar_hge_hard_split.mp4} shows held-out stretches of the hard split, rendered from the ground-truth splat and by 3DGS, Mip-Splatting, 2DGS, Scaffold-GS and gsplat, in color and depth. The two implementations of 3DGS, gsplat and the original, differ by less than $0.04$ in AbsRel on both splits and by $0.9$ and $0.7$\,dB in PSNR.

\paragraph{Frames and thinning.} The five recordings give $2{,}731$ to $3{,}444$ images each, each with an exact pose. The reconstruction methods do not use all of them: we keep every 5th frame (every 4th for one recording), 0.5\,s apart (0.4\,s), which leaves 572 to 689 frames per recording. As in the SLAM benchmarking pipeline, we thin the splat before rendering: all Gaussians within 6\,m of the camera path are kept, then 30\,\% between 6 and 15\,m and 6\,\% between 15 and 35\,m, capped at 60\,M Gaussians in total. 
On $100$ held-out views (20 per session, in windows of five consecutive views) the depth of the splat is within $0.054$ AbsRel ($0.23$\,m) of the mesh, with $96\%$ of the pixels within $25\%$ of the mesh depth. The thinned renders we score against stay at $0.121$, and both are well below the depth errors of the methods we evaluate ($0.27$ to $0.89$), so the ground truth separates the methods with a clear margin. All methods are trained and scored on renders of the same thinned scene, so the thinning changes how closely the ground truth follows the mesh, not the comparison between methods.

\paragraph{Split sizes.} The remaining training frames are thinned to $7$ per test frame. This leaves 65 to 70 test views and 455 to 490 training frames per recording.

\paragraph{Settings.} The only setting we changed is in gsplat: its example trainer differs from the original 3DGS in four settings (opacity learning rate, border handling of the SSIM loss, near plane and world normalization), which we set to the values of 3DGS so that the two implementations of the same algorithm can be compared.

\end{document}